\documentclass[11pt]{article}
\ifdefined\pdfminorversion\pdfminorversion=7\relax\fi 
\usepackage[preprint]{acl}
\usepackage{times}
\usepackage{latexsym}
\usepackage[T1]{fontenc}
\usepackage[utf8]{inputenc}
\usepackage{microtype}
\usepackage{inconsolata}
\usepackage{enumitem}
\AtBeginDocument{\lefthyphenmin=2 \righthyphenmin=3}
\usepackage{graphicx}
\usepackage{subcaption}
\usepackage{multirow}
\usepackage{booktabs}
\usepackage{tabularx}
\usepackage{placeins}
\usepackage{dblfloatfix}
\usepackage{amsmath}
\usepackage{amssymb}
\usepackage{mathtools}
\usepackage{xcolor}
\usepackage{colortbl}
\definecolor{tableband}{gray}{0.92}
\newcommand{\tablegroup}[3]{%
  \multicolumn{#1}{@{}>{\columncolor{tableband}[0pt][0pt]}#2@{}}{#3}}
\usepackage{algorithm}
\usepackage{algpseudocode}
\usepackage{amsthm}
\newtheorem{proposition}{Proposition}
\DeclareMathOperator*{\topk}{TopK}

\newcommand{\method}{\textup{AIR}}

\title{Can LLMs Really Reason on Large Graphs?\\ Capabilities, Bottlenecks, and Limits}

\author{%
\normalfont\mdseries Rongzheng Wang\textsuperscript{1}, Shihao He\textsuperscript{1}, Yunqiao Zhang\textsuperscript{1}, Jiakai Li\textsuperscript{1}, Muquan Li\textsuperscript{1},\\
\normalfont\mdseries Jielei Wang\textsuperscript{1}, Dingyuan Rao\textsuperscript{2}, Shuang Liang\textsuperscript{1}\thanks{Corresponding author.}, Ke Qin\textsuperscript{1}\\[0.55ex]
\normalfont\textsuperscript{1}University of Electronic Science and Technology of China\\
\normalfont\textsuperscript{2}Chengdu Jinfa Edge Intelligence Technology Co., Ltd.\\[0.5ex]
\texttt{wangrongzheng@std.uestc.edu.cn}\quad\texttt{shuangliang@uestc.edu.cn}
}

\hypersetup{pdftitle={Can LLMs Really Reason on Large Graphs? Capabilities, Bottlenecks, and Limits},
pdfauthor={Rongzheng Wang, Shihao He, Yunqiao Zhang, Jiakai Li, Muquan Li, Jielei Wang, Dingyuan Rao, Shuang Liang, Ke Qin}}
\begin{document}
\maketitle

\begin{abstract}
Large language models (LLMs) have been demonstrated to solve many graph problems on small-scale inputs, yet accuracy drops rapidly as graphs grow. Existing LLM-based systems sidestep this barrier with external tools or multi-agent workflows, leaving open where reasoning fails inside the model. Investigating LLMs across scales and architectures, we identify two bottlenecks: (1) information access in attention and long-context KV readout, and (2) state maintenance in tracking intermediate states via next-token generation. Specifically, when a large graph contains many unrelated edges, specialized attention heads still locate the relevant edges, yet the model cannot reliably read them from the KV cache. To test whether this access bottleneck is separable, we introduce Attention-Indexed Reading (\method{}), a training-free diagnostic intervention that locates edges via attention and re-reads them in a fresh context. \method{} raises accuracy from 20.5\% to 82.6\% on 17 large-graph tasks and by 14.8 to 25.8 percentage points on real-world networks. However, removing unrelated edges exposes a deeper barrier: on clean graphs, accuracy declines as the relevant subgraph expands and early errors propagate. Across scales, graph post-training, and frontier models, stronger LLMs handle larger graphs yet most struggle with global state maintenance.
\end{abstract}

\section{Introduction}
\label{sec:intro}

Graph problems such as connectivity, shortest paths, and component counting are foundational to structural analysis and network optimization. Across real-world domains including citation networks, social graphs, web hyperlinks, and road systems, these problems arise over large structures containing thousands of entities and edges. Although large language models (LLMs) have been demonstrated to solve many classic graph problems on small-scale textual inputs~\citep{wang2023nlgraph,fatemi2024talk,chen2024graphwiz,guo2025g1}, single-model accuracy drops rapidly as graphs grow~\citep{tang2025grapharena,maurya2026estgraph}. Existing LLM-based systems sidestep this barrier by calling external tools~\citep{jin2024graphcot,wang2025graphtool} or partitioning inputs across multi-agent workflows~\citep{hu2024graphagent,wang2025graphcogent,li2026graphdc}. However, an underlying question remains underexplored: \textbf{can LLMs genuinely reason on large graphs, and where inside the model do failures arise?}

\begin{figure}[t]
\centering
\includegraphics[width=0.95\linewidth]{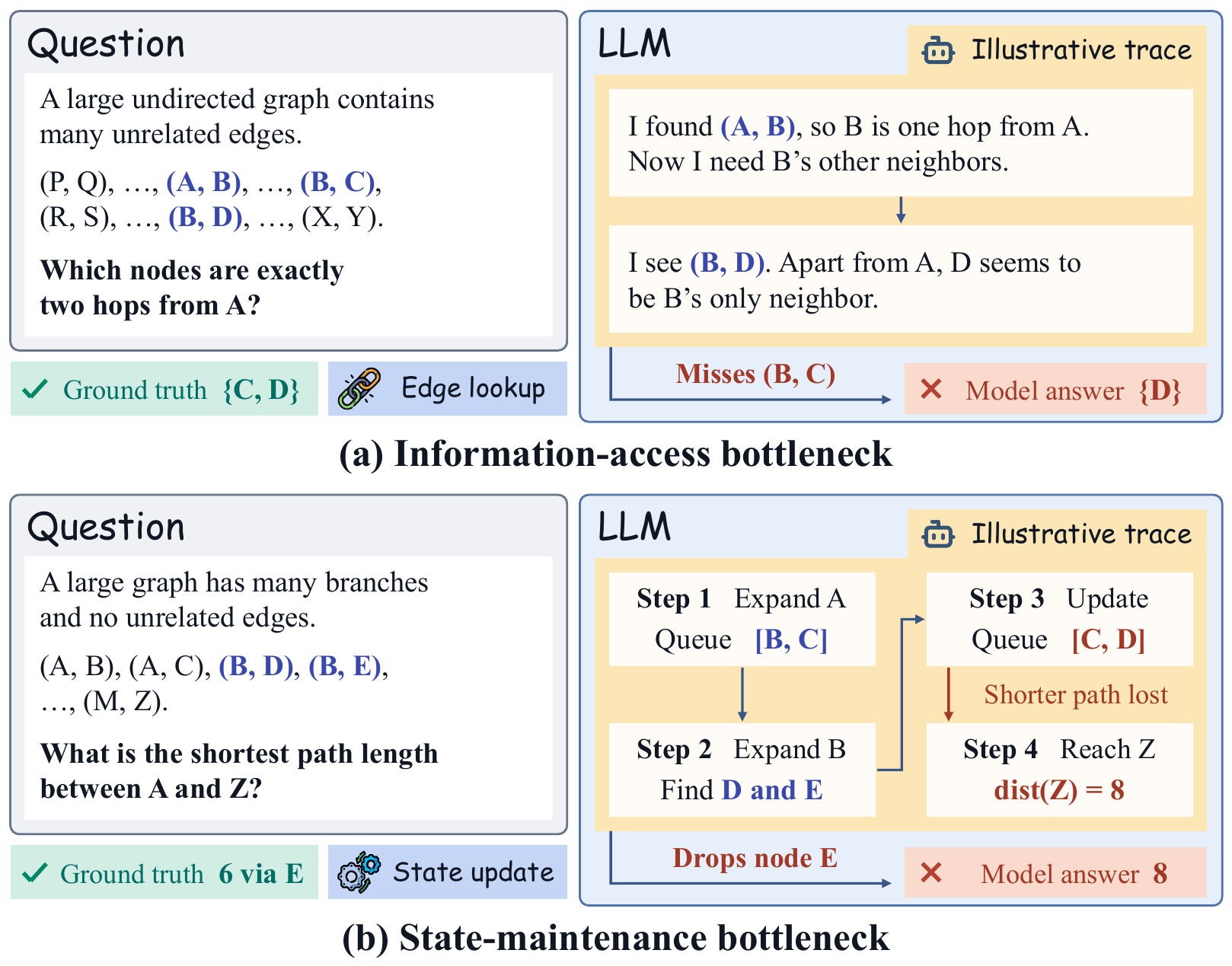}
\caption{The two bottlenecks: (a) information access under unrelated edges; (b) state maintenance under error propagation on clean graphs.}
\label{fig:teaser}
\end{figure}

To answer this question, we examine large-graph reasoning through three core runtime mechanisms of a Transformer-based LLM. Once a textual graph is prefilled, it resides in the KV cache. Looking up remote edges relies on self-attention. When generating a reasoning trace, the model records successive updates to visited sets, distances, or remaining in-degrees through append-only next-token generation. Growing a textual graph therefore conflates an \emph{information-access bottleneck}, where a small relevant subgraph sits buried among thousands of unrelated edges (Figure~\ref{fig:teaser}a), with a \emph{state-maintenance bottleneck}, where a larger relevant graph requires tracking wider or deeper intermediate states along a linear token stream (Figure~\ref{fig:teaser}b).

To separate these two bottlenecks, we design controlled experiments that isolate background interference from relevant graph size. We then inspect internal attention, cached representations, and reasoning traces across diverse LLMs, and extend our evaluation to post-trained graph solvers and frontier models. This study reveals four findings:
\begin{enumerate}[wide, labelindent=0pt, itemsep=2pt, topsep=4pt]
\item \textbf{Attention Locates Edges but Struggles to Read Them.} Even amid many unrelated edges, specialized attention heads still pinpoint where a query node's edges appear. As graph size grows, however, attention weight on those edges weakens, and the model fails to recover all true neighbors, exposing the first source of the access bottleneck.
\item \textbf{Long-Context KV Caches Cannot Be Reliably Read in Place.} Once edges are encoded in a long context, their stored KV entries remain hard to read even when unrelated edges are masked out or multi-token generation is removed, compounding the access bottleneck.
\item \textbf{State Maintenance Degrades as Relevant Graphs Grow.} Even when all unrelated edges are removed, expanding the clean relevant graph requires tracking more intermediate state. Early errors can propagate across steps and lower accuracy.
\item \textbf{Scaling and Post-Training Do Not Eliminate These Bottlenecks.} Larger models sustain high accuracy across a wider range of graph sizes, while graph post-training improves in-distribution accuracy without resolving the access bottleneck. Most frontier models that overcome background interference degrade on tasks requiring global state maintenance as relevant graphs grow.
\end{enumerate}

Guided by these findings, we introduce \textbf{A}ttention-\textbf{I}ndexed \textbf{R}eading (\method{}), a training-free diagnostic intervention that runs a two-phase inference loop around a single frozen LLM. \method{} uses attention over cached keys to locate candidate edges, reads them in short slices, and solves over the collected subgraph in a fresh context. On 17 large-graph tasks, \method{} raises Qwen3-8B's accuracy from 20.5\% to 82.6\%, and across four real-world networks it improves overall accuracy by 14.8 to 25.8 percentage points for LLMs with dense or hybrid attention. However, as the relevant subgraph grows, accuracy still declines even when \method{} recovers it exactly, highlighting the persistent challenge of maintaining intermediate states.\footnote{Code and data are available at \url{https://github.com/RongzhengWang/Attention-Indexed-Reading}.}

\begin{figure*}[t]
\centering
\includegraphics[width=0.94\textwidth]{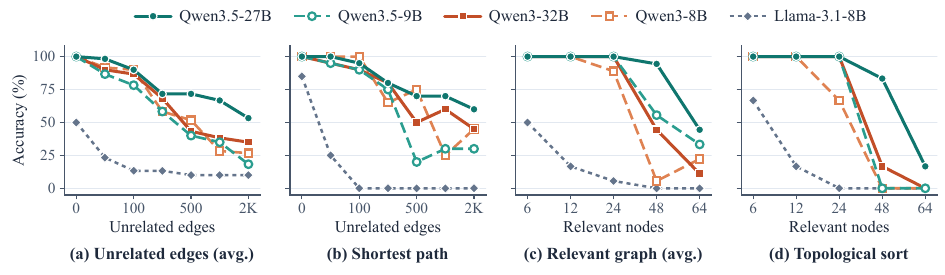}
\caption{Accuracy under two forms of graph growth. (a, b) Adding unrelated edges to fixed relevant subgraphs: three-task average and shortest path. (c, d) Enlarging clean relevant graphs without unrelated edges: three-task average and topological sorting.}
\label{fig:scaling}
\end{figure*}

\section{Problem Formulation}
\label{sec:formulation}

\begingroup
\setlength{\abovedisplayskip}{6pt plus 2pt minus 5pt}
\setlength{\belowdisplayskip}{\abovedisplayskip}
In textual graph reasoning, a model receives a graph $G=(V,E)$ with $m=|E|$ edges serialized as a list $L=(e_1,\dots,e_m)$ together with a question $q$, and must predict the answer $y$. Classical graph algorithms store edges in random-access memory, fetch neighbors on demand, and overwrite state in place. Inside an LLM, edges remain in the KV cache so lookups must attend back across them, while state updates are appended via next-token generation with prior values left in context.

\paragraph{Decomposing Graph Growth.}
To separate information access from state maintenance, we decompose $G$ into two edge-disjoint parts:
\begin{equation}
G = G_q \cup G_{\mathrm{bg}}, \qquad E(G_q) \cap E(G_{\mathrm{bg}}) = \emptyset.
\label{eq:decomp}
\end{equation}
Here, $G_q=(V_q,E_q)$ denotes the task-relevant subgraph for $q$, with $n=|V_q|$ relevant nodes, and $G_{\mathrm{bg}}$ denotes a background graph of $d=|E(G_{\mathrm{bg}})|$ unrelated edges that leave the answer unchanged, $y(G,q)=y(G_q,q)$. Increasing $d$ with $G_q$ fixed probes how background interference impairs attention and KV access, whereas increasing $n$ at $d=0$ stresses edge lookup and state maintenance.

\paragraph{Decomposing Edge Access.}
As $d$ grows, overall accuracy alone does not reveal how edge access breaks down. Every reasoning step begins with the same access operation: given a node $x$, the model must locate its incident edges $E(x)$ in the cached list $L$ and read them accurately. To formalize the locating step, we score each edge $e\in E$ for a query node $x$ using the attention weights $a^{l,h}_{t,j}$ from layer $l$ and head $h$:
\begin{equation}
s^{l,h}_x(e) = \frac{1}{|Q(x)|}\sum_{t\in Q(x)}\sum_{j\in S(e)} a^{l,h}_{t,j}.
\label{eq:score}
\end{equation}
Here, $Q(x)$ denotes the token positions of node $x$ in the lookup prefix ``\texttt{Neighbors of $x$:}'' and $S(e)$ denotes the token span of edge $e$ in $L$. Averaging normalized head scores over a small selected set of heads $\mathcal{H}$ yields an edge ranking $s_x(e)$, whose top-$k$ candidate set $S_x = \topk_{e\in E} s_x(e)$ defines locate recall:
\begin{equation}
\mathrm{Loc}_k(x) = \frac{|E(x)\cap S_x|}{|E(x)|}.
\label{eq:loc}
\end{equation}
We compare $\mathrm{Loc}_k(x)$ with the recall of the neighbor list generated directly from the full context, without supplying the ranked candidates to the model. This comparison distinguishes locating incident edges from reading them accurately.

\endgroup

\section{Experimental Setup}
\label{sec:setup}

\paragraph{Models.}
To test whether large-graph bottlenecks persist across architectures, post-training, and scale, we evaluate nine open-weight LLMs across three families: dense-attention Qwen3-4B, 8B, 14B, and 32B~\citep{yang2025qwen3}; hybrid-attention Qwen3.5-4B, 9B, and 27B from the official Qwen releases; and Llama-3.1-8B-Instruct~\citep{grattafiori2024llama3} alongside DeepSeek-R1-Distill-Llama-8B~\citep{deepseek2025r1}. We also include four post-trained graph solvers: the official G1-7B checkpoint~\citep{guo2025g1} on Qwen2.5-7B-Instruct~\citep{qwen2024qwen25}, GraphWiz-SFT~\citep{chen2024graphwiz} reproduced on Qwen3-8B for long-context evaluation, and TRACER-SFT and TRACER-RL~\citep{zhuo2026tracer} reproduced on Llama-3.1-8B-Instruct. We evaluate six frontier API models across five providers.

\paragraph{Tasks and Benchmarks.}
Our tasks span \emph{local structural queries} (e.g., node degree), \emph{graph traversal} (e.g., shortest paths), and \emph{combinatorial optimization} (e.g., maximum clique). Our evaluation draws graphs from three sources: (1) \emph{synthetic graphs} with vertex-disjoint unrelated edges or growing clean relevant graphs, alongside topology, encoding, and node-relabeling controls; (2) \emph{real-world diagnostic graphs} from four public networks, namely MAG240M citation~\citep{hu2021ogblsc}, Friendster social~\citep{yang2015defining}, WDC web~\citep{meusel2014graph}, and OpenStreetMap road~\citep{haklay2008openstreetmap}; and (3) problems from GraphArena~\citep{tang2025grapharena}, NLGraph-hard~\citep{wang2023nlgraph}, and GraphQA~\citep{fatemi2024talk} placed inside longer edge lists.

\paragraph{Evaluation Protocol.}
In the graph-growth experiments, we run local models with vLLM~\citep{kwon2023vllm} using model-specific decoding settings and output limits of 16K or 32K tokens. We require the requested answer format alongside a closed reasoning block for reasoning models, and record whether generation reaches the output limit separately from answer correctness. Across all benchmarks, we apply task-specific exact answer checks. Full model specifications, task descriptions, and decoding rules appear in Appendix~\ref{app:audit}, with uniform-temperature controls in Appendix~\ref{app:v7_controls}.

\section{Where Large-Graph Reasoning Fails}
\label{sec:findings}

\subsection{What Gets Harder as Graphs Grow?}
\label{sec:scaling}

Enlarging a textual graph either adds unrelated edges to a fixed relevant subgraph, stressing information access, or expands the relevant subgraph itself, increasing both edge lookup and state-maintenance demands. We evaluate the former on reachability, shortest path, and component size, and the latter on component count, directed acyclic graph longest path, and topological sorting. As shown in Figure~\ref{fig:scaling}, accuracy drops substantially under both forms of growth, with full results in Appendix~\ref{app:m1_m2}.

Figures~\ref{fig:scaling}a and~\ref{fig:scaling}b show that six of nine models solve every problem before unrelated edges are added. Interleaving vertex-disjoint edges leaves the relevant subgraph and answer unchanged, yet degrades all nine models, with only Qwen3.5-27B staying above 50\% on the longest lists. Even on shortest path, all four Qwen models shown drop from 100\% to between 30\% and 60\%, while Llama-3.1-8B falls from 85\% to 0\%.

In Figures~\ref{fig:scaling}c and~\ref{fig:scaling}d, enlarging clean relevant graphs produces a comparable drop. All seven evaluated Qwen models solve the two smallest sizes perfectly, and larger models sustain high accuracy longer, yet accuracy declines across all nine tested models. Topological sorting is the hardest task for eight of nine models, dropping from 100\% to between 0\% and 16.7\% across the four Qwen models shown, as each step requires checking predecessors while tracking placed nodes. Therefore, end-to-end accuracy alone cannot pinpoint where each failure arises inside the model.

\subsection{Attention Locates Edges but Struggles to Read Them}
\label{sec:f1_attn}

\begin{figure}[t]
\centering
\includegraphics[width=0.90\linewidth]{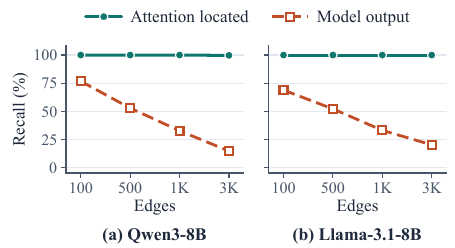}
\caption{Mismatch between attention locating and model output as the edge list grows.}
\label{fig:attention}
\end{figure}

Nearly every graph task relies on identifying a node's incident edges; evaluating this single-step neighbor lookup removes multi-step search history and isolates information access from state maintenance. Asking models to list a query node's neighbors as the edge list grows, we compare attention-based edge locating (Eqs.~\ref{eq:score} and~\ref{eq:loc}) against the neighbors reported in model output. Figure~\ref{fig:attention} reveals a clear mismatch: at every tested length, the top 32 attention candidates cover at least 99.7\% of incident edges on both models, whereas model output recall falls steadily and models frequently reach the output limit on longer lists. Appendix~\ref{app:probes} confirms the same mismatch across all six models.

Inspecting the locating heads explains both sides of this mismatch. On the locating side, four heads calibrated on held-out queries suffice for near-perfect locate recall across all six probed models; disabling three of them drops Qwen3-8B output recall from 45\% to 4\%, whereas disabling random heads leaves it unchanged. On the reading side, however, their signal weakens with length: combined attention weight on incident edges roughly halves even while those edges stay top-ranked. Moreover, these heads mainly match mentions of the query node without verifying the relation, often ranking a statement denying a link above one asserting it on Qwen3-8B. Therefore, attention can point to where relevant edges sit, yet cannot read out their relations reliably on its own.

\subsection{Long-Context KV Caches Are Hard to Read in Place}
\label{sec:f2_kv}

\begin{table}[t]
\centering\footnotesize
\setlength{\tabcolsep}{0pt}
\renewcommand{\arraystretch}{1.00}
\begin{tabular*}{\columnwidth}{@{\extracolsep{\fill}}lccc@{}}
\toprule
\multirow{2}{*}{Model} & \multicolumn{2}{c}{Reuse old KV} & \multirow{2}{*}{Re-encode} \\
\cmidrule(lr){2-3}
& Copy & Reposition & \\
\midrule
\tablegroup{4}{l}{\emph{Oracle candidates}} \\
Qwen3-8B & 3.7\% & 12.0\% & 76.9\% \\
Qwen3-14B & 6.5\% & 10.2\% & 91.7\% \\
Llama-3.1-8B & 9.3\% & 13.0\% & 38.0\% \\
\midrule
\tablegroup{4}{l}{\emph{Attention-ranked candidates}} \\
Qwen3-8B & 3.7\% & 5.6\% & 54.6\% \\
Qwen3-14B & 2.8\% & 2.8\% & 73.1\% \\
Llama-3.1-8B & 1.9\% & 3.7\% & 30.6\% \\
\bottomrule
\end{tabular*}
\caption{Exact recovery of incident edges from cached or re-encoded candidates.}
\label{tab:readout}
\end{table}

If readout failed only because unrelated edges weaken attention, removing those edges from the KV cache at lookup time should restore accurate reading. At 3K edges, we first build a compact set of 32 candidates containing all incident edges (\emph{Oracle candidates}) and compare three conditions: slicing their cached KV entries (\emph{Copy}), rotating those keys to the compact positions (\emph{Reposition}), and encoding the same candidate text from scratch at those positions (\emph{Re-encode}). Even masking out all unrelated entries in place leaves Qwen3-8B at 1.9\%, and Table~\ref{tab:readout} shows that reusing the long-context cache fails across every model, with both Copy and Reposition staying at or below 13.0\%. By contrast, Re-encode lifts Qwen3-14B from 10.2\% to 91.7\%, with large gains on Qwen3-8B and Llama-3.1-8B; re-encoding the same candidates at their original sparse positions still stays below 10\%, so accurate readout relies on both fresh short-context encoding and compact positions. Using the model's own top-ranked candidates (\emph{Attention-ranked candidates}) yields the same contrast, showing that the gap does not depend on oracle selection. To test whether multi-token listing causes this failure, we also evaluate a single-token Yes/No adjacency probe across all four models, including hybrid-attention Qwen3.5-9B. Although Reposition still achieves above 92\% AUROC on the three Qwen models, Re-encode raises accuracy by 12.5 to 31.0 percentage points and lifts AUROC further across all four models. Even after calibrating a separate decision threshold on held-out graphs, Re-encode still outperforms Reposition by 9.0 to 19.0 percentage points across all four models.

Cache-patching experiments further isolate which components account for this failure. Across all three dense models, recomputing only the short-context keys or only the values while retaining the rest of the old cache lowers edge recall below full reuse, whereas recomputing both restores high recall. This indicates that long-context encoding couples keys and values across layers, so replacing only one side with short-context representations creates a cross-context mismatch that breaks readout. Hybrid-attention Qwen3.5-9B points to the same source: keeping the old linear-attention state while rebuilding only the full-attention cache preserves nearly all recall, whereas keeping the old full-attention KV cache causes a large drop. Therefore, long-context KV caches still work as an index for locating edges, yet their full-attention entries cannot be reliably read in place without fresh short-context encoding.

\subsection{State Maintenance Degrades as Relevant Graphs Grow}
\label{sec:f3_state}

\begin{table}[t]
\centering\footnotesize
\setlength{\tabcolsep}{0pt}
\renewcommand{\arraystretch}{1.00}
\begin{tabular*}{\linewidth}{@{\extracolsep{\fill}}lccccc@{}}
\toprule
\multirow{2}{*}{Model} & \multirow{2}{*}{Cases} & \multicolumn{2}{c}{Accuracy} & \multicolumn{2}{c}{Answer switches} \\
\cmidrule(lr){3-4}\cmidrule(l){5-6}
& & Original & Edited & Lost & Gained \\
\midrule
Qwen3-8B & 60 & 46.7\% & 18.3\% & 18 & 1 \\
Qwen3-14B & 60 & 75.0\% & 33.3\% & 27 & 2 \\
Qwen3-32B & 48 & 79.2\% & 37.5\% & 23 & 3 \\
\midrule
Qwen3.5-27B & 48 & 70.8\% & 56.2\% & 9 & 2 \\
R1-Distill-8B & 30 & 26.7\% & 30.0\% & 3 & 4 \\
\bottomrule
\end{tabular*}
\caption{Accuracy before and after a verified single-entry edit to the search state. Lost and Gained count switches from correct to wrong or vice versa.}
\label{tab:state_controls}
\end{table}

Sections~\ref{sec:f1_attn} and~\ref{sec:f2_kv} explain why unrelated edges impair reading, yet accuracy still falls on clean relevant graphs, pointing to the difficulty of continuously tracking intermediate states such as visited nodes, running distances, or in-degrees. To separate reasoning depth from graph size, we hold 40 clean directed acyclic graphs fixed on Qwen3-8B and vary only the path objective, comparing shallow minimum-hop and minimum-weight paths against much deeper maximum-weight paths. Switching from minimum-weight to maximum-weight paths drops accuracy from 57.5\% to 20.0\%. To test whether edge access or truncation explains this drop, we group edges by source node; this lifts minimum-hop accuracy from 70.0\% to 92.5\%, raises minimum-weight accuracy to 65.0\%, and lowers truncation for both weighted objectives to 15.0\%, yet maximum-weight accuracy remains at 20.0\%. Thus, even with grouped edges and identical truncation on the same graphs, deeper state tracking substantially degrades accuracy.

We next separate state dependence from edge reading by supplying the intact graph alongside a correct partial search record, then editing a single entry in that record. The results in Table~\ref{tab:state_controls} show that this edit lowers accuracy by 28.3 to 41.7 percentage points across all three Qwen3 models, flipping far more correct answers to wrong than the reverse, whereas Qwen3.5-27B declines less and R1-Distill-8B changes little. On DAG longest path, raising one intermediate distance by one leads models to output a value one above the true maximum in 33 of 87 edited runs, an answer that never appears under direct or unedited solving. Case inspection supports this reliance: models can follow the edited state even after explicitly flagging its contradiction with the intact graph, as illustrated in Appendix~\ref{app:cases}.

\begin{figure*}[t]
\centering
\includegraphics[width=0.95\textwidth]{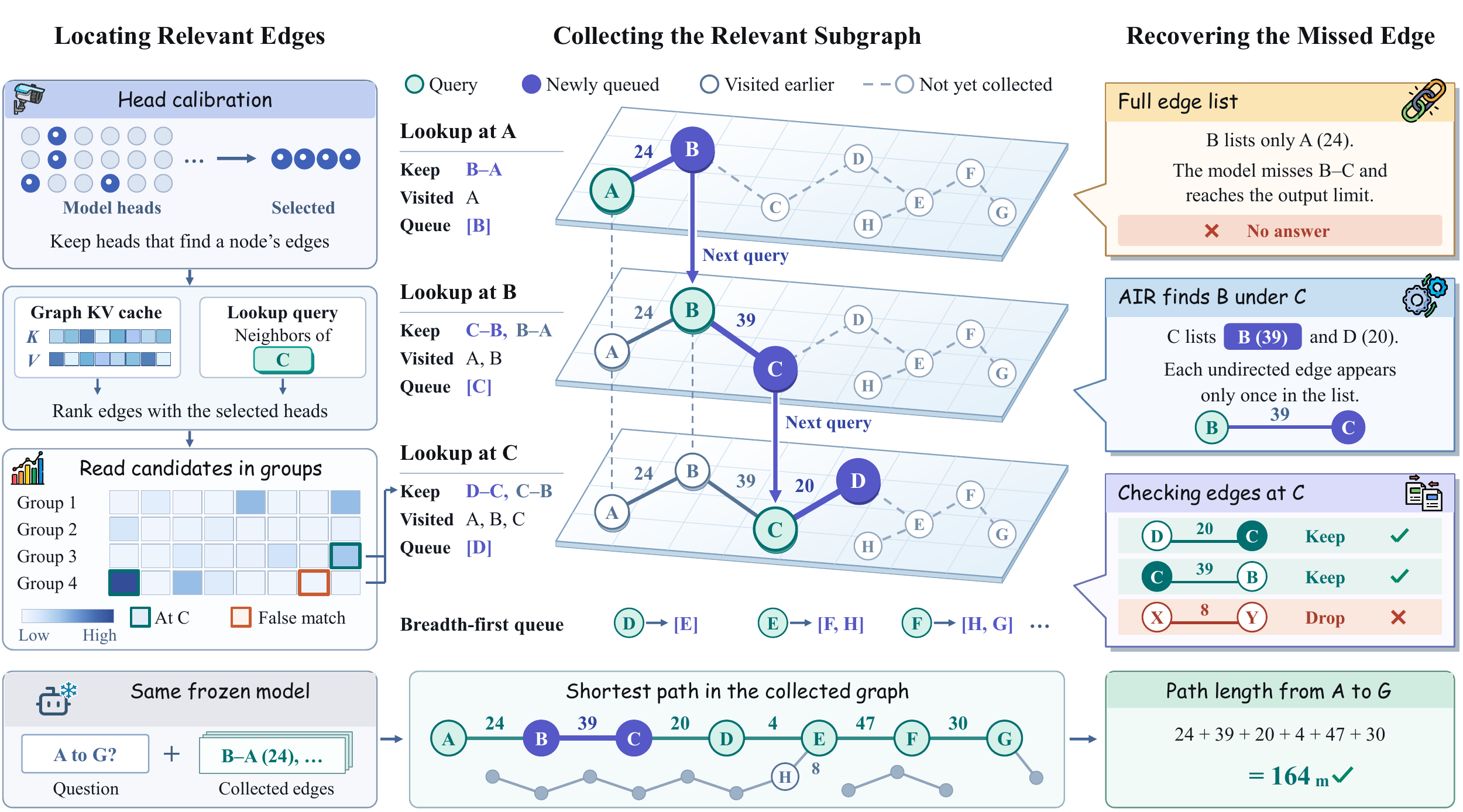}
\caption{Overview of Attention-Indexed Reading (\method{}). \method{} uses calibrated attention heads over the cached graph to locate candidate edges, reads them in short slices to iteratively collect the relevant subgraph, and solves the question over the collected edges in a fresh context.}
\label{fig:air_overview}
\end{figure*}

Trace audits and checkpoint restarts in Appendix~\ref{app:state} show how state errors emerge in unassisted search and resist self-correction. Across 180 audited traces and a 60-trace human-verified subset, a missed neighbor or misread edge is often the earliest visible error, yet final outcomes diverge by recovery: correct traces show 13 recoveries against 4 unrecovered errors, whereas among wrong answers with valid format, 8 of 10 traces that reuse an early error propagate it without recovery. Asking models to write an explicit intermediate-state checkpoint and resume from it does not resolve this bottleneck: most attempts either fail to finish a single state block or repeatedly rewrite multiple blocks until reaching the output limit, and even among single complete checkpoints only one matches the reference state. By contrast, resuming from a verified reference state raises accuracy over self-written checkpoints by 23.3 to 28.3 percentage points across four models, including on nonempty checkpoints, whereas Qwen3.5 models repeatedly recheck external partial states until reaching the output limit and trail single-pass solving. Therefore, as relevant graphs grow, models either carry corrupted intermediate states to wrong answers without recovery or reach the output limit while repeatedly rechecking their search record.

\subsection{Stronger Models Still Face Both Bottlenecks}
\label{sec:f4_scaling}

Next, we ask whether graph post-training or frontier scaling overcomes these bottlenecks. While specialized training can improve in-distribution accuracy on benchmarks such as GraphInstruct~\citep{chen2024graphwiz}, it leaves the access bottleneck intact across all four post-trained graph solvers: on longer lists, output recall still lags far behind attention locating and accuracy on real-world networks remains low. As Table~\ref{tab:api_main} shows, frontier API models hold up longer against unrelated edges, staying near perfect through 500 edges before four of six degrade at 2K edges. On clean \mbox{relevant} graphs, scaling extends capacity unevenly: both GPT-6 models stay above 93\% at 96 nodes, whereas the other four fall to between 41.7\% and 70.0\%. Across all six models from 64 to 96 nodes, component count remains near 92\% while topological sorting falls from 88.3\% to 45.0\%. Thus, frontier scaling leaves global state-maintenance limits unresolved across most tested models.

\begin{table}[!t]
\centering\scriptsize
\setlength{\tabcolsep}{0pt}
\renewcommand{\arraystretch}{1.00}
\begin{tabularx}{\linewidth}{@{}l@{\hspace{3pt}}*{6}{>{\centering\arraybackslash}X}@{}}
\toprule
\multirow{2}{*}{Model}
& \multicolumn{3}{c}{Unrelated edges}
& \multicolumn{3}{c}{Relevant nodes} \\
\cmidrule(lr){2-4}\cmidrule(l){5-7}
& 0 & 500 & 2K & 48 & 64 & 96 \\
\midrule
GPT-6-Astra & 100.0\% & 100.0\% & 100.0\% & 100.0\% & 100.0\% & 93.3\% \\
GPT-6.1-Sol & 100.0\% & 100.0\% & 100.0\% & 100.0\% & 96.7\% & 95.0\% \\
Claude-Sonnet-5.6 & 100.0\% & 100.0\% & 86.7\% & 88.9\% & 85.0\% & 70.0\% \\
Gemini-4-Hydrogen & 100.0\% & 100.0\% & 55.0\% & 100.0\% & 98.3\% & 60.0\% \\
DeepSeek-V4.1-Flash & 100.0\% & 98.3\% & 93.3\% & 100.0\% & 96.7\% & 70.0\% \\
GLM-5.3-Flash & 100.0\% & 100.0\% & 91.7\% & 94.4\% & 73.3\% & 41.7\% \\
\bottomrule
\end{tabularx}
\caption{Accuracy of frontier API models when adding unrelated edges or enlarging clean relevant graphs.}
\label{tab:api_main}
\end{table}

Finally, reorganizing the input graph without changing model weights substantially eases the access bottleneck: rewriting the edge list as an adjacency list groups each node's neighbors and raises accuracy by 35.4 and 18.8 percentage points on Qwen3-8B and Qwen3.5-9B, while breadth-first edge ordering yields smaller but consistent gains. Yet real-world textual graphs rarely arrive pre-grouped by neighborhood, and accuracy remains sensitive to formatting and node relabeling; full solver, API, and encoding analyses appear in Appendix~\ref{app:extended_models}. Because presenting relevant edges in compact local neighborhoods reliably improves reasoning, Section~\ref{sec:air} uses a frozen model's own attention index to locate and re-read neighborhoods on demand during search.

\section{Mitigating Access Bottlenecks and Exposing Limits}
\label{sec:air}

\begin{table*}[!t]
\centering\footnotesize
\setlength{\tabcolsep}{0pt}
\renewcommand{\arraystretch}{1.00}
\begin{tabular*}{\textwidth}{@{\extracolsep{\fill}}llcccccccc@{}}
\toprule
\multirow{2}{*}{Paradigm} & \multirow{2}{*}{Method}
& \multicolumn{4}{c}{Synthetic}
& \multicolumn{3}{c}{GraphArena}
& \multirow{2}{*}{Overall} \\
\cmidrule(lr){3-6}\cmidrule(lr){7-9}
& & Local & Trav. & Opt. & Avg. & Trav. & Opt. & Avg. & \\
\midrule
\multirow{4}{*}{Post-trained}
& G1-7B & 18.0\% & 22.2\% & 18.5\% & 20.0\% & 4.0\% & 0.0\% & 2.0\% & 15.8\% \\
& GraphWiz-SFT & 23.0\% & 18.3\% & 22.5\% & 20.8\% & 3.5\% & 0.0\% & 1.8\% & 16.3\% \\
& TRACER-SFT & 16.8\% & 17.8\% & 25.0\% & 18.5\% & 10.0\% & 1.5\% & 5.8\% & 15.5\% \\
& TRACER-RL & 19.0\% & 17.5\% & 25.0\% & 19.2\% & 8.5\% & 1.5\% & 5.0\% & 15.9\% \\
\midrule
\multirow{3}{*}{Full list}
& Qwen3-8B (Direct) & 24.0\% & 27.7\% & 24.5\% & 25.8\% & 18.5\% & 0.0\% & 9.2\% & 21.9\% \\
& Qwen3-4B (Reasoning) & 26.6\% & 18.2\% & 22.0\% & 22.0\% & 31.0\% & 0.5\% & 15.8\% & 20.5\% \\
& Qwen3-8B (Reasoning) & 26.8\% & 18.8\% & 21.0\% & 22.2\% & 29.5\% & 0.0\% & 14.8\% & 20.5\% \\
\midrule
\multirow{2}{*}{Tool agent}
& Graph-CoT (Qwen3-4B) & 90.4\% & 61.5\% & 45.0\% & 70.1\% & 35.5\% & 6.5\% & 21.0\% & 58.5\% \\
& Graph-CoT (Qwen3-8B) & \textbf{97.4\%} & 66.5\% & 32.0\% & 73.1\% & 44.5\% & 14.0\% & 29.2\% & 62.8\% \\
\midrule
\multirow{3}{*}{Ours}
& \method{} (GraphWiz-SFT) & 51.4\% & 62.0\% & 44.5\% & 55.2\% & 18.0\% & 1.0\% & 9.5\% & 44.5\% \\
& \method{} (Qwen3-4B) & 94.2\% & \underline{87.0\%} & \underline{70.5\%} & \underline{87.2\%} & \underline{59.5\%} & \underline{29.0\%} & \underline{44.2\%} & \underline{77.1\%} \\
& \textbf{\method{} (Qwen3-8B)} & \underline{96.6\%} & \textbf{93.2\%} & \textbf{76.5\%} & \textbf{91.9\%} & \textbf{69.0\%} & \textbf{36.0\%} & \textbf{52.5\%} & \textbf{82.6\%} \\
\bottomrule
\end{tabular*}
\caption{Accuracy on 17 large-graph tasks. Local, Trav., and Opt.\ denote local structural queries, graph traversal, and combinatorial optimization. Bold and underline mark best and second-best.}
\label{tab:main}
\end{table*}

\subsection{Attention-Indexed Reading}

Building on Section~\ref{sec:findings}, we design \textbf{A}ttention-\textbf{I}ndexed \textbf{R}eading (\method{}), a training-free diagnostic intervention using a single frozen LLM to separate edge locating from short-context reading. Figure~\ref{fig:air_overview} illustrates how \method{} replaces full-list reading with two phases: collecting relevant edges one neighborhood at a time, then solving over the collected subgraph in a fresh context.

Specifically, the full edge list $L$ is prefilled once and kept in the KV cache. During collection, the model explores the connected component of the starting node $v_0$ in breadth-first order, tracking visited nodes and issuing a lookup for each frontier node. On each lookup, a simple controller queries the cached prefix with calibrated heads $\mathcal{H}$ to select up to $k$ top-ranked candidate edges in input order. The same model then re-encodes those candidates in short slices of size $g$ to verify incident edges and append them to the collected edges; once traversal ends, it answers the question over the deduplicated subgraph in a fresh context. By default, we use four calibrated heads, $k=32$ candidate edges per lookup, slice size $g=8$, and a 10K-token collection budget, with the full procedure detailed in Algorithm~\ref{alg:air} in Appendix~\ref{app:air}.

\subsection{Main Results}

Table~\ref{tab:main} reports accuracy on 17 large-graph tasks where small relevant subgraphs sit inside roughly 1K unrelated edges, showing that separating edge locating from short-context reading recovers nearly all lost accuracy. On Qwen3-8B, \method{} raises overall accuracy from 20.5\% to 82.6\%, matching direct solving on the exact relevant subgraph at 82.9\%. Qwen3-4B improves similarly from 20.5\% to 77.1\%, surpassing Graph-CoT on Qwen3-8B at 62.8\%, while supplying Qwen3-8B's collected subgraphs to GraphWiz-SFT lifts its accuracy from 16.3\% to 44.5\%. Across categories, \method{} matches Graph-CoT on local queries while opening wide margins on traversal and optimization, where having the collected subgraph in one context benefits multi-step reasoning.

We further conduct ablation studies to examine the role of each component in \method{}. Replacing iterative collection with single-shot retrieval misses intermediate edges revealed during traversal and lowers accuracy substantially. With the collection loop and short-context reading held fixed, calibrated attention heads perform comparably to exact node matching and iterative BM25 on edge lists, while random heads drop Qwen3-8B accuracy to 0.3\%. These results show that iterative collection and short-context reading drive the accuracy gains, and that the frozen model's own attention heads suffice as an index for edge locating without an external retriever. In addition, breadth-first collection keeps consecutive hops together to aid solving, whereas shuffling the collected edges degrades accuracy. Full per-task, ablation, ordering, token-cost, and runtime analyses appear in Appendix~\ref{app:extended}.

\subsection{Generalization and Limits}
\label{sec:expansion}

\begin{table}[!htb]
\centering\footnotesize
\setlength{\tabcolsep}{0pt}
\renewcommand{\arraystretch}{1.00}
\begin{tabularx}{\linewidth}{@{}l@{\hspace{3pt}}*{6}{>{\centering\arraybackslash}X}@{}}
\toprule
\multirow{2}{*}{Network} & \multicolumn{2}{c}{Qwen3-8B} & \multicolumn{2}{c}{Qwen3-14B} & \multicolumn{2}{c}{Qwen3.5-9B} \\
\cmidrule(lr){2-3}\cmidrule(lr){4-5}\cmidrule(l){6-7}
& Full & \method{} & Full & \method{} & Full & \method{} \\
\midrule
Citation & 25.0\% & 43.8\% & 15.6\% & 65.6\% & 28.1\% & 68.8\% \\
Social & 56.2\% & 81.2\% & 87.5\% & 78.1\% & 93.8\% & 96.9\% \\
Web & 65.6\% & 65.6\% & 62.5\% & 84.4\% & 78.1\% & 87.5\% \\
Road & 28.1\% & 71.9\% & 40.6\% & 81.2\% & 75.0\% & 81.2\% \\
\midrule
Overall & 43.8\% & 65.6\% & 51.6\% & 77.3\% & 68.8\% & 83.6\% \\
\bottomrule
\end{tabularx}
\caption{Accuracy of full-list reading and \method{} across four real-world networks.}
\label{tab:domains}
\end{table}

These gains extend to real-world networks and additional public benchmarks. Table~\ref{tab:domains} shows that across 128 matched real-world questions in four domains, \method{} outperforms full-list reading in 10 of 12 model-domain pairs and raises accuracy by 14.8 to 25.8 percentage points on Qwen3-8B, Qwen3-14B, and Qwen3.5-9B, especially on citation and road networks with scattered paths. On 1K-edge public benchmarks, \method{} improves Qwen3-8B accuracy from 9.8\% to 41.0\% on NLGraph-hard and from 22.8\% to 94.0\% on GraphQA, while global tasks such as NLGraph-hard topological sorting remain unsolved even with exact edges.

\begin{figure}[t]
\centering
\includegraphics[width=0.90\linewidth]{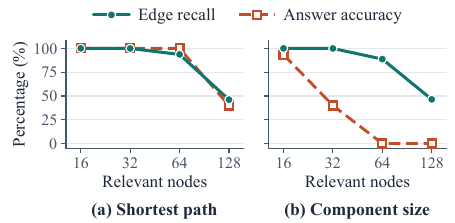}
\caption{Edge recall and answer accuracy of \method{} on Qwen3-8B as the relevant subgraph grows.}
\label{fig:search}
\end{figure}

To test this boundary directly, we hold unrelated edges and the solver output limit fixed and compare two single-integer tasks on the same undirected graph family as the relevant subgraph grows: shortest path, where breadth-first search can stop once the target is reached, and component size, which must traverse every reachable branch. As Figure~\ref{fig:search} shows, \method{} solves both tasks reliably at small sizes, yet accuracy drops far earlier on component size than on shortest path even while edge recall remains near-perfect for both; only at larger sizes does edge recall itself decline.

Restricting to exact inputs rules out imperfect collection: at 32 nodes, Qwen3-8B solves every shortest-path instance while dropping below half on component size from truncation and wrong counts, and supplying the exact graph in breadth-first order shows the same separation. Therefore, better information access recovers accuracy only up to the model's state-maintenance capacity; once the relevant subgraph requires tracking a larger intermediate state, failures persist even with exact edges.

\section{Related Work}
\label{sec:related}

\paragraph{LLM Graph Reasoning.}
Prior studies document accuracy drops as textual graphs grow or change representation~\citep{wang2023nlgraph,guo2023gpt4graph,fatemi2024talk,tang2025grapharena,maurya2026estgraph}, with recent behavioral analyses highlighting working-memory limits, redundant self-verification, and lost state~\citep{zhang2026gralgobench,zhang-zeng-2026-tokens}. Prior remedies train specialized graph solvers via fine-tuning, preference optimization, reinforcement learning, or topology-aware attention~\citep{chen2024graphwiz,guo2025g1,zhuo2026tracer}, or delegate traversal to external tools~\citep{jin2024graphcot,wang2025graphtool} and multi-agent partitioning~\citep{hu2024graphagent,wang2025graphcogent,li2026graphdc}. By contrast, we dissect failures inside a single frozen LLM via attention, KV-cache, and state interventions, separating information-access from state-maintenance bottlenecks.

\paragraph{Attention and KV Caches.}
Long-context LLMs degrade amid irrelevant context and long inputs even with perfect retrieval~\citep{liu2024lost,hsieh2024ruler,du-etal-2025-context}, while single-shot retrieval from the question~\citep{lewis2020rag,robertson2009bm25} misses intermediate edges revealed only during traversal. Mechanistic studies examine retrieval and re-ranking heads~\citep{wu2025retrieval,zhang2025qrhead}, compressed retrieval-head keys for later queries~\citep{ma2026headmem}, latent knowledge beyond outputs~\citep{orgad2025llmsknow}, and in-place KV compression~\citep{zhang2023h2o,li2024snapkv,xiao2024streamingllm}. In multi-step graph traversal, we show that specialized heads locate relevant edges in long lists, yet cached KV entries cannot be reliably read in place without fresh short-context encoding.

\section{Conclusion}
\label{sec:conclusion}

We decomposed large-graph reasoning failures into two bottlenecks: information access and state maintenance. Across open-weight, post-trained, and frontier models, specialized heads locate relevant edges amid unrelated edges, yet long-context KV entries cannot be reliably read in place; on clean relevant graphs, growing size and deeper reasoning still degrade accuracy as state errors propagate. Attention-Indexed Reading (\method{}) separates edge locating from short-context reading to recover near-exact accuracy on small relevant subgraphs while exposing persistent state-maintenance limits on larger ones. Our results suggest that large-graph reasoning requires distinct solutions for both bottlenecks: inference-time indexing mitigates access failures, whereas maintaining and revising structured intermediate states remains an open challenge for future architectures and training.

\clearpage
\section*{Limitations}

Our study focuses on static graphs represented in textual forms, including edge lists, adjacency lists, and natural-language descriptions. Extending this diagnostic framework to dynamic graphs or visual and multimodal graph representations remains an open direction. While we conduct fine-grained attention, KV-cache, and state interventions across open-weight models with both dense and hybrid attention, frontier API models expose only final text outputs. Directly verifying whether proprietary architectures exhibit identical internal head and cache dynamics awaits greater model transparency.

\section*{Ethics Statement}

This work studies algorithmic graph reasoning exclusively using synthetic graphs and publicly available academic benchmarks, without human-subject data, personal identifiers, or sensitive user information. We foresee no direct negative societal impacts from analyzing internal reasoning bottlenecks in language models. During manuscript preparation, AI assistants were used solely for language polishing and routine code formatting; all research ideas, experimental designs, analyses, and claims were conceived, verified, and approved by the authors.

\bibliography{refs}

\appendix
\raggedbottom
\setcounter{dbltopnumber}{3}
\setcounter{topnumber}{2}
\setcounter{bottomnumber}{1}
\setcounter{totalnumber}{3}
\renewcommand{\topfraction}{0.80}
\renewcommand{\dbltopfraction}{0.88}
\renewcommand{\bottomfraction}{0.85}
\renewcommand{\textfraction}{0.08}
\renewcommand{\floatpagefraction}{0.75}
\renewcommand{\dblfloatpagefraction}{0.8}

\section{Experimental Setup}
\label{app:audit}

\subsection{Benchmarks}

\paragraph{Diagnostic Tasks.}
Section~\ref{sec:scaling} evaluates six diagnostic tasks designed to separate adding unrelated edges from enlarging clean relevant graphs. Three tasks query the source node's connected component: directed reachability asks whether a directed path connects source to target, shortest path counts edges on a shortest unweighted path, and component size counts nodes in the source's connected component including the source itself. Three tasks query the whole graph: component count counts all connected components in the graph, directed acyclic graph longest path asks for the maximum total edge weight from source to target, and topological sorting requires a valid ordering of all nodes that places every edge's source before its destination.

\paragraph{Synthetic Graphs.}
We construct two synthetic graph series matching the two growth settings defined in Section~\ref{sec:formulation}. To add unrelated edges, we generate 20 base graphs of 12 nodes and 10 to 16 edges, preserve their original edge order, and interleave vertex-disjoint unrelated edges across seven counts from 0 to 2K for 60 fixed questions per length, with a 16K output limit. To enlarge clean relevant graphs with no unrelated edges, we sample six questions per task across five sizes from 6 to 64 nodes for 18 questions per size, with a 16K output limit at 6 and 12 nodes and a 32K output limit from 24 to 64 nodes.

\paragraph{Real-World Graphs.}
We apply the same two growth settings to citation, social, web, and road networks, sampling 16 base graphs per domain with fixed task mixes. Both settings use a 16K output limit across 1K, 2K, and 4K added unrelated edges and 16, 32, 64, and 128 clean relevant nodes, raised to 32K at 32 or more nodes for topological sorting, DAG longest path, and component count. By domain, citation graphs evaluate directed reachability, topological sorting, and longest path in the source's weak component, while social graphs test common neighbors, shortest path, and induced-subgraph component count. Web graphs test reachability, cycle detection, and strongly connected component size, and road graphs test weighted shortest path and hop-bounded reachability.

\paragraph{Public Benchmarks.}
Table~\ref{tab:tasks} summarizes the 17 tasks evaluated in Section~\ref{sec:air}, grouped by benchmark source and the Section~\ref{sec:setup} taxonomy of local structural queries, graph traversal, and combinatorial optimization. Each task contains 100 questions that place a small relevant subgraph of 10 to 51 edges on average inside roughly 1K input edges, and each question specifies a starting \mbox{node} even when querying a component-level property. Task-specific verifiers check integer, boolean, node-set, or ordering outputs against ground truth; for maximum clique and maximum independent set, any valid node subset of maximum size is accepted. Appendix~\ref{app:extended} additionally places problems from NLGraph-hard and GraphQA inside 1K- and 2K-edge lists to test transfer across benchmarks.

\begin{table}[htbp]
  \centering\footnotesize
  \setlength{\tabcolsep}{0pt}
  \renewcommand{\arraystretch}{1.00}
  \begin{tabular*}{\columnwidth}{@{\extracolsep{\fill}}lcccc@{}}
    \toprule
    \multirow{2}{*}{Category} & \multirow{2}{*}{Tasks} & \multirow{2}{*}{Questions} & \multicolumn{2}{c}{Mean edge count} \\
    \cmidrule(lr){4-5}
    & & & Input & Relevant \\
    \midrule
    \tablegroup{5}{l}{\textbf{Synthetic}} \\
    Local        & 5 & 500 & 1{,}013 & 26 \\
    Traversal    & 6 & 600 & 1{,}007 & 14 \\
    Optimization & 2 & 200 & 1{,}005 & 10 \\
    \midrule
    \tablegroup{5}{l}{\textbf{GraphArena}} \\
    Traversal    & 2 & 200 & 1{,}016 & 51 \\
    Optimization & 2 & 200 & 1{,}019 & 48 \\
    \bottomrule
  \end{tabular*}
  \caption{Summary of the 17 large-graph tasks by benchmark source and category.}
  \label{tab:tasks}
\end{table}

\begin{table*}[tbp]
  \centering\footnotesize
  \setlength{\tabcolsep}{0pt}
  \renewcommand{\arraystretch}{1.00}
  \begin{tabular*}{\textwidth}{@{\extracolsep{\fill}}lclllcccc@{}}
    \toprule
    \multirow{2}{*}{Model} & \multirow{2}{*}{Params} & \multirow{2}{*}{Backbone} & \multirow{2}{*}{Mode} & \multicolumn{5}{c}{Decoding configuration} \\
    \cmidrule(lr){5-9}
    & & & & Strategy & $T$ & Top-$p$ & Top-$k$ & Penalty \\
    \midrule
    \tablegroup{9}{l}{\textbf{Open-weight LLMs}} \\
    Qwen3-4B              & 4B  & Dense attention  & Reasoning & Sampled & 0.6 & 0.95 & 20 & -- \\
    Qwen3-8B              & 8B  & Dense attention  & Reasoning & Sampled & 0.6 & 0.95 & 20 & -- \\
    Qwen3-14B             & 14B & Dense attention  & Reasoning & Sampled & 0.6 & 0.95 & 20 & -- \\
    Qwen3-32B             & 32B & Dense attention  & Reasoning & Sampled & 0.6 & 0.95 & 20 & -- \\
    Qwen3.5-4B            & 4B  & Hybrid attention & Reasoning & Sampled & 1.0 & 0.95 & 20 & 1.5 \\
    Qwen3.5-9B            & 9B  & Hybrid attention & Reasoning & Sampled & 1.0 & 0.95 & 20 & 1.5 \\
    Qwen3.5-27B           & 27B & Hybrid attention & Reasoning & Sampled & 1.0 & 0.95 & 20 & 1.5 \\
    DeepSeek-R1-Distill-Llama-8B & 8B  & Dense attention  & Reasoning & Sampled & 0.6 & 0.95 & -- & -- \\
    Llama-3.1-8B-Instruct & 8B  & Dense attention  & Direct    & Greedy  & 0.0 & --   & -- & -- \\
    \midrule
    \tablegroup{9}{l}{\textbf{Post-trained graph solvers}} \\
    G1-7B                 & 7B  & Qwen2.5-7B       & Reasoning & Sampled & 0.6 & 0.95 & 30 & -- \\
    GraphWiz-SFT          & 8B  & Qwen3-8B         & Direct    & Greedy  & 0.0 & --   & -- & -- \\
    TRACER-SFT            & 8B  & Llama-3.1-8B     & Direct    & Greedy  & 0.0 & --   & -- & -- \\
    TRACER-RL             & 8B  & Llama-3.1-8B     & Direct    & Greedy  & 0.0 & --   & -- & -- \\
    \bottomrule
  \end{tabular*}
  \caption{Local models and their default decoding configurations. Penalty denotes presence penalty, and dashes mark unused options.}
  \label{tab:local_models}
\end{table*}

\subsection{Evaluated Models}
Table~\ref{tab:local_models} details the 13 local open-weight LLMs and post-trained graph solvers run via vLLM~\citep{kwon2023vllm} using official HuggingFace checkpoints under \texttt{Qwen}, \texttt{meta-llama}, and \texttt{deepseek-ai}. Each model follows its official recommended decoding configuration, with \mbox{min-$p=0$} for Qwen3 and Qwen3.5: reasoning models use stochastic sampling to avoid greedy repetition \mbox{loops,} whereas direct instruct models and post-trained solvers use greedy decoding. In synthetic graph-growth runs, per-request sampling seeds derive deterministically from graph or pair IDs, and Appendix~\ref{app:v7_controls} compares greedy and uniform sampled decoding on matched subsets. For brevity, later tables shorten Llama-3.1-8B-Instruct and DeepSeek-R1-Distill-Llama-8B to Llama-3.1-8B and R1-Distill-8B.

Table~\ref{tab:api_models} lists the six frontier API models across five providers, evaluated in December 2026 via single-user-message calls under provider default decoding with a 16K or 32K output limit while omitting temperature, \mbox{top-$p$}, seed, and reasoning toggles.

\begin{table}[htbp]
  \centering\footnotesize
  \setlength{\tabcolsep}{0pt}
  \renewcommand{\arraystretch}{1.00}
  \begin{tabular*}{\columnwidth}{@{\extracolsep{\fill}}lll@{}}
    \toprule
    Model & Provider & API identifier \\
    \midrule
    GPT-6-Astra         & OpenAI    & \texttt{gpt-6-astra} \\
    GPT-6.1-Sol         & OpenAI    & \texttt{gpt-6.1-sol} \\
    Claude-Sonnet-5.6   & Anthropic & \texttt{claude-sonnet-5-6} \\
    Gemini-4-Hydrogen   & Google    & \texttt{gemini-4-hydrogen} \\
    DeepSeek-V4.1-Flash & DeepSeek  & \texttt{deepseek-v4.1-flash} \\
    GLM-5.3-Flash       & Zhipu AI  & \texttt{glm-5.3-flash} \\
    \bottomrule
  \end{tabular*}
  \caption{Frontier API models and API identifiers.}
  \label{tab:api_models}
\end{table}

\begin{table*}[tbp]
  \centering\small
  \setlength{\tabcolsep}{1.6pt}
  \renewcommand{\arraystretch}{1.00}
  \begin{tabular*}{\textwidth}{@{\extracolsep{\fill}}l*{8}{c}!{\hspace{5pt}}ccc@{}}
    \toprule
    \multirow{2}{*}{Model} & \multicolumn{8}{c}{Accuracy by number of unrelated edges} & \multicolumn{3}{c}{Error rates} \\
    \cmidrule(lr){2-9}\cmidrule(lr){10-12}
    & \makebox[28pt][c]{0} & \makebox[28pt][c]{50} & \makebox[28pt][c]{100} & \makebox[28pt][c]{250} & \makebox[28pt][c]{500} & \makebox[28pt][c]{1K} & \makebox[28pt][c]{2K} & \makebox[28pt][c]{Mean} & Truncated & Invalid & Wrong \\
    \midrule
    Qwen3-4B & 80.0\% & 65.0\% & 46.7\% & 33.3\% & 13.3\% & 3.3\% & 3.3\% & 35.0\% & 24.0\% & 25.7\% & 15.2\% \\
    Qwen3-8B & 100.0\% & 91.7\% & 90.0\% & 58.3\% & 51.7\% & 28.3\% & 26.7\% & 63.8\% & 15.7\% & 0.0\% & 20.5\% \\
    Qwen3-14B & 100.0\% & 96.7\% & 90.0\% & 56.7\% & 48.3\% & 31.7\% & 31.7\% & 65.0\% & 11.9\% & 0.0\% & 23.1\% \\
    Qwen3-32B & 100.0\% & 90.0\% & 86.7\% & 68.3\% & 43.3\% & 38.3\% & 35.0\% & 66.0\% & 7.1\% & 4.5\% & 22.4\% \\
    \midrule
    Qwen3.5-4B & 100.0\% & 83.3\% & 75.0\% & 56.7\% & 30.0\% & 18.3\% & 20.0\% & 54.8\% & 41.9\% & 1.2\% & 2.1\% \\
    Qwen3.5-9B & 100.0\% & 86.7\% & 78.3\% & 58.3\% & 40.0\% & 35.0\% & 18.3\% & 59.5\% & 36.7\% & 0.0\% & 3.8\% \\
    Qwen3.5-27B & 100.0\% & 98.3\% & 90.0\% & 71.7\% & 71.7\% & 66.7\% & 53.3\% & 78.8\% & 17.6\% & 0.7\% & 2.9\% \\
    \midrule
    Llama-3.1-8B & 50.0\% & 23.3\% & 13.3\% & 13.3\% & 10.0\% & 10.0\% & 10.0\% & 18.6\% & 12.6\% & 20.2\% & 48.6\% \\
    R1-Distill-8B & 83.3\% & 56.7\% & 43.3\% & 21.7\% & 13.3\% & 13.3\% & 15.0\% & 35.2\% & 30.2\% & 4.5\% & 30.0\% \\
    \bottomrule
  \end{tabular*}
  \captionsetup{skip=4pt}
  \caption{Accuracy and overall error rates across open-weight LLMs as unrelated edges increase.}
  \label{tab:m1a20_full}
\end{table*}

\subsection{Evaluation Protocol}
In graph-growth evaluations, our main accuracy metric requires the requested answer format and, for reasoning models, a closed reasoning block. Responses that reach the output limit are counted separately as truncated, and we also check whether relaxing the format requirement to extract answers from malformed replies changes the conclusions. As summarized in Figure~\ref{fig:paired}, paired 95\% confidence intervals are estimated by bootstrapping 5{,}000 times over base graphs or matched groups while keeping all conditions for each unit together. All local experiments run on eight 24\,GB RTX 4090 GPUs and eight 32\,GB RTX 5090 GPUs, and representative prompts for all task families appear in Appendix~\ref{app:prompts}.

\section{Graph-Growth Results}
\label{app:m1_m2}

\subsection{Growth of Unrelated Edges}

Tables~\ref{tab:m1a20_full} and~\ref{tab:growth}a extend Figure~\ref{fig:scaling}a to all nine open-weight LLMs and per-task accuracy as unrelated edges grow from 0 to 2K across 420 runs per model. Every model degrades steadily as unrelated edges accumulate, and component size is the hardest task for eight of the nine models.

\begin{table*}[tbp]
  \centering\footnotesize
  \setlength{\tabcolsep}{0pt}
  \renewcommand{\arraystretch}{1.00}
  \begin{tabular*}{\textwidth}{@{\extracolsep{\fill}}lcccc!{\hspace{4pt}}cccc@{}}
    \toprule
    \multirow{2}{*}{Model} & \multicolumn{4}{c}{(a) Adding unrelated edges} & \multicolumn{4}{c}{(b) Enlarging clean relevant graphs} \\
    \cmidrule(r{4pt}){2-5}\cmidrule(l{4pt}){6-9}
    & Reachability & Shortest path & Component size & Mean
    & Component count & Longest path & Topological sort & Mean \\
    \midrule
    Qwen3-4B & \underline{10.7\%} & 60.0\% & 34.3\% & 35.0\% & 56.7\% & 66.7\% & \underline{53.3\%} & 58.9\% \\
    Qwen3-8B & 77.9\% & 72.9\% & \underline{40.7\%} & 63.8\% & 70.0\% & 66.7\% & \underline{53.3\%} & 63.3\% \\
    Qwen3-14B & 85.0\% & 65.7\% & \underline{44.3\%} & 65.0\% & 70.0\% & 66.7\% & \underline{56.7\%} & 64.4\% \\
    Qwen3-32B & 77.9\% & 74.3\% & \underline{45.7\%} & 66.0\% & 76.7\% & 73.3\% & \underline{63.3\%} & 71.1\% \\
    \midrule
    Qwen3.5-4B & 68.6\% & 65.0\% & \underline{30.7\%} & 54.8\% & 73.3\% & 83.3\% & \underline{60.0\%} & 72.2\% \\
    Qwen3.5-9B & 77.1\% & 62.9\% & \underline{38.6\%} & 59.5\% & 90.0\% & 83.3\% & \underline{60.0\%} & 77.8\% \\
    Qwen3.5-27B & 95.0\% & 82.1\% & \underline{59.3\%} & 78.8\% & 96.7\% & 86.7\% & \underline{80.0\%} & 87.8\% \\
    \midrule
    Llama-3.1-8B & 37.1\% & 15.7\% & \underline{2.9\%} & 18.6\% & \underline{13.3\%} & \underline{13.3\%} & 16.7\% & 14.4\% \\
    R1-Distill-8B & 52.1\% & 39.3\% & \underline{14.3\%} & 35.2\% & 43.3\% & 56.7\% & \underline{30.0\%} & 43.3\% \\
    \bottomrule
  \end{tabular*}
  \captionsetup{skip=6pt}
  \caption{Per-task accuracy when adding unrelated edges or enlarging clean relevant graphs. Underlines mark the lowest score per model in each setting.}
  \label{tab:growth}
\end{table*}

\begin{table*}[tbp]
\begin{minipage}[t]{\columnwidth}\vspace{0pt}
  \centering\scriptsize
  \setlength{\tabcolsep}{0pt}
  \renewcommand{\arraystretch}{1.03}
  \begin{tabularx}{\linewidth}{@{}l@{\hspace{3pt}}*{6}{>{\centering\arraybackslash}X}@{}}
    \toprule
    \multirow{2}{*}{Model} & \multicolumn{2}{c}{0 added} & \multicolumn{2}{c}{1K added} & \multicolumn{2}{c}{2K added} \\
    \cmidrule(lr){2-3}\cmidrule(lr){4-5}\cmidrule(lr){6-7}
    & Yes & No & Yes & No & Yes & No \\
    \midrule
    Qwen3-4B & 55.6\% & 36.4\% & 0.0\% & 0.0\% & 0.0\% & 0.0\% \\
    Qwen3-8B & 100.0\% & 100.0\% & 66.7\% & 54.5\% & 22.2\% & 45.5\% \\
    Qwen3-14B & 100.0\% & 100.0\% & 55.6\% & 100.0\% & 44.4\% & 90.9\% \\
    Qwen3-32B & 100.0\% & 100.0\% & 44.4\% & 54.5\% & 44.4\% & 63.6\% \\
    \midrule
    Qwen3.5-4B & 100.0\% & 100.0\% & 22.2\% & 45.5\% & 11.1\% & 36.4\% \\
    Qwen3.5-9B & 100.0\% & 100.0\% & 66.7\% & 36.4\% & 0.0\% & 45.5\% \\
    Qwen3.5-27B & 100.0\% & 100.0\% & 88.9\% & 100.0\% & 77.8\% & 72.7\% \\
    \midrule
    Llama-3.1-8B & 100.0\% & 0.0\% & 44.4\% & 18.2\% & 44.4\% & 18.2\% \\
    R1-Distill-8B & 88.9\% & 90.9\% & 33.3\% & 27.3\% & 0.0\% & 63.6\% \\
    \bottomrule
  \end{tabularx}
  \captionsetup{skip=6pt}
  \caption{Reachability accuracy for reachable (Yes) and unreachable (No) pairs as unrelated edges increase.}
  \label{tab:m0_polarity}
\end{minipage}\hfill%
\begin{minipage}[t]{\columnwidth}\vspace{0pt}
  \centering\scriptsize
  \setlength{\tabcolsep}{0pt}
  \renewcommand{\arraystretch}{1.03}
  \begin{tabularx}{\linewidth}{@{}l@{\hspace{3pt}}*{6}{>{\centering\arraybackslash}X}@{}}
    \toprule
    \multirow{2}{*}{Model} & \multicolumn{5}{c}{Relevant nodes} & \multirow{2}{*}{Mean} \\
    \cmidrule(lr){2-6}
    & 6 & 12 & 24 & 48 & 64 & \\
    \midrule
    Qwen3-4B & 100.0\% & 100.0\% & 77.8\% & 11.1\% & 5.6\% & 58.9\% \\
    Qwen3-8B & 100.0\% & 100.0\% & 88.9\% & 5.6\% & 22.2\% & 63.3\% \\
    Qwen3-14B & 100.0\% & 100.0\% & 88.9\% & 27.8\% & 5.6\% & 64.4\% \\
    Qwen3-32B & 100.0\% & 100.0\% & 100.0\% & 44.4\% & 11.1\% & 71.1\% \\
    \midrule
    Qwen3.5-4B & 100.0\% & 100.0\% & 100.0\% & 50.0\% & 11.1\% & 72.2\% \\
    Qwen3.5-9B & 100.0\% & 100.0\% & 100.0\% & 55.6\% & 33.3\% & 77.8\% \\
    Qwen3.5-27B & 100.0\% & 100.0\% & 100.0\% & 94.4\% & 44.4\% & 87.8\% \\
    \midrule
    Llama-3.1-8B & 50.0\% & 16.7\% & 5.6\% & 0.0\% & 0.0\% & 14.4\% \\
    R1-Distill-8B & 100.0\% & 77.8\% & 33.3\% & 5.6\% & 0.0\% & 43.3\% \\
    \bottomrule
  \end{tabularx}
  \captionsetup{skip=6pt}
  \caption{Accuracy across open-weight LLMs when enlarging clean relevant graphs.}
  \label{tab:state_scaling}
\end{minipage}
\end{table*}

Table~\ref{tab:m1a20_full} also shows that comparable aggregate accuracy can mask distinct failure modes. Qwen3-32B fails mostly through wrong answers with valid format, whereas Qwen3.5-9B rarely answers incorrectly yet frequently reaches the output limit. Qwen3-4B is the only model scoring lowest on reachability and produces many replies with invalid format. If we relax the format requirement and score answers extracted from those replies, Qwen3-4B's mean accuracy rises from 35.0\% to 57.6\% and Qwen3-32B's from 66.0\% to 69.3\%, while all other models change by at most two percentage points, confirming that strict formatting does not drive the overall degradation. Table~\ref{tab:m0_polarity} further splits reachability into 9 reachable Yes pairs and 11 unreachable No pairs per length. As unrelated edges accumulate, Qwen3-14B retains most No answers while missing more Yes pairs, indicating that unrelated edges mainly cause missed paths instead of spurious positives on reasoning models. By contrast, Llama-3.1-8B answers all Yes pairs on the original graphs yet misses every No case, reflecting a strong Yes bias.

\subsection{Growth of Clean Relevant Graphs}

Tables~\ref{tab:growth}b and~\ref{tab:state_scaling} extend Figure~\ref{fig:scaling}c to all nine open-weight LLMs as clean relevant graphs grow from 6 to 64 nodes. Larger reasoning models sustain high accuracy to larger graph sizes, yet every model declines consistently and even the strongest falls below 50\% by 64 nodes; Llama-3.1-8B \mbox{scores} lowest on component count and DAG longest path, whereas the other eight models score lowest on topological sorting.

\begin{table}[t]
  \centering\footnotesize
  \setlength{\tabcolsep}{0pt}
  \renewcommand{\arraystretch}{1.02}
  \begin{tabular*}{\linewidth}{@{\extracolsep{\fill}}lcccc@{}}
    \toprule
    \multirow{2}{*}{Model} & \multicolumn{2}{c}{Accuracy} & \multicolumn{2}{c}{Error rates at 16K} \\
    \cmidrule(lr){2-3}\cmidrule(lr){4-5}
    & 4K & 16K & Truncated & Wrong \\
    \midrule
    Qwen3-4B & 22.5\% & 49.5\% & 36.0\% & 11.7\% \\
    Qwen3-8B & 21.8\% & 52.6\% & 37.2\% & 8.6\% \\
    Qwen3-14B & 39.1\% & 57.5\% & 36.0\% & 4.0\% \\
    \midrule
    R1-Distill-8B & 22.2\% & 31.7\% & 25.8\% & 32.9\% \\
    Llama-3.1-8B & 16.6\% & 15.4\% & 23.4\% & 39.7\% \\
    \bottomrule
  \end{tabular*}
  \captionsetup{skip=6pt}
  \caption{Accuracy across output limits and error rates at the larger limit.}
  \label{tab:budget_app}
\end{table}

\begin{table*}[tbp]
  \centering\footnotesize
  \setlength{\tabcolsep}{1.1pt}
  \renewcommand{\arraystretch}{1.12}
  \begin{tabular*}{\textwidth}{@{\extracolsep{\fill}}l*{4}{ccc!{\hspace{3pt}}}ccc@{}}
    \toprule
    \multirow{2}{*}{Model} & \multicolumn{3}{c}{Citation} & \multicolumn{3}{c}{Social} & \multicolumn{3}{c}{Web} & \multicolumn{3}{c}{Road} & \multicolumn{3}{c}{All domains} \\
    \cmidrule(lr){2-4}\cmidrule(lr){5-7}\cmidrule(lr){8-10}\cmidrule(lr){11-13}\cmidrule(lr){14-16}
    & Lists & Clean & Both & Lists & Clean & Both & Lists & Clean & Both & Lists & Clean & Both & Lists & Clean & Both \\
    \midrule
    Qwen3-8B & 29.7\% & 39.1\% & 34.4\% & 54.7\% & 76.6\% & 65.6\% & 62.5\% & 67.2\% & 64.8\% & 34.4\% & 73.4\% & 53.9\% & 45.3\% & 64.1\% & 54.7\% \\
    Qwen3-14B & 32.8\% & 53.1\% & 43.0\% & 85.9\% & 84.4\% & 85.2\% & 65.6\% & 78.1\% & 71.9\% & 46.9\% & 81.2\% & 64.1\% & 57.8\% & 74.2\% & 66.0\% \\
    Qwen3-32B & 31.2\% & 50.0\% & 40.6\% & 81.2\% & 82.8\% & 82.0\% & 59.4\% & 76.6\% & 68.0\% & 42.2\% & 84.4\% & 63.3\% & 53.5\% & 73.4\% & 63.5\% \\
    \midrule
    Qwen3.5-4B & 25.0\% & 50.0\% & 37.5\% & 93.8\% & 89.1\% & 91.4\% & 57.8\% & 73.4\% & 65.6\% & 50.0\% & 56.2\% & 53.1\% & 56.6\% & 67.2\% & 61.9\% \\
    Qwen3.5-9B & 40.6\% & 62.5\% & 51.6\% & 95.3\% & 89.1\% & 92.2\% & 79.7\% & 81.2\% & 80.5\% & 68.8\% & 71.9\% & 70.3\% & 71.1\% & 76.2\% & 73.6\% \\
    Qwen3.5-27B & 35.9\% & 48.4\% & 42.2\% & 85.9\% & 90.6\% & 88.3\% & 62.5\% & 65.6\% & 64.1\% & 53.1\% & 39.1\% & 46.1\% & 59.4\% & 60.9\% & 60.2\% \\
    \midrule
    Llama-3.1-8B & 1.6\% & 3.1\% & 2.3\% & 6.2\% & 1.6\% & 3.9\% & 6.2\% & 3.1\% & 4.7\% & 4.7\% & 0.0\% & 2.3\% & 4.7\% & 2.0\% & 3.3\% \\
    \bottomrule
  \end{tabular*}
  \caption{Accuracy across four real-world network domains. Lists adds unrelated edges, Clean enlarges clean relevant graphs, and Both pools the two settings.}
  \label{tab:m2_full}
\end{table*}

\begin{table*}[tbp]
  \centering\footnotesize
  \setlength{\tabcolsep}{1.1pt}
  \renewcommand{\arraystretch}{1.12}
  \begin{tabular*}{\textwidth}{@{\extracolsep{\fill}}l*{3}{ccc!{\hspace{3pt}}}ccc@{}}
    \toprule
    \multirow{2}{*}{Model} & \multicolumn{3}{c}{Relaxed accuracy} & \multicolumn{3}{c}{Truncated} & \multicolumn{3}{c}{Invalid format} & \multicolumn{3}{c}{Wrong answer} \\
    \cmidrule(lr){2-4}\cmidrule(lr){5-7}\cmidrule(lr){8-10}\cmidrule(lr){11-13}
    & Lists & Clean & Both & Lists & Clean & Both & Lists & Clean & Both & Lists & Clean & Both \\
    \midrule
    Qwen3-8B & 46.9\% & 68.8\% & 57.8\% & 19.1\% & 2.7\% & 10.9\% & 3.1\% & 5.1\% & 4.1\% & 32.4\% & 28.1\% & 30.3\% \\
    Qwen3-14B & 57.8\% & 74.2\% & 66.0\% & 10.5\% & 0.8\% & 5.7\% & 0.8\% & 0.4\% & 0.6\% & 30.9\% & 24.6\% & 27.7\% \\
    Qwen3-32B & 56.6\% & 75.4\% & 66.0\% & 3.9\% & 1.6\% & 2.7\% & 11.3\% & 2.0\% & 6.6\% & 31.2\% & 23.0\% & 27.1\% \\
    \midrule
    Qwen3.5-4B & 60.2\% & 70.7\% & 65.4\% & 30.1\% & 20.3\% & 25.2\% & 3.5\% & 3.9\% & 3.7\% & 9.8\% & 8.6\% & 9.2\% \\
    Qwen3.5-9B & 71.5\% & 78.5\% & 75.0\% & 20.3\% & 12.1\% & 16.2\% & 0.4\% & 2.7\% & 1.6\% & 8.2\% & 9.0\% & 8.6\% \\
    Qwen3.5-27B & 63.7\% & 64.1\% & 63.9\% & 32.4\% & 35.5\% & 34.0\% & 4.3\% & 3.1\% & 3.7\% & 3.9\% & 0.4\% & 2.1\% \\
    \midrule
    Llama-3.1-8B & 7.4\% & 5.9\% & 6.6\% & 16.8\% & 3.9\% & 10.4\% & 59.8\% & 83.6\% & 71.7\% & 18.8\% & 10.5\% & 14.6\% \\
    \bottomrule
  \end{tabular*}
  \caption{Format-relaxed accuracy and pooled error rates across the four real-world network domains.}
  \label{tab:m2_errors}
\end{table*}

To isolate the role of output length, Table~\ref{tab:budget_app} compares 4K and 16K output limits across 325 matched questions grouped into 115 base-graph sets. Raising the output limit substantially improves accuracy across all reasoning models while Llama-3.1-8B changes little, showing both why main evaluations require 16K to 32K output limits to avoid premature truncation and that higher limits alone do not eliminate errors on hard instances. At the 16K limit, Qwen3-32B reaches 58.8\% accuracy, nearly matching Qwen3-14B as summarized in Figure~\ref{fig:paired}.

\subsection{Extension to Real-World Graphs}

To verify that both forms of degradation carry over beyond synthetic graphs, Tables~\ref{tab:m2_full} and~\ref{tab:m2_errors} report domain accuracy, format-relaxed accuracy, and pooled error rates across the four real-world network domains introduced in Appendix~\ref{app:audit}, covering 64 questions per domain in each growth setting, or 512 in total. Across all six Qwen models, adding unrelated edges consistently \mbox{yields} lower accuracy than enlarging clean relevant graphs, with the largest gaps appearing on road and citation networks where relevant paths are \mbox{scattered} across long edge lists. Failure modes also diverge by model family: format errors account for most failures on Llama-3.1-8B, whereas reaching the output limit under Qwen3.5's official presence penalty accounts for most failures on Qwen3.5-27B, leaving it below Qwen3.5-9B; uniform $T=0.6$ sampling in Appendix~\ref{app:v7_controls} reverses this order. Appendix~\ref{app:extended} further compares \method{} against full-list reading on matched subsets of these networks.

\begin{table*}[tbp]
  \centering\footnotesize
  \setlength{\tabcolsep}{0pt}
  \renewcommand{\arraystretch}{1.08}
  \begin{tabular*}{\textwidth}{@{\extracolsep{\fill}}lccccccc@{}}
    \toprule
    \multirow{2}{*}{Model}
      & \multicolumn{3}{c}{Ablated heads (Table~\ref{tab:models})}
      & \multicolumn{4}{c}{Ranking heads (Eq.~\ref{eq:score})} \\
    \cmidrule(lr){2-4}\cmidrule(l){5-8}
    & Head A & Head B & Head C & Rank 1 & Rank 2 & Rank 3 & Rank 4 \\
    \midrule
    Qwen3-4B      & (7, 4)   & (9, 29)  & (7, 7)   & (9, 29)  & (7, 4)   & (22, 22) & (3, 5)   \\
    Qwen3-8B      & (7, 4)   & (9, 29)  & (7, 7)   & (22, 22) & (7, 4)   & (9, 29)  & (7, 7)   \\
    Qwen3-14B     & (5, 4)   & (21, 5)  & (21, 7)  & (5, 4)   & (21, 5)  & (21, 7)  & (28, 30) \\
    Qwen3-32B     & (45, 11) & (45, 13) & (45, 8)  & (45, 11) & (45, 13) & (45, 8)  & (58, 11) \\
    Llama-3.1-8B  & (2, 20)  & (16, 20) & (14, 19) & (2, 20)  & (16, 20) & (14, 19) & (4, 16)  \\
    R1-Distill-8B & (2, 20)  & (4, 16)  & (2, 21)  & (2, 20)  & (4, 16)  & (2, 21)  & (2, 22)  \\
    Qwen3.5-9B    & --       & --       & --       & (11, 10) & (15, 2)  & (15, 3)  & (15, 1)  \\
    \bottomrule
  \end{tabular*}
  \caption{Selected locating heads reported as (layer, head) for three-head ablation and four-head edge ranking.}
  \label{tab:heads}
\end{table*}

\begin{table}[t]
  \centering\footnotesize
  \setlength{\tabcolsep}{0pt}
  \renewcommand{\arraystretch}{1.07}
  \begin{tabular*}{\linewidth}{@{\extracolsep{\fill}}lccc@{}}
    \toprule
    \multirow{2}{*}{Model} & \multirow{2}{*}{Intact} & \multicolumn{2}{c}{Disabled heads} \\
    \cmidrule(lr){3-4}
    & & Selected & Random \\
    \midrule
    Qwen3-4B & 34\% & 6\% & 35\% \\
    Qwen3-8B & 45\% & 4\% & 45\% \\
    Qwen3-14B & 55\% & 4\% & 55\% \\
    Qwen3-32B & 41\% & 21\% & 43\% \\
    Llama-3.1-8B & 41\% & 26\% & 39\% \\
    R1-Distill-8B & 20\% & 14\% & 20\% \\
    \bottomrule
  \end{tabular*}
  \caption{Neighbor lookup recall with all heads active and with three selected or random heads disabled.}
  \label{tab:models}
\end{table}

\section{Information-Access Analyses}
\label{app:probes}

\subsection{Attention Probes}

\paragraph{Locating Heads.}
To examine how edge locating is distributed across attention, we first measure per-head coverage on a 1K-edge list and then rank heads on six held-out forests of 3K edges with 12 queries each. Edge locating concentrates in a small subset of heads: on Qwen3-8B, the median head includes only 2.5\% of incident edges in its top 16, whereas 14 heads each cover over 90\%. Table~\ref{tab:heads} lists the ablated and ranking heads for each model, and Table~\ref{tab:models} evaluates three-head ablation on a separate 1K-edge test for the six dense models, while Appendix~\ref{app:hybrid} separately compares Qwen3.5-9B's two attention pathways. Across all six models, disabling these three selected heads lowers lookup recall substantially, whereas disabling three random heads leaves recall nearly unchanged, confirming that the model relies on these specialized heads to locate incident edges. Ablation disables three heads shared by Qwen3-4B and Qwen3-8B and the three highest-ranked heads on each of the other four models. By contrast, edge locating and \method{} keep all heads active and average normalized scores over the four ranking heads in Table~\ref{tab:heads} via Eq.~\eqref{eq:score}, dividing each head's edge scores by its per-query maximum to stabilize scores across queries and label formats.

\begin{table}[t]
  \centering\footnotesize
  \setlength{\tabcolsep}{0pt}
  \renewcommand{\arraystretch}{1.09}
  \begin{tabularx}{\linewidth}{@{}c@{\hspace{3pt}}*{6}{>{\centering\arraybackslash}X}@{}}
    \toprule
    \multicolumn{1}{@{}l}{\multirow{2}{*}{Edges}} & \multicolumn{2}{c}{Recall} & \multicolumn{2}{c}{Scores} & \multicolumn{2}{c}{Outcome rates} \\
    \cmidrule(lr){2-3}\cmidrule(lr){4-5}\cmidrule(lr){6-7}
    & Top 32 & Answer & Mass & F1 & Exact & At limit \\
    \midrule
    \tablegroup{7}{l}{\textbf{Qwen3-8B}} \\
    100 & 100.0\% & 76.7\% & 37.3\% & 38.6\% & 0.0\% & 25.0\% \\
    500 & 100.0\% & 52.8\% & 27.8\% & 19.3\% & 0.0\% & 69.4\% \\
    1K & 100.0\% & 32.6\% & 23.2\% & 14.1\% & 0.0\% & 69.4\% \\
    3K & 99.7\% & 14.6\% & 18.5\% & 6.8\% & 0.0\% & 77.8\% \\
    \midrule
    \tablegroup{7}{l}{\textbf{Llama-3.1-8B}} \\
    100 & 100.0\% & 68.8\% & 42.8\% & 44.7\% & 0.0\% & 8.3\% \\
    500 & 100.0\% & 52.1\% & 35.2\% & 28.9\% & 0.0\% & 27.8\% \\
    1K & 100.0\% & 33.0\% & 30.9\% & 24.6\% & 2.8\% & 47.2\% \\
    3K & 100.0\% & 20.1\% & 21.5\% & 12.1\% & 0.0\% & 72.2\% \\
    \bottomrule
  \end{tabularx}
  \caption{Attention locating and greedy neighbor readout across input lengths. Mass reports total attention on incident edges; Exact and At limit report exact recovery and truncation.}
  \label{tab:attn_detail}
\end{table}

\paragraph{Readout Mismatch.}
Tables~\ref{tab:attn_detail} through~\ref{tab:probe} detail the mismatch between attention locating and model output in Figure~\ref{fig:attention} across outgoing-neighbor and asserted-edge queries, using direct greedy decoding without reasoning traces. In Table~\ref{tab:attn_detail}, across 36 queries per length as the input list grows from 100 to 3K edges, attention keeps nearly every incident edge in the top 32 even as total attention weight on incident edges roughly halves; meanwhile, output recall and F1 decline continuously, truncation at 512 tokens becomes common, and exact neighbor-set recovery remains near zero. Table~\ref{tab:locate_4k} shows the same separation across all six models at 4K edges, where top-32 locating recall stays at or above 97.7\% while greedy full-list recall does not exceed 24\%. As shown in Table~\ref{tab:probe} across 48 lookups per length, re-encoding those same 32 located edges in a fresh short prompt restores exact neighbor-set recovery on Qwen3-8B, and reading them in four groups of eight with one verification step recovers almost all remaining errors.

\paragraph{Relational Probes.}
To test what information the locating heads capture, Table~\ref{tab:topo} evaluates the top three heads across eight pairwise ranking controls with a chance AUC of 0.5. The controls compare an incident edge against an unrelated entry, a non-incident entry with one digit of the query label changed under Near match, a negated entry naming the query node under Negated, and a reversed direction under Direction. Mention compares two negated entries differing only in whether they name the query node, while Neighbors, Two hops, and Seen first compare two-hop and distant edges under different queries or edge orders. Across all six models, the heads separate incident edges from unrelated and near-match entries reliably, yet fail on negated entries naming the query node, often scoring below chance while still ranking any entry mentioning the query node above one that does not. Direction sensitivity remains modest, and two-hop edges rank near chance. Two additional counterbalanced 1K-edge tests with 72 queries per relation confirm that direction is consistently easier to separate than negation on Qwen3-8B and Llama-3.1-8B. These results show that the locating heads primarily match query-node mentions without reliably encoding the relation itself.

\begin{table}[t]
  \centering\footnotesize
  \setlength{\tabcolsep}{0pt}
  \renewcommand{\arraystretch}{1.07}
  \begin{tabular*}{\linewidth}{@{\extracolsep{\fill}}lcc@{}}
    \toprule
    Model & Top 32 & Greedy answer \\
    \midrule
    Qwen3-4B & 100.0\% & 7\% \\
    Qwen3-8B & 100.0\% & 5\% \\
    Qwen3-14B & 98.4\% & 7\% \\
    Qwen3-32B & 97.7\% & 23\% \\
    Llama-3.1-8B & 99.5\% & 24\% \\
    R1-Distill-8B & 100.0\% & 6\% \\
    \bottomrule
  \end{tabular*}
  \caption{Attention candidate recall and greedy full-list neighbor recall at 4K edges.}
  \label{tab:locate_4k}
\end{table}

\begin{table}[t]
  \centering\footnotesize
  \setlength{\tabcolsep}{0pt}
  \renewcommand{\arraystretch}{1.07}
  \begin{tabular*}{\linewidth}{@{\extracolsep{\fill}}lcccc@{}}
    \toprule
    \multirow{2}{*}{Condition} & \multicolumn{4}{c}{Input edges} \\
    \cmidrule(l){2-5}
    & 500 & 1K & 2K & 4K \\
    \midrule
    Prompt tokens & 5.6K & 11K & 22K & 44K \\
    \midrule
    \tablegroup{5}{l}{\textbf{Recall}} \\
    Top 32 candidates & 100\% & 100\% & 100\% & 100\% \\
    Full list & 64\% & 45\% & 22\% & 5\% \\
    \midrule
    \tablegroup{5}{l}{\textbf{Exact recovery}} \\
    Full list & 13\% & 2\% & 0\% & 0\% \\
    All 32 together & 81\% & 75\% & 79\% & 77\% \\
    Groups of eight, verified & 100\% & 96\% & 100\% & 98\% \\
    \bottomrule
  \end{tabular*}
  \caption{Neighbor recall and exact recovery on Qwen3-8B under full-list readout and short-context candidate reading.}
  \label{tab:probe}
\end{table}

\begin{table*}[t]
  \centering\footnotesize
  \setlength{\tabcolsep}{0pt}
  \renewcommand{\arraystretch}{1.08}
  \begin{tabularx}{\textwidth}{l@{\hspace{5pt}}*{8}{>{\centering\arraybackslash}X}}
    \toprule
    Model & Unrelated & Negated & Near match & Mention & Direction & Neighbors & Two hops & Seen first \\
    \midrule
    Qwen3-4B      & 0.999 & 0.251 & 0.898 & 0.996 & 0.521 & 0.484 & 0.487 & 0.496 \\
    Qwen3-8B      & 0.998 & 0.369 & 0.872 & 0.996 & 0.544 & 0.486 & 0.493 & 0.490 \\
    Qwen3-14B     & 0.997 & 0.469 & 0.850 & 0.996 & 0.674 & 0.551 & 0.533 & 0.535 \\
    Qwen3-32B     & 0.998 & 0.637 & 0.890 & 0.996 & 0.740 & 0.583 & 0.565 & 0.530 \\
    Llama-3.1-8B  & 0.999 & 0.369 & 0.843 & 0.999 & 0.627 & 0.540 & 0.537 & 0.517 \\
    R1-Distill-8B & 0.999 & 0.267 & 0.893 & 0.999 & 0.572 & 0.477 & 0.478 & 0.470 \\
    \bottomrule
  \end{tabularx}
  \caption{Pairwise ranking AUC of the three selected heads across eight relational controls, where chance is 0.5.}
  \label{tab:topo}
\end{table*}

\subsection{KV-Cache Interventions}

\paragraph{Reuse versus Re-Encoding.}
Tables~\ref{tab:kv_full} and~\ref{tab:kv_q14} examine whether isolating the candidate edges inside the KV cache is enough to restore accurate reading across 108 queries per length, drawn as six queries on each of 18 graphs, with Table~\ref{tab:kv_q14} reporting Qwen3-14B at 3K edges. To separate readout errors from missed candidates, we test both guaranteed coverage, corresponding to the oracle candidates in Section~\ref{sec:f2_kv}, and top-32 attention ranking without correcting omissions. Starting from the full long-context cache, Mask hides entries outside the 32 candidates, Copy slices those candidate entries into a smaller cache at their original token positions, and Reposition further rotates the copied keys to consecutive compact positions with an adjacent query. We then compare these reuse procedures against Re-encode, which recomputes the cache from the candidate text while varying candidate spacing and query position.

\begin{table*}[t]
  \centering\footnotesize
  \setlength{\tabcolsep}{1.6pt}
  \renewcommand{\arraystretch}{1.01}
  \begin{tabular*}{\textwidth}{@{\extracolsep{\fill}}lllcccc!{\hspace{4pt}}cccc@{}}
    \toprule
    \multirow{2}{*}{Cache} & \multirow{2}{*}{Positions} & \multirow{2}{*}{Query}
      & \multicolumn{4}{c}{Guaranteed coverage} & \multicolumn{4}{c}{Attention ranking} \\
    \cmidrule(lr){4-7}\cmidrule(lr){8-11}
    & & & Qwen 1K & Qwen 3K & Llama 1K & Llama 3K & Qwen 1K & Qwen 3K & Llama 1K & Llama 3K \\
    \midrule
    Full list & Original & Original & 14.8\% & 0.0\% & 20.4\% & 5.6\% & 14.8\% & 0.0\% & 20.4\% & 5.6\% \\
    Mask & Original & Original & 19.4\% & 1.9\% & 22.2\% & 10.2\% & 10.2\% & 3.7\% & 15.7\% & 1.9\% \\
    Copy & Original & Original & 19.4\% & 3.7\% & 22.2\% & 9.3\% & 11.1\% & 3.7\% & 15.7\% & 1.9\% \\
    Reposition & Compact & Adjacent & 25.9\% & 12.0\% & 17.6\% & 13.0\% & 18.5\% & 5.6\% & 13.0\% & 3.7\% \\
    \midrule
    Re-encode & Original & Original & 10.2\% & 5.6\% & 22.2\% & 9.3\% & 0.9\% & 2.8\% & 5.6\% & 4.6\% \\
    Re-encode & Original & Adjacent & 6.5\% & 6.5\% & 17.6\% & 6.5\% & 1.9\% & 2.8\% & 3.7\% & 2.8\% \\
    Re-encode & Compact & Original & 56.5\% & 38.0\% & 39.8\% & 49.1\% & 45.4\% & 38.9\% & 33.3\% & 38.9\% \\
    Re-encode & Compact & Adjacent & 71.3\% & 76.9\% & 36.1\% & 38.0\% & 54.6\% & 54.6\% & 25.0\% & 30.6\% \\
    \bottomrule
  \end{tabular*}
  \caption{Exact neighbor-set recovery on Qwen3-8B and Llama-3.1-8B across KV-cache reuse and re-encoding conditions.}
  \label{tab:kv_full}
\end{table*}

Summarized at 3K edges in Table~\ref{tab:readout}, every cache-reuse intervention yields low exact recovery across all three models, even after compact repositioning. Fresh re-encoding shows that both recomputation and compact positions are required: keeping the original positional gaps still fails, whereas placing the re-encoded candidates at consecutive \mbox{positions} produces large gains on every model. Placing the query directly after the candidates further helps Qwen3-8B and Qwen3-14B while slightly lowering Llama-3.1-8B, and paired bootstrap intervals on Qwen3-14B confirm that fresh re-encoding outperforms repositioning reliably under both candidate rules.

\begin{table*}[b]
  \centering\footnotesize
  \setlength{\tabcolsep}{0pt}
  \renewcommand{\arraystretch}{1.08}
  \begin{tabular*}{\textwidth}{@{\extracolsep{\fill}}lccccccc@{}}
    \toprule
    \multirow{2}{*}{Model} & \multicolumn{4}{c}{Recomputation in all layers} & \multicolumn{3}{c}{Recomputation in one layer group} \\
    \cmidrule(lr){2-5}\cmidrule(lr){6-8}
    & Neither & Values only & Keys only & Both & Lower third & Middle third & Upper third \\
    \midrule
    Qwen3-8B & 35.8\% & 2.5\% & 18.4\% & 94.7\% & 38.5\% & 30.3\% & 15.2\% \\
    Qwen3-14B & 33.5\% & 1.7\% & 18.8\% & 98.6\% & 32.6\% & 18.8\% & 18.2\% \\
    Llama-3.1-8B & 40.7\% & 5.1\% & 27.3\% & 82.9\% & 11.4\% & 41.2\% & 36.4\% \\
    Qwen3.5-9B & 21.4\% & 1.5\% & 25.2\% & 96.4\% & -- & -- & -- \\
    \bottomrule
  \end{tabular*}
  \caption{Edge recall under selective key-value recomputation. Layer-group columns apply only to dense models with uniform full-attention KV caches.}
  \label{tab:kv_m3a}
\end{table*}

\paragraph{Key-Value Patching.}
To pinpoint which parts of the long-context cache prevent in-place readout, Table~\ref{tab:kv_m3a} selectively recomputes only keys, only values, or both across all layers, or recomputes both within one third of the layers. All conditions fix the same 32 oracle candidates, edge order, query prefix, and 128-token greedy output limit over 108 queries at 3K edges, with Qwen3.5-9B holding its rebuilt linear state fixed. Reused values are copied directly, while reused keys have their original rotation undone and re-applied at the compact positions, keeping FP32 numerical error below $2.0\times 10^{-4}$ across all tested models; both Copy and Reposition retain the shared prompt prefix, including any beginning-of-sequence token required by the tokenizer, together with the selected edge spans and delimiters.

Across all three dense-attention models, recomputing only keys or only values lowers recall below reusing the old cache unchanged; on Qwen3.5-9B, recomputing only values drops recall to 1.5\% while recomputing only keys yields a modest increase from 21.4\% to 25.2\%. By contrast, recomputing both together restores high recall across all four models. Letting $R_{ij}$ denote edge recall with key source $i\in\{0,1\}$ and value source $j\in\{0,1\}$ for original versus compact encoding, the key-value interaction $(R_{11}-R_{01})-(R_{10}-R_{00})$ is positive and large across all four models, with every 95\% confidence lower bound above 80 percentage points. Recomputing both keys and values in only the lower, middle, or upper third of layers also fails to recover recall, indicating that long-context key-value coupling extends across the full depth of the network.

\begin{table*}[t]
  \centering\footnotesize
  \setlength{\tabcolsep}{0pt}
  \renewcommand{\arraystretch}{1.08}
  \begin{tabular*}{\textwidth}{@{\extracolsep{\fill}}lcccccccccc@{}}
    \toprule
    \multirow{2}{*}{Model}
      & \multicolumn{6}{c}{Single-token accuracy}
      & \multicolumn{2}{c}{Calibrated}
      & \multicolumn{2}{c}{AUROC} \\
    \cmidrule(lr){2-7}\cmidrule(lr){8-9}\cmidrule(l){10-11}
    & Full & Copy & Reposition & Values only & Keys only & Re-encode & Reposition & Re-encode & Reposition & Re-encode \\
    \midrule
    Qwen3-8B     & 66.5\% & 57.0\% & 82.5\% & 75.5\% & 79.0\% & 98.5\% & 79.0\% & 98.0\% & 92.9\% &  99.7\% \\
    Qwen3-14B    & 66.5\% & 51.0\% & 65.0\% & 66.5\% & 83.5\% & 96.0\% & 85.0\% & 97.5\% & 92.8\% &  99.9\% \\
    Qwen3.5-9B   & 79.5\% & 73.5\% & 81.0\% & 82.5\% & 86.0\% & 98.5\% & 85.0\% & 99.5\% & 93.1\% & 100.0\% \\
    Llama-3.1-8B & 55.5\% & 50.5\% & 50.0\% & 51.0\% & 58.0\% & 62.5\% & 72.5\% & 81.5\% & 76.9\% &  93.6\% \\
    \bottomrule
  \end{tabular*}
  \caption{Single-token Yes/No adjacency accuracy and AUROC across cache-reuse and re-encoding conditions. Calibrated fits a decision threshold on held-out graphs.}
  \label{tab:e2_single_token}
\end{table*}

\paragraph{Single-Token Adjacency Readout.}
To test whether the gap between cache reuse and re-encoding persists without multi-token neighbor listing, Table~\ref{tab:e2_single_token} evaluates a single-token Yes/No adjacency probe on 18 graphs of 3K edges, pairing 100 true incident edges with 100 non-edges per model. Every condition supplies the same 32 sufficient candidate edges and compares next-token logits for Yes and No without decoding, scoring Yes when the logit difference is strictly positive alongside threshold-free AUROC; Qwen3.5-9B reuses a compact linear state across the five compact conditions. Without generation, fresh re-encoding still outperforms compact repositioning on all four models by 12.5 to 31.0 percentage points in accuracy. Unlike multi-token listing in Table~\ref{tab:kv_m3a}, recomputing keys alone improves over Reposition on three of four models under single-token probing, yet both partial conditions still fall short of full re-encoding. The same pattern holds in AUROC, lifting Llama-3.1-8B from 76.9\% to 93.6\% despite its all-No bias under repositioning and raising the three Qwen models to between 99.7\% and 100.0\%. Fitting a separate scalar threshold per model and condition via six-fold cross-validation grouped by graph narrows the Qwen3-14B gap from 31.0 to 12.5 percentage points, yet Re-encode still leads Reposition by 9.0 to 19.0 percentage points across all four models. All 95\% graph-clustered intervals remain above zero, and leave-one-graph-out gaps span 7.0 to 16.0 percentage points.

\begin{table*}[t]
  \centering\small
  \setlength{\tabcolsep}{1.5pt}
  \renewcommand{\arraystretch}{1.08}
  \begin{tabular*}{\textwidth}{@{\extracolsep{\fill}}l*{4}{cc!{\hspace{4pt}}}cc@{}}
    \toprule
    \multirow{2}{*}{Cache} & \multicolumn{2}{c}{9B recall (128)} & \multicolumn{2}{c}{4B recall (128)} & \multicolumn{2}{c}{4B recall (512)} & \multicolumn{2}{c}{4B exact (512)} & \multicolumn{2}{c}{4B at limit (512)} \\
    \cmidrule(lr){2-3}\cmidrule(lr){4-5}\cmidrule(lr){6-7}\cmidrule(lr){8-9}\cmidrule(lr){10-11}
    & \makebox[23pt][c]{1K} & \makebox[23pt][c]{3K} & \makebox[23pt][c]{1K} & \makebox[23pt][c]{3K} & \makebox[23pt][c]{1K} & \makebox[23pt][c]{3K} & \makebox[23pt][c]{1K} & \makebox[23pt][c]{3K} & \makebox[23pt][c]{1K} & \makebox[23pt][c]{3K} \\
    \midrule
    Full list & 87.5\% & 66.6\% & 25.0\% & 59.8\% & 82.2\% & 63.8\% & 18.5\% & 7.4\% & 98.1\% & 100.0\% \\
    Rebuild both & 97.4\% & 96.4\% & 12.4\% & 12.0\% & 64.7\% & 66.8\% & 8.3\% & 10.2\% & 91.7\% & 87.0\% \\
    Reuse linear state only & 96.8\% & 99.4\% & 37.1\% & 54.8\% & 89.6\% & 97.7\% & 5.6\% & 6.5\% & 100.0\% & 99.1\% \\
    Reuse attention KV only & 47.9\% & 21.4\% & 58.6\% & 35.8\% & 59.2\% & 36.9\% & 22.2\% & 12.0\% & 38.0\% & 48.1\% \\
    Reuse both & 18.0\% & 13.5\% & 9.8\% & 7.8\% & 73.8\% & 61.8\% & 19.4\% & 12.0\% & 97.2\% & 100.0\% \\
    \bottomrule
  \end{tabular*}
  \caption{Hybrid-attention cache interventions on Qwen3.5 models, with output limits in parentheses. Exact measures full neighbor-set recovery after edge extraction.}
  \label{tab:kv_m3c}
\end{table*}

\begin{table*}[t]
  \centering\footnotesize
  \captionsetup{width=.84\textwidth}
  \setlength{\tabcolsep}{0pt}
  \renewcommand{\arraystretch}{1.06}
  \begin{tabular*}{.84\textwidth}{@{\extracolsep{\fill}}lllcccc@{}}
    \toprule
    \multirow{2}{*}{Cache} & \multirow{2}{*}{Positions} & \multirow{2}{*}{Query} & \multicolumn{2}{c}{Guaranteed coverage} & \multicolumn{2}{c}{Attention ranking} \\
    \cmidrule(lr){4-5}\cmidrule(l){6-7}
    & & & Exact & Recall & Exact & Recall \\
    \midrule
    Full list & Original & Original & 4.6\% & 28.0\% & 4.6\% & 28.0\% \\
    Copy & Original & Original & 6.5\% & 27.3\% & 2.8\% & 20.8\% \\
    Reposition & Compact & Adjacent & 10.2\% & 33.5\% & 2.8\% & 17.5\% \\
    \midrule
    Re-encode & Original & Adjacent & 3.7\% & 18.9\% & 0.9\% & 11.7\% \\
    Re-encode & Compact & Original & 64.8\% & 85.3\% & 48.1\% & 82.8\% \\
    Re-encode & Compact & Adjacent & 91.7\% & 98.6\% & 73.1\% & 96.1\% \\
    \bottomrule
  \end{tabular*}
  \caption{Exact neighbor-set recovery and edge recall on Qwen3-14B across KV-cache reuse and re-encoding conditions.}
  \label{tab:kv_q14}
\end{table*}

\subsection{Hybrid-Attention Caches}
\label{app:hybrid}

In the hybrid-attention Qwen3.5 models, linear-attention layers maintain a recurrent state while full-attention layers store per-token KV caches. Table~\ref{tab:kv_m3c} separates these two memory pathways across 108 queries per length by reusing either the long-context linear state or the long-context full-attention cache while rebuilding the other from the 32 oracle candidates. On Qwen3.5-9B, reusing the long-context linear \mbox{state} while rebuilding only the full-attention cache \mbox{preserves} nearly full edge recall at both 1K and 3K edges, whereas keeping the long-context full-attention cache causes a large drop similar to dense-attention models. Additional head and layer checks on Qwen3.5-9B confirm this division. On the same 32 candidate edges, muting one output head in each of two layers at matched relative head positions lowers edge recall by 12.5 to 13.6 percentage points for full attention and by 1.1 to 1.4 percentage points for linear attention. Separately, ranking 128 candidates to keep the top 32 puts full-attention layer 31 ahead of adjacent linear layer 30 by 24.4 percentage points at 1K edges and 35.5 at 3K.

Table~\ref{tab:kv_m3c} also evaluates Qwen3.5-4B from the same generations scored at 128 and 512 tokens to check how output length affects recall and \mbox{exact} recovery. At 1K edges under a 128-token output limit, reusing the full-attention cache scores higher, whereas extending the limit to 512 tokens shifts the advantage back to reusing only the linear state, which reaches high recall at 3K edges. Because none of the Qwen3.5-4B replies meets the required output format, exact neighbor-set recovery in Table~\ref{tab:kv_m3c} is computed after extracting and deduplicating reported edges; even when linear-state reuse recalls nearly every incident edge at 3K edges, extra non-incident edges keep exact neighbor-set recovery low, showing that high recall alone does not yield exact neighbor sets.

\begin{table*}[tbp]
  \centering\footnotesize
  \setlength{\tabcolsep}{0pt}
  \renewcommand{\arraystretch}{1.08}
  \begin{tabular*}{\textwidth}{@{\extracolsep{\fill}}lcccccc@{}}
    \toprule
    \multirow{2}{*}{Setting}
      & \multicolumn{3}{c}{Accuracy}
      & \multicolumn{3}{c}{At limit} \\
    \cmidrule(lr){2-4}\cmidrule(l){5-7}
    & Min-hop & Min-weight & Max-weight & Min-hop & Min-weight & Max-weight \\
    \midrule
    \tablegroup{7}{l}{\textbf{Matched 40 clean DAGs (Qwen3-8B, 32K output limit)}} \\
    Original edge list  & 70.0\% & 57.5\% & 20.0\% & 17.5\% & 32.5\% & 37.5\% \\
    Source-grouped list & 92.5\% & 65.0\% & 20.0\% &  2.5\% & 15.0\% & 15.0\% \\
    \midrule
    \tablegroup{7}{l}{\textbf{All 80 clean DAGs (original edge list)}} \\
    Qwen3-8B (16K limit)   & 73.8\% & 56.3\% & 20.0\% & 17.5\% & 30.0\% & 42.5\% \\
    Qwen3-8B (32K limit)   & 73.8\% & 56.3\% & 20.0\% & 17.5\% & 30.0\% & 32.5\% \\
    Qwen3.5-9B (16K limit) & 71.3\% & 16.3\% & 20.0\% & 28.8\% & 83.8\% & 80.0\% \\
    Qwen3.5-9B (32K limit) & 71.3\% & 17.5\% & 23.8\% & 28.8\% & 82.5\% & 75.0\% \\
    \bottomrule
  \end{tabular*}
  \caption{Accuracy and truncation across path objectives on fixed clean directed acyclic graphs under different input layouts and output limits.}
  \label{tab:v8_horizon}
\end{table*}

\section{State-Maintenance Analyses}
\label{app:state}

\subsection{State Interventions}

\paragraph{Reasoning Depth and Input Layout.}
To separate deeper multi-step state tracking from growing graph size and edge access, Table~\ref{tab:v8_horizon} holds clean directed acyclic graphs fixed across 12 to 64 nodes and varies only the single-integer path objective among minimum-hop, minimum-weight, and maximum-weight paths. Across all 80 graphs, we compare 16K and 32K output limits on the same generation traces for Qwen3-8B and Qwen3.5-9B; on a matched 40-graph subset for Qwen3-8B, we additionally compare the original edge list against a source-grouped adjacency layout that keeps outgoing edges of each node contiguous. On Qwen3-8B across all 80 graphs, switching from minimum-weight paths with a median length of 3 hops to maximum-weight paths with a median length of 23 hops drops accuracy from 56.3\% to 20.0\%, and from 92.7\% to 39.0\% across the 41 graphs where both objectives finish without truncation. Doubling the output limit from 16K to 32K recovers no additional answers. Grouping edges by source node on the matched 40 graphs reduces total generated tokens by 30.6\%, lifts minimum-hop accuracy from 70.0\% to 92.5\%, and cuts maximum-weight truncation from 37.5\% to 15.0\%, allowing 11 of 15 truncated runs to finish within the output limit. Yet none of those 11 turn correct, and maximum-weight accuracy stays at 20.0\%. On Qwen3.5-9B, both weighted objectives exceed 75\% truncation even at 32K and doubling the output limit recovers only four \mbox{answers}, leaving the untruncated depth contrast clearest on Qwen3-8B.

\begin{table}[t]
  \centering\footnotesize
  \setlength{\tabcolsep}{0pt}
  \renewcommand{\arraystretch}{1.08}
  \begin{tabular*}{\linewidth}{@{\extracolsep{\fill}}lccccc@{}}
    \toprule
    \multirow{2}{*}{Model} & \multirow{2}{*}{Cases} & \multicolumn{4}{c}{Accuracy} \\
    \cmidrule(lr){3-6}
    & & Direct & Demo & Gold & Pruned \\
    \midrule
    Qwen3-8B & 120 & 40.8\% & 45.0\% & 56.7\% & 60.8\% \\
    Qwen3-14B & 60 & 53.3\% & 61.7\% & 75.0\% & 71.7\% \\
    Qwen3-32B & 48 & 64.6\% & 58.3\% & 79.2\% & 75.0\% \\
    \midrule
    Qwen3.5-27B & 48 & 85.4\% & 83.3\% & 70.8\% & 37.5\% \\
    R1-Distill-8B & 60 & 11.7\% & 10.0\% & 18.3\% & 15.0\% \\
    \bottomrule
  \end{tabular*}
  \caption{Accuracy under different starting conditions. Demo adds an unrelated worked example, Gold supplies the reference intermediate state, and Pruned also removes processed edges.}
  \label{tab:e1_full}
\end{table}

\paragraph{Reference States.}
To test whether supplying an accurate intermediate search state improves multi-step reasoning beyond generic prompt guidance, we choose a fixed stopping point before running each model: for component size, the reference search expands $\lfloor |V|/6\rfloor$ nodes over all input nodes $V$; for DAG longest path and topological sorting, it processes half the nodes in topological order. Table~\ref{tab:e1_full} compares four starting conditions on the same graphs, using a 16K output limit at the smaller size of each task and 32K at the larger size: Direct solving, adding an unrelated six-node demonstration under Demo, supplying the reference state under Gold, and additionally removing processed edges under Pruned. All three Qwen3 models and R1-Distill-8B improve substantially under Gold over both Direct and Demo, confirming that the gain comes from the intermediate state itself beyond formatting guidance. Qwen3.5-27B exhibits the opposite pattern under its official decoding: supplying a partial state lowers its accuracy, and removing processed edges further reduces accuracy from 70.8\% to 37.5\% while raising truncation from 22.9\% to 54.2\%, because the model repeatedly rechecks the partial graph as illustrated in Appendix~\ref{app:cases}. Appendix~\ref{app:v7_controls} shows that removing the presence penalty closes the gap between Direct and Gold, whereas Pruned still degrades.

\begin{table*}[tbp]
  \centering\footnotesize
  \setlength{\tabcolsep}{1.2pt}
  \renewcommand{\arraystretch}{1.02}
  \begin{tabular*}{\textwidth}{@{\extracolsep{\fill}}l*{2}{ccccc!{\hspace{5pt}}}ccccc@{}}
    \toprule
    \multirow{2}{*}{Model} & \multicolumn{5}{c}{All verified (246)} & \multicolumn{5}{c}{Unchanged reruns (71)} & \multicolumn{5}{c}{Repaired DAG (71)} \\
    \cmidrule(lr){2-6}\cmidrule(lr){7-11}\cmidrule(l){12-16}
    & Pairs & Gold & Test & Lost & Gained & Pairs & Gold & Test & Lost & Gained & Pairs & Gold & Test & Lost & Gained \\
    \midrule
    Qwen3-8B & 60 & 46.7\% & 18.3\% & 18 & 1 & 15 & 46.7\% & 46.7\% & 3 & 3 & 15 & 46.7\% & 6.7\% & 6 & 0 \\
    Qwen3-14B & 60 & 75.0\% & 33.3\% & 27 & 2 & 18 & 77.8\% & 66.7\% & 3 & 1 & 18 & 77.8\% & 11.1\% & 13 & 1 \\
    Qwen3-32B & 48 & 79.2\% & 37.5\% & 23 & 3 & 15 & 86.7\% & 86.7\% & 2 & 2 & 15 & 86.7\% & 13.3\% & 11 & 0 \\
    \midrule
    Qwen3.5-27B & 48 & 70.8\% & 56.2\% & 9 & 2 & 15 & 46.7\% & 60.0\% & 0 & 2 & 15 & 46.7\% & 33.3\% & 2 & 0 \\
    R1-Distill-8B & 30 & 26.7\% & 30.0\% & 3 & 4 & 8 & 25.0\% & 37.5\% & 0 & 1 & 8 & 25.0\% & 25.0\% & 1 & 1 \\
    \bottomrule
  \end{tabular*}
  \caption{Accuracy under single-entry state edits across verified, unchanged-rerun, and repaired subsets. Gold and Test report accuracy before and after each edit; Lost and Gained count switches from correct to wrong or vice versa.}
  \label{tab:edits}
\end{table*}

\paragraph{Single-Entry Edits.}
Holding the graph and question fixed, we next edit a single entry in the reference state and pair each run against the unedited Gold baseline on the same problem, using a subset of instances for Qwen3-8B and R1-Distill-8B. Initial prompt-hash verification across all 246 pairs revealed that 71 DAG longest-path pairs remained textually identical because differing distance-entry order prevented text replacement. We retained those 71 unchanged reruns as a sampling-variance control and repaired the 71 prompts in a separate inference batch by raising one unprocessed optimal-path node's tentative distance by one, checking every prompt hash and single-value edit before execution. Table~\ref{tab:edits} summarizes the complete 246 verified edits reported in Table~\ref{tab:state_controls} alongside the 71 unchanged reruns and the 71 repaired DAG pairs.

On the 71 unchanged reruns, correctness flips in 17 pairs with balanced losses and gains and never yields the true maximum plus one. By contrast, across all 246 verified edits, single-entry changes lower accuracy by 28.3, 41.7, and 41.7 percentage points on Qwen3-8B, Qwen3-14B, and Qwen3-32B, all significant under Holm-adjusted exact McNemar tests at $p < 0.0004$. On DAG longest path alone, the three Qwen3 models drop by 48.0, 70.0, and 68.8 percentage points, and across all 87 edited DAG runs models output the impossible value one above the true maximum 33 times across 14 graphs, compared with zero under direct or unedited solving. For Qwen3.5-27B, the 14.6 percentage point drop has a negative bootstrap interval in Figure~\ref{fig:paired}b yet stays non-significant under the unadjusted exact test at $p = 0.065$, while R1-Distill-8B shows no clear change. In the component-size case cited in Section~\ref{sec:f3_state}, removing \texttt{N4311} from the discovered set of a search from \texttt{N1645} on a 31-node graph keeps both runs within the 16K output limit; Qwen3-14B notes the omission yet still outputs 11 instead of 12, showing that models often follow a corrupted state record even when the graph in context contradicts it.

\subsection{Checkpoint Restarts}

\paragraph{Self-Written Checkpoints.}
To test whether models can write and later reuse their own intermediate state, Table~\ref{tab:m5_self_reset} compares three conditions across the same three tasks at 24 and 48 nodes: Direct solving in one pass under a 32K output limit, Self restarting from the model's own stage-one checkpoint, and Gold restarting from the reference state. We evaluate 60 problems per model for the first four models and reuse the 48 graphs from Table~\ref{tab:e1_full} for Qwen3.5-27B, where Direct receives a full 32K output limit on all 48 questions. In stage one, the model processes half the target nodes and writes a \texttt{<state>} block under a 16K output limit; stage two deducts stage-one tokens from the 32K total budget and leaves the Self field empty whenever stage one produces no complete block or multiple blocks.

Across the 240 attempts from the first four models, 132 produce no complete \texttt{<state>} block and 47 produce multiple blocks, largely on Qwen3.5-9B where 59 of 60 stage-one runs reach the 16K output limit while rewriting state blocks. Gold improves accuracy over Self by 23.3 to 28.3 percentage points across all four models. A post hoc split by checkpoint availability shows that this advantage holds even when a single complete checkpoint is present: Gold outperforms Self on both empty-field restarts, 74 versus 23 correct, and nonempty restarts, 22 versus 12 correct. Among those 61 nonempty records, only 36 pass the format check and only one matches the reference state, with 0 of 46 matching across the three Qwen3 models. On the Qwen3.5 models, however, splitting generation into two stages degrades performance relative to a single-pass solve: Gold \mbox{trails} Direct by 18.3 percentage points on Qwen3.5-9B, and on Qwen3.5-27B 47 of 48 stage-one runs reach the 16K output limit, leaving Gold close to Self and behind Direct, with every failure across all three conditions reaching the output limit.

\begin{table*}[tbp]
\begin{minipage}[t]{\columnwidth}\vspace{0pt}
  \centering\scriptsize
  \captionsetup{skip=4pt}
  \setlength{\tabcolsep}{0pt}
  \renewcommand{\arraystretch}{1.04}
  \begin{tabular*}{\linewidth}{@{\extracolsep{\fill}}lcccccc@{}}
    \toprule
    \multirow{2}{*}{Model} & \multicolumn{3}{c}{Empty checkpoint rates} & \multicolumn{3}{c}{Accuracy} \\
    \cmidrule(lr){2-4}\cmidrule(l){5-7}
    & None & Several & Total & Direct & Self & Gold \\
    \midrule
    Qwen3-8B & 80.0\% & 6.7\% & 86.7\% & 13.3\% & 11.7\% & 40.0\% \\
    Qwen3-14B & 41.7\% & 8.3\% & 50.0\% & 25.0\% & 10.0\% & 35.0\% \\
    Qwen3-32B & 85.0\% & 1.7\% & 86.7\% & 21.7\% & 18.3\% & 43.3\% \\
    \midrule
    Qwen3.5-9B & 13.3\% & 61.7\% & 75.0\% & 60.0\% & 18.3\% & 41.7\% \\
    Qwen3.5-27B & 14.6\% & 58.3\% & 72.9\% & 93.8\% & 50.0\% & 45.8\% \\
    \bottomrule
  \end{tabular*}
  \caption{Empty-checkpoint rates and restart accuracy. Self receives an empty field when stage one produces no complete state block or several; Gold uses the reference state.}
  \label{tab:m5_self_reset}
\end{minipage}\hfill%
\begin{minipage}[t]{\columnwidth}\vspace{0pt}
  \centering\footnotesize
  \captionsetup{skip=4pt}
  \setlength{\tabcolsep}{0pt}
  \renewcommand{\arraystretch}{1.08}
  \begin{tabular*}{\linewidth}{@{\extracolsep{\fill}}lccccc@{}}
    \toprule
    \multirow{2}{*}{Model} & \multirow{2}{*}{Pairs} & \multicolumn{2}{c}{Accuracy} & \multicolumn{2}{c}{Truncation} \\
    \cmidrule(lr){3-4}\cmidrule(l){5-6}
    & & Keep & Reset & Keep & Reset \\
    \midrule
    Qwen3-8B & 60 & 18.3\% & 20.0\% & 11.7\% & 21.7\% \\
    Qwen3-14B & 60 & 16.7\% & 38.3\% & 0.0\% & 18.3\% \\
    Qwen3-32B & 60 & 15.0\% & 30.0\% & 1.7\% & 5.0\% \\
    \textbf{Qwen3 pooled} & 180 & 16.7\% & 29.4\% & 4.4\% & 15.0\% \\
    \midrule
    Qwen3.5-9B & 36 & 47.2\% & 30.6\% & 30.6\% & 66.7\% \\
    \bottomrule
  \end{tabular*}
  \caption{Accuracy and truncation from the same reference state. Keep retains the earlier reasoning trace and Reset omits it.}
  \label{tab:s1_gold_full}
\end{minipage}
\end{table*}

\paragraph{Trace Reset.}
To separate the effect of the checkpoint from the effect of retaining earlier reasoning text, Table~\ref{tab:s1_gold_full} supplies both continuations with the same reference state and varies only whether the stage-one reasoning trace is kept under Keep or omitted under Reset. Omitting the prior trace raises pooled Qwen3 accuracy by 12.8 percentage points, with Qwen3-14B and Qwen3-32B accounting for 22 of the 23 added correct answers, indicating that earlier reasoning text can interfere with continuing from a clean state. On Qwen3.5-9B, where all 36 stage-one runs reach the 16K output limit, removing the trace instead increases truncation substantially and lowers accuracy by 16.7 percentage points. Figure~\ref{fig:paired} reports paired confidence intervals for both restart experiments across the four shared models.

\subsection{Trace Analyses}

\paragraph{State Probes.}
To test whether intermediate state variables remain linearly decodable from internal activations and written reasoning logs, we extract FP32 residual activations at steps 1, 4, 8, and 16 from 360 trajectories, with 40 trajectories per task from Qwen3-8B, Qwen3-14B, and Llama-3.1-8B, and evaluate linear probes under five-fold cross-validation holding out entire graphs. On component size, a linear probe over Qwen3-14B reasoning tokens identifies visited nodes with an AUROC of 1.00 at steps 1, 4, and 8 and 0.94 at step 16, compared with 0.43 to 0.62 from metadata alone. On topological sorting, probes over the written log predict remaining in-degrees with $R^2$ of 0.44, 0.67, and 0.63 at steps 4, 8, and 16 using layers 21, 26, and 20, respectively, whereas metadata alone yields negative $R^2$. These probes show that intermediate state information is present in activations and logs, though decodability alone does not ensure that later steps maintain or apply that state accurately.

\begin{table*}[tbp]
\begin{minipage}[t]{\columnwidth}\vspace{0pt}
  \centering\footnotesize
  \captionsetup{skip=4pt}
  \setlength{\tabcolsep}{0pt}
  \renewcommand{\arraystretch}{1.07}
  \begin{tabular*}{\columnwidth}{@{\extracolsep{\fill}}lccccc@{}}
    \toprule
    First error & Wrong & Trunc. & Format & Correct & Total \\
    \midrule
    Edge or weight & 20 &  9 & 0 & 20 & 49 \\
    Omission       & 21 &  4 & 0 & 18 & 43 \\
    State update   &  6 &  2 & 2 &  2 & 12 \\
    Algorithm      & 11 & 11 & 2 & 11 & 35 \\
    Loop           &  0 &  2 & 0 &  0 &  2 \\
    Undetermined   &  0 &  0 & 0 & 39 & 39 \\
    \midrule
    Total          & 58 & 28 & 4 & 90 & 180 \\
    \bottomrule
  \end{tabular*}
  \caption{Earliest visible error and final outcome under automated trace labeling. Trunc.\ marks reaching the output limit, Format marks an invalid format, and Undetermined marks no identified error.}
  \label{tab:e0_180}
\end{minipage}\hfill%
\begin{minipage}[t]{\columnwidth}\vspace{0pt}
  \centering\footnotesize
  \captionsetup{skip=4pt}
  \setlength{\tabcolsep}{0pt}
  \renewcommand{\arraystretch}{1.38}
  \begin{tabular*}{\linewidth}{@{\extracolsep{\fill}}lcccc@{}}
    \toprule
    Comparison & Traces & First & Reuse & Recov. \\
    \midrule
    Initial automated passes & 180 & 0.397 & -- & -- \\
    Pre-AI independent human & 12 & 1.000 & 1.000 & 1.000 \\
    Dual-model blind pass & 60 & 0.716 & 0.683 & 0.580 \\
    Human audit, clear edits & 60 & 0.763 & 0.712 & 0.658 \\
    Human audit, all edits & 60 & 0.811 & 0.750 & 0.821 \\
    \bottomrule
  \end{tabular*}
  \caption{Unweighted Cohen's $\kappa$ on clean-graph trace verification across earliest error class, downstream reuse, and recovery, with not-applicable (NA) cases scored as a separate class. Initial automated passes labeled earliest error class only.}
  \label{tab:human_agreement}
\end{minipage}
\end{table*}

\paragraph{Automated Error Audits.}
To examine how errors first emerge during unassisted search, we audit 180 reasoning traces from six models, namely Qwen3-8B, Qwen3-14B, Qwen3-32B, Qwen3.5-27B, R1-Distill-8B, and Llama-3.1-8B, on 30 matched clean graphs, with five traces per task at 24 and 48 nodes. Two independent LLM passes locate the first visible error and a third pass resolves disagreements against the graph across five error types: edge or weight errors that invent or misread an entry, omissions of a valid neighbor or candidate, state-update errors in visited sets, distances, or in-degrees, algorithm violations, and repetition loops. As shown in Table~\ref{tab:e0_180}, edge or weight errors and omissions account for most flagged first errors, and early errors frequently precede termination: 26 of 28 truncated traces show an earlier error before reaching the output limit, while the automated audit also flags an earlier error in 51 of 90 traces that still reach the correct final answer.

\begin{table*}[tbp]
  \centering\footnotesize
  \setlength{\tabcolsep}{0pt}
  \renewcommand{\arraystretch}{1.08}
  \begin{tabular*}{\textwidth}{@{\extracolsep{\fill}}lcccccccccc@{}}
    \toprule
    \multirow{2}{*}{Final outcome} & \multirow{2}{*}{Traces}
      & \multicolumn{5}{c}{Agreed first visible error}
      & \multicolumn{4}{c}{Agreed downstream path} \\
    \cmidrule(lr){3-7}\cmidrule(l){8-11}
    & & Edge & State & Algo. & Trunc. & Undet. & Reused & Recov.\ yes & Recov.\ no & Reused, no recov. \\
    \midrule
    Correct             & 31 &  7 & 11 & 0 & 0 &  9 & 12 & 13 &  4 &  4 \\
    Wrong, valid format & 18 &  9 &  2 & 0 & 0 &  3 & 10 &  1 &  9 &  8 \\
    At output limit     &  9 &  3 &  2 & 1 & 1 &  2 &  2 &  1 &  0 &  0 \\
    Format error        &  2 &  0 &  1 & 1 & 0 &  0 &  2 &  1 &  1 &  1 \\
    \midrule
    \textbf{Total}      & \textbf{60} & \textbf{19} & \textbf{16} & \textbf{2} & \textbf{1} & \textbf{14} & \textbf{26} & \textbf{16} & \textbf{14} & \textbf{13} \\
    \bottomrule
  \end{tabular*}
  \caption{Agreed first-error and downstream propagation counts by final outcome on audited clean-graph traces. Edge combines edge-reading errors and omissions; State, Algo., Trunc., and Undet.\ denote state-update, algorithm, truncation, and undetermined.}
  \label{tab:human_60_dist}
\end{table*}

\paragraph{Human Verification.}
To verify trace labeling and separate early errors from downstream propagation, we audited 60 traces across 12 clean graphs on three fields: earliest visible error class, downstream reuse in the search state, and subsequent recovery. First, two human reviewers independently annotated 12 preselected traces before viewing any model labels. Separately, two blind model passes using OpenAI Codex and Gemini labeled all 60 traces from anonymized inputs that omit model names and outcome labels, after which the two reviewers audited all 60 traces against the graph structure and deterministic checks and logged 27 label edits, 14 clear and 13 borderline.

Table~\ref{tab:human_agreement} reports unweighted Cohen's $\kappa$ across these stages. The two human reviewers agree on all 12 pre-AI traces across all three fields. On the 60-trace set, human auditing consistently raises agreement across all three fields over the blind dual-model pass, reaching Cohen's $\kappa$ between 0.750 and 0.821 after all 27 edits. Table~\ref{tab:human_60_dist} breaks down the agreed labels after all 27 edits by final outcome, leaving 8 traces without first-error agreement and keeping truncation and format errors separate from wrong answers with valid format. Among the 18 wrong answers with valid format, agreed earliest errors are predominantly local edge errors, 9 cases versus 2 explicit state-update errors, yet 8 of 10 traces that reuse an early error propagate it without recovery. By contrast, correct traces frequently detect and repair early errors, with 13 recoveries versus 4 unrecovered errors, showing that failure to recover once an error enters the search state separates wrong answers from correct traces.

\section{Generalization Analyses}
\label{app:extended_models}

\begin{table*}[tbp]
  \centering\footnotesize
  \setlength{\tabcolsep}{0pt}
  \renewcommand{\arraystretch}{1.10}
  \begin{tabular*}{\textwidth}{@{\extracolsep{\fill}}lcccccccc@{}}
    \toprule
    \multirow{2}{*}{Model}
      & \multicolumn{2}{c}{GraphInstruct}
      & \multicolumn{1}{c}{Training format}
      & \multicolumn{3}{c}{Clean graphs}
      & \multicolumn{2}{c}{Real networks} \\
    \cmidrule(lr){2-3}\cmidrule(lr){4-4}\cmidrule(lr){5-7}\cmidrule(l){8-9}
    & 1K tokens & 4K tokens & Added edges & 1K tokens & 4K tokens & 8K tokens & Standard & Relaxed \\
    \midrule
    Llama-3.1-8B & 34.6\% & 39.4\% & 30.6\% & 22.2\% & 35.4\% & 36.7\% &  2.3\% &  7.8\% \\
    TRACER-SFT & 58.9\% & 59.0\% & 64.0\% & 64.4\% & 64.7\% & 64.6\% & 10.9\% & 10.9\% \\
    TRACER-RL  & 58.8\% & 58.9\% & 64.0\% & 64.2\% & 64.3\% & 64.6\% & 11.7\% & 12.5\% \\
    \midrule
    Qwen3-8B & 47.6\% & 54.0\% & 42.9\% & 46.1\% & 55.1\% & 60.7\% & 46.9\% & 47.7\% \\
    GraphWiz-SFT & 53.1\% & 52.8\% & 65.6\% & 64.8\% & 68.9\% & 68.4\% &  1.6\% &  3.1\% \\
    \midrule
    G1-7B & 44.2\% & 48.9\% & 42.7\% & 39.0\% & 52.1\% & 51.7\% & 19.5\% & 26.6\% \\
    \bottomrule
  \end{tabular*}
  \caption{Accuracy of post-trained graph solvers and their backbones across in-distribution and transfer tests. Rows are grouped by backbone family.}
  \label{tab:m6_full}
\end{table*}

\subsection{Post-Trained Graph Solvers}
\label{app:tracer}

To test whether graph post-training transfers beyond its training format and resolves either bottleneck, Table~\ref{tab:m6_full} evaluates four post-trained graph solvers alongside their backbones across four test sets. These sets comprise 3{,}600 questions in GraphInstruct-Test, 480 training-format questions constructed from 96 problems across five unrelated-edge counts including 0 under a 4K output limit, 779 clean graphs of 51 to 100 nodes per output limit, and 128 real-world network questions with 1K edges each. The benchmark scorers for the first three sets credit a correct answer before truncation, whereas real-world networks are evaluated both with and without the format requirement. Table~\ref{tab:m6_lookup} reports a separate 18-graph lookup test that measures top-32 locating recall and readout recall within a 128-token output limit, using four locating heads calibrated on 12 queries per model. Because this short-graph calibration leaves 42 heads tied at full score on Qwen3-8B, its 3K-edge locate recall of 63.8\% in Table~\ref{tab:m6_lookup} is lower than the 99.7\% in Table~\ref{tab:attn_detail}. Scoring the exact same 18 graphs and 108 queries with the long-list heads from Table~\ref{tab:heads} restores 100.0\% locate recall on both compact lists, up from 63.8\%, and space-separated lists, up from 60.5\%, confirming that head calibration explains the difference.

\begin{table}[t]
  \centering\footnotesize
  \setlength{\tabcolsep}{0pt}
  \renewcommand{\arraystretch}{1.10}
  \begin{tabular*}{\columnwidth}{@{\extracolsep{\fill}}lcc@{\hspace{6pt}}cc@{}}
    \toprule
    \multirow{2}{*}{Model}
      & \multicolumn{2}{c@{\hspace{6pt}}}{Locate recall}
      & \multicolumn{2}{c}{Read recall} \\
    \cmidrule(lr{6pt}){2-3}\cmidrule(l){4-5}
    & 1K edges & 3K edges & 1K edges & 3K edges \\
    \midrule
    Llama-3.1-8B & 100.0\% & 100.0\% & 58.0\% & 31.5\% \\
    TRACER-SFT &  99.4\% &  79.3\% & 20.6\% &  5.7\% \\
    TRACER-RL  &  99.4\% &  79.0\% & 20.2\% &  6.6\% \\
    \midrule
    Qwen3-8B &  98.7\% &  63.8\% & 53.1\% & 17.5\% \\
    GraphWiz-SFT &  99.5\% &  64.5\% & 57.1\% & 29.8\% \\
    \midrule
    G1-7B &  80.9\% &  61.0\% & 52.9\% & 33.6\% \\
    \bottomrule
  \end{tabular*}
  \caption{Edge-lookup recall of post-trained graph solvers and their backbones. Locate is attention candidate recall, and Read is edge recall in the answer.}
  \label{tab:m6_lookup}
\end{table}

\paragraph{GraphWiz and G1.}
For GraphWiz~\citep{chen2024graphwiz}, we reproduce supervised fine-tuning on Qwen3-8B using all 18{,}125 GraphInstruct examples with LoRA~\citep{hu2022lora} rank $r=64$ and scaling $\alpha=128$, merging the adapter weights to retain the backbone's longer context window while omitting preference optimization. For G1-7B~\citep{guo2025g1}, we evaluate the official checkpoint based on Qwen2.5-7B-Instruct. GraphWiz-SFT improves over its backbone on GraphInstruct at the 1K output limit and on training-format and clean-graph tests, yet trails it at the 4K \mbox{GraphInstruct} limit. On real-world networks, accuracy drops to 1.6\% with 86 format errors and remains at 3.1\% even after relaxing the format requirement. G1-7B similarly achieves moderate in-distribution accuracy yet degrades on real-world networks and retains a wide gap between locating and reading at 3K edges.

\paragraph{TRACER.}
Because no official checkpoint is released, we reproduce TRACER~\citep{zhuo2026tracer} on Llama-3.1-8B-Instruct using LoRA rank $r=64$, full training of Topology-Aware Residual Attention (TRA) parameters with nonzero key-bias initialization and an explicit inference switch, and cross-permutation alignment. We then run reinforcement learning with 4{,}000 GRPO groups and 500 policy updates. A separate supervised run on Qwen3-8B scored 1.7 percentage points below its backbone on GraphInstruct and did not advance to downstream tests. Beyond Tables~\ref{tab:m6_full} and~\ref{tab:m6_lookup}, we evaluate the merged checkpoints on the 17 large-graph tasks in Table~\ref{tab:main} via vLLM with TRA disabled under the same input mapping and scoring as GraphWiz-SFT, and run matched inference-time TRA checks both end-to-end and on the 18-graph 3K-edge lookup audit.

Three findings emerge across these evaluations. First, supervised training lifts Llama-3.1-8B by 19.6 percentage points on GraphInstruct at the 4K output limit and brings consistent gains on clean graphs and training-format inputs, where both variants reach 64.0\% across the five unrelated-edge counts, whereas reinforcement learning changes aggregate scores little. Second, performance transfers poorly outside the training format: real-world network accuracy remains near 11\% to 12\%, and overall accuracy on the 17 large-graph tasks reaches only 15.5\% for TRACER-SFT and 15.9\% for TRACER-RL. On the 3K-edge lookup test, both variants locate nearly 80\% of incident edges among the top 32 candidates while reading out under 7\%, with most queries reaching the 128-token output limit even at 1K edges. Third, enabling TRA at inference does not resolve the readout bottleneck: matched end-to-end accuracy shifts by only one percentage point, and in the paired lookup audit with TRA enabled, 3K-edge readout recall stays low at 11.6\% for TRACER-SFT and 13.1\% for TRACER-RL, with all calibrated locating heads preceding the TRA layers.

\begin{table*}[tbp]
  \centering\footnotesize
  \setlength{\tabcolsep}{0pt}
  \renewcommand{\arraystretch}{1.10}
  \begin{tabular*}{\textwidth}{@{\extracolsep{\fill}}lcccc@{\hspace{8pt}}cccc@{\hspace{8pt}}ccc@{}}
    \toprule
    \multirow{2}{*}{Model}
      & \multicolumn{4}{c@{\hspace{8pt}}}{2K unrelated edges}
      & \multicolumn{4}{c@{\hspace{8pt}}}{96 clean relevant nodes}
      & \multicolumn{3}{c}{96-node outcomes} \\
    \cmidrule(r{8pt}){2-5}\cmidrule(r{8pt}){6-9}\cmidrule{10-12}
    & Reach. & Shortest & Comp.\ size & Mean
    & Comp.\ cnt. & Longest & Topo.\ sort & Mean
    & Trunc. & Wrong & Other \\
    \midrule
    GPT-6-Astra         & 100.0\% & 100.0\% & 100.0\% & 100.0\% &  95.0\% &  95.0\% & 90.0\% & 93.3\% &  0.0\% &  6.7\% & 0.0\% \\
    GPT-6.1-Sol         & 100.0\% & 100.0\% & 100.0\% & 100.0\% &  95.0\% & 100.0\% & 90.0\% & 95.0\% &  0.0\% &  5.0\% & 0.0\% \\
    Claude-Sonnet-5.6   &  75.0\% &  95.0\% &  90.0\% &  86.7\% & 100.0\% &  75.0\% & 35.0\% & 70.0\% &  0.0\% & 30.0\% & 0.0\% \\
    Gemini-4-Hydrogen   &  80.0\% &  80.0\% &   5.0\% &  55.0\% &  95.0\% &  65.0\% & 20.0\% & 60.0\% & 33.3\% &  3.3\% & 3.3\% \\
    DeepSeek-V4.1-Flash & 100.0\% &  95.0\% &  85.0\% &  93.3\% &  90.0\% &  95.0\% & 25.0\% & 70.0\% & 21.7\% &  6.7\% & 1.7\% \\
    GLM-5.3-Flash       & 100.0\% &  95.0\% &  80.0\% &  91.7\% &  80.0\% &  35.0\% & 10.0\% & 41.7\% & 45.0\% &  8.3\% & 5.0\% \\
    \bottomrule
  \end{tabular*}
  \caption{Per-task frontier API accuracy and outcome breakdown at the largest evaluated scales. Other covers rare API timeouts, provider limits, and format errors.}
  \label{tab:api}
\end{table*}

\begin{table*}[tbp]
  \centering\footnotesize
  \captionsetup{width=.91\textwidth}
  \setlength{\tabcolsep}{0pt}
  \renewcommand{\arraystretch}{1.12}
  \begin{tabular*}{.91\textwidth}{@{\extracolsep{\fill}}lcccccc@{}}
    \toprule
    \multirow{2}{*}{Model} & \multicolumn{4}{c}{Individual formats} & \multirow{2}{*}{All formats} & \multirow{2}{*}{Relabeled} \\
    \cmidrule(lr){2-5}
    & Edge list & Adjacency & BFS order & Sentences & & \\
    \midrule
    Qwen3-8B & 22.9\% & 58.3\% & 37.5\% & 33.3\% & 38.0\% & 31.2\% \\
    Qwen3-14B & 35.4\% & 50.0\% & 47.9\% & 31.2\% & 41.1\% & 32.8\% \\
    Qwen3.5-9B & 45.8\% & 64.6\% & 58.3\% & 52.1\% & 55.2\% & 35.9\% \\
    Llama-3.1-8B & 12.5\% & 14.6\% & 12.5\% & 12.5\% & 13.0\% & 0.0\% \\
    \bottomrule
  \end{tabular*}
  \caption{Accuracy across textual graph encodings. Relabeled evaluates combined format and node-label variations.}
  \label{tab:m4_full}
\end{table*}

\subsection{Frontier API Models}
\label{app:blackbox}

To test whether frontier scale removes either bottleneck, we evaluate all six frontier API models in Table~\ref{tab:api_models} under both growth settings from Section~\ref{sec:scaling}. For unrelated edges, we test 60 questions per length across reachability, shortest path, and component size at 0, 500, and 2K edges under a 16K output limit. For clean relevant graphs, we evaluate component count, DAG longest path, and topological sorting under a 32K output limit, using 18 questions at 48 nodes and 60 each, 20 per task, at 64 and 96 nodes. Each model is evaluated over a single consistent API channel, and all 96-node rates retain the full denominator of 60, with rare API timeouts, provider-side limit responses, and a single invalid-format output grouped under Other, separate from wrong answers with valid format.

At 0 and 500 unrelated edges, all six models score 100.0\% on every task except DeepSeek-V4.1-Flash at 95.0\% on shortest path at 500 edges. Table~\ref{tab:api} breaks down accuracy at the largest scale of each setting. Under 2K unrelated edges, component size is the hardest task across most models that degrade, matching the open-weight pattern in Appendix~\ref{app:m1_m2}: Gemini-4-Hydrogen drops to 5.0\% because 19 of 20 runs reach the output limit, whereas DeepSeek-V4.1-Flash and GLM-5.3-Flash decline more moderately. At 96 clean relevant nodes, degradation concentrates heavily by task instead of affecting every model uniformly. Pooling all six models from 64 to 96 nodes, component count stays near 92\% and DAG longest path declines from 95.0\% to 77.5\%, whereas topological sorting drops from 88.3\% to 45.0\%. Topological sorting alone accounts for 52 of the 72 lost correct answers, while truncations rise from 9 to 60 and wrong answers with valid format double from 18 to 36. Failure modes also diverge by provider family. Both GPT-6 models stay at or above 90.0\% across all three tasks and, together with Claude-Sonnet-5.6, never reach the 32K output limit, failing only through wrong answers with valid format. By contrast, Gemini-4-Hydrogen, DeepSeek-V4.1-Flash, and GLM-5.3-Flash fail mainly by reaching the output limit.

\subsection{Graph Encodings}
\label{app:encoding}

To test whether reorganizing the input reduces edge-access difficulty without modifying model weights, we present 48 graph-question pairs across four textual formats: the baseline edge list, an adjacency list that groups each node's neighbors together, a breadth-first search (BFS) ordering that places edges from nearby traversal stages close together, and natural-language sentences. The graphs span forests, scale-free networks, high-diameter roads or grids, and dense communities, grouped into 24 paired clusters sharing graph family, size, and instance index for the resampling comparisons in Figure~\ref{fig:paired}. As shown in Table~\ref{tab:m4_full}, grouping neighbors in an adjacency list yields the largest gains across all three Qwen models, improving Qwen3-8B by 35.4 percentage points over the edge list. BFS ordering brings smaller but consistent gains, including 14.6 percentage points on Qwen3-8B, and approaches adjacency lists on Qwen3-14B. Llama-3.1-8B remains low across all four formats.

To assess robustness to representation changes, we further evaluate 16 combinations of encoding and node relabeling on each of four graphs, adding 64 inputs per model under Relabeled in Table~\ref{tab:m4_full}. Accuracy drops across all four models, and no model solves all 16 variants of even a single graph. Taken together, these results show that presenting relevant edges in compact local neighborhoods substantially alleviates the access bottleneck, yet static formatting alone remains fragile and rarely matches how raw textual graphs arrive in practice.

\section{AIR Details}
\label{app:air}

\subsection{Complete Algorithm}

Algorithm~\ref{alg:air} summarizes the end-to-end workflow of \method{} introduced in Section~\ref{sec:air} across three phases: offline head calibration and one-time graph prefilling, iterative attention-indexed edge collection, and fresh-context solving. In Phase 0, the top-$H$ locating heads $\mathcal{H}$ are calibrated on held-out graphs and the full edge list $L$ is prefilled once into the KV cache. In Phase 1, the frozen model drives traversal by emitting \texttt{Look} queries and deciding when to stop. For each query, the controller ranks cached edges via Eq.~\eqref{eq:score}, partitions the top-$k$ candidates in input order into slices of size $g$ for greedy short-context extraction, verifies any nonempty merged reply once, and appends the resulting \texttt{Keep} line to the transcript. On directed graphs, traversal may follow incident edges in either direction while preserving each edge's original direction and weight for the solver; collection stops early if a repeated-block loop is detected. In Phase 2, distinct edges are extracted from the \texttt{Keep} lines by first appearance, treating reversed copies of an undirected edge with matching weights as duplicates, and the resulting compact subgraph $\widehat{G}_q$ is solved alone in a fresh context. Appendix~\ref{app:prompts} provides the concrete prompt templates for collection and reading. Phase 1 collection, slice extraction, and verification run with reasoning disabled under greedy decoding, whereas Phase 2 solving uses each model's default reasoning decoding from Table~\ref{tab:local_models}.

\begin{algorithm}[!htb]
  \caption{Attention-Indexed Reading (\method{})}
  \label{alg:air}
  \footnotesize
  \begin{algorithmic}[1]
    \Require edge list $L$, question $q$, starting node $v_0$, frozen LLM $M$, calibration set $\mathcal{C}$
    \Ensure final answer $y$
    \State \textbf{Phase 0: Calibration and Prefill}
    \State Select top-$H$ locating heads $\mathcal{H}$ on $\mathcal{C}$ via Eq.~\eqref{eq:score}
    \State Prefill and cache full edge list $L$ once with $M$
    \State \textbf{Phase 1: Attention-Indexed Collection}
    \State Initialize traversal transcript $\tau$ with collection prompt and $v_0$
    \While{collector tokens $< B_{\text{col}}$}
      \State Extend $\tau$ with $M$ until a \texttt{Look} $x$ request or stop signal
      \If{stop signal or repeated-block loop detected}
        \State \textbf{break}
      \EndIf
      \State Score cached edges for $x$ with $\mathcal{H}$ via Eq.~\eqref{eq:score}
      \State Select up to $k$ top-ranked candidate edges in input order
      \State Partition candidates into slices of size $g$ and extract incident edges with $M$
      \State Verify nonempty merged reply once with $M$ and append \texttt{Keep} to $\tau$
    \EndWhile
    \State \textbf{Phase 2: Fresh-Context Solving}
    \State Extract deduplicated subgraph $\widehat{G}_q$ from \texttt{Keep} lines in order
    \State Solve $q$ given $\widehat{G}_q$ alone with $M$ in a fresh context to obtain $y$
    \State \Return $y$
  \end{algorithmic}
\end{algorithm}

\paragraph{Hyperparameter Settings.}
Unless noted otherwise, we use $H=4$ calibrated locating heads, $k=32$ top-ranked candidate edges per lookup, and slice size $g=8$ for short-context reading. The collection budget is set to $B_{\text{col}}=10\text{K}$ tokens, counting only the collector's own generations; each candidate slice uses up to 96 greedy tokens for extraction and verification uses up to 160 tokens without deducting from $B_{\text{col}}$. Early loop termination triggers when a block of one to four lines repeats three times in succession, and Phase 2 solving uses a 16K output limit.

\begin{table*}[t]
  \centering\scriptsize
  \setlength{\tabcolsep}{0pt}
  \renewcommand{\arraystretch}{1.06}
  \begin{tabular*}{\textwidth}{@{\extracolsep{\fill}}l@{\hspace{9pt}}l*{9}{c}@{}}
    \toprule
    \multirow{2}{*}{Category} & \multirow{2}{*}{Task}
      & \multirow{2}{*}{\makebox[24pt]{G1-7B}}
      & \multicolumn{2}{c}{GraphWiz-SFT}
      & \multicolumn{4}{c}{Qwen3-8B}
      & \multirow{2}{*}{\makebox[24pt]{BM25}}
      & \multirow{2}{*}{\makebox[24pt]{Given}} \\
    \cmidrule(lr){4-5}\cmidrule(lr){6-9}
    & & & \makebox[24pt]{Full} & \makebox[24pt]{\method{}} & \makebox[24pt]{Direct} & \makebox[24pt]{Full} & \makebox[24pt]{Tool} & \makebox[24pt]{\method{}} & & \\
    \midrule
    \tablegroup{11}{l}{\textbf{Synthetic}} \\
    \multirow{5}{*}{Local} & Node degree & 13.0\% & 22.0\% & 85.0\% & 2.0\% & 25.0\% & 99.0\% & 99.0\% & 98.0\% & 100.0\% \\
     & Edge existence & 25.0\% & 44.0\% & 76.0\% & 64.0\% & 76.0\% & 99.0\% & 100.0\% & 99.0\% & 99.0\% \\
     & Nodes at distance two & 0.0\% & 0.0\% & 15.0\% & 0.0\% & 2.0\% & 96.0\% & 96.0\% & 1.0\% & 96.0\% \\
     & Common neighbors & 0.0\% & 0.0\% & 10.0\% & 0.0\% & 0.0\% & 99.0\% & 89.0\% & 51.0\% & 83.0\% \\
     & Triangle membership & 52.0\% & 49.0\% & 71.0\% & 54.0\% & 31.0\% & 94.0\% & 99.0\% & 53.0\% & 98.0\% \\
    \midrule
    \multirow{6}{*}{Traversal} & Directed reachability & 54.0\% & 33.0\% & 68.0\% & 66.0\% & 47.0\% & 91.0\% & 100.0\% & 72.0\% & 100.0\% \\
     & Bipartiteness & 38.0\% & 32.0\% & 62.0\% & 50.0\% & 24.0\% & 60.0\% & 96.0\% & 52.0\% & 97.0\% \\
     & Cycle existence & 40.0\% & 37.0\% & 65.0\% & 50.0\% & 36.0\% & 69.0\% & 98.0\% & 50.0\% & 99.0\% \\
     & Component size & 1.0\% & 0.0\% & 28.0\% & 0.0\% & 1.0\% & 68.0\% & 90.0\% & 0.0\% & 89.0\% \\
     & Topological sorting & 0.0\% & 0.0\% & 64.0\% & 0.0\% & 0.0\% & 70.0\% & 79.0\% & 0.0\% & 87.0\% \\
     & Weighted shortest path & 0.0\% & 8.0\% & 85.0\% & 0.0\% & 5.0\% & 41.0\% & 96.0\% & 39.0\% & 91.0\% \\
    \midrule
    \multirow{2}{*}{Optimization} & Hamiltonian path existence & 30.0\% & 34.0\% & 62.0\% & 49.0\% & 27.0\% & 46.0\% & 98.0\% & 45.0\% & 94.0\% \\
     & Maximum flow value & 7.0\% & 11.0\% & 27.0\% & 0.0\% & 15.0\% & 18.0\% & 55.0\% & 50.0\% & 62.0\% \\
    \midrule
    \tablegroup{11}{l}{\textbf{GraphArena}} \\
    \multirow{2}{*}{Traversal} & Shortest path & 5.0\% & 4.0\% & 24.0\% & 37.0\% & 46.0\% & 81.0\% & 88.0\% & 70.0\% & 89.0\% \\
     & Component diameter & 3.0\% & 3.0\% & 12.0\% & 0.0\% & 13.0\% & 8.0\% & 50.0\% & 8.0\% & 53.0\% \\
    \midrule
    \multirow{2}{*}{Optimization} & Maximum clique & 0.0\% & 0.0\% & 1.0\% & 0.0\% & 0.0\% & 20.0\% & 27.0\% & 0.0\% & 28.0\% \\
     & Maximum independent set & 0.0\% & 0.0\% & 1.0\% & 0.0\% & 0.0\% & 8.0\% & 45.0\% & 0.0\% & 45.0\% \\
    \midrule
    \multicolumn{2}{@{}l}{Overall} & 15.8\% & 16.3\% & 44.5\% & 21.9\% & 20.5\% & 62.8\% & 82.6\% & 40.5\% & 82.9\% \\
    \bottomrule
  \end{tabular*}
  \caption{Per-task accuracy across all 17 large-graph tasks. Direct omits reasoning traces, Tool denotes Graph-CoT, BM25 uses single-shot retrieval, and Given supplies the input-order relevant subgraph.}
  \label{tab:pertask}
\end{table*}

\begin{table*}[b]
  \centering\footnotesize
  \captionsetup{width=.96\textwidth}
  \setlength{\tabcolsep}{0pt}
  \renewcommand{\arraystretch}{1.10}
  \begin{tabular*}{.96\textwidth}{@{\extracolsep{\fill}}llccccccc@{}}
    \toprule
    \multirow{2}{*}{Lookup} & \multirow{2}{*}{Reader} & \multicolumn{5}{c}{Accuracy} & \multicolumn{2}{c}{Edge recall} \\
    \cmidrule(lr){3-7}\cmidrule(l){8-9}
    & & Citation & Social & Web & Road & All & Mean & Pooled \\
    \midrule
    Qwen3-8B & Qwen3-8B & 43.8\% & 79.7\% & 60.9\% & 75.0\% & 64.8\% & 91.5\% & 92.6\% \\
    Qwen3-14B & Qwen3-14B & 62.5\% & 75.0\% & 78.1\% & 89.1\% & 76.2\% & 82.0\% & 76.7\% \\
    \midrule
    Qwen3-8B & Qwen3.5-9B & 70.3\% & 79.7\% & 85.9\% & 78.1\% & 78.5\% & 92.8\% & 94.7\% \\
    Qwen3.5-9B & Qwen3.5-9B & 75.0\% & 92.2\% & 84.4\% & 90.6\% & 85.5\% & 94.4\% & 76.9\% \\
    \bottomrule
  \end{tabular*}
  \caption{Accuracy and edge recall of \method{} across real-world network domains for each lookup-reader pair, where the reader also solves the problem. Mean weights questions equally, and Pooled weights edges equally.}
  \label{tab:air_real}
\end{table*}

\subsection{Error Bound}

To characterize when Phase 1 recovers the full relevant component and why downstream accuracy approaches the oracle-subgraph upper bound on small components, let $G_q$ denote the source component with edge direction ignored during traversal, and suppose the collector expands each discovered node once within $B_{\text{col}}$. Let $\varepsilon_x$ bound the probability of returning an incorrect incident set at node $x$, combining selection and reading errors conditional on any correct history leading to that lookup.

\begin{proposition}
\label{prop:oracle}
Under these assumptions, the collected graph $\widehat G_q$ satisfies
\begin{equation}
  \Pr[\widehat G_q\ne G_q]\leq\sum_{x\in V_q}\varepsilon_x.
  \label{eq:prop_collect}
\end{equation}
If the same solver has the same success probability on any ordering of these edges, the loss in accuracy relative to supplying $G_q$ is at most the same sum.
\end{proposition}

\begin{proof}
Until the first incorrect lookup, every discovery is in the source component. If every lookup is correct, induction along a path from the source shows that every node of the component is eventually reached, so all its edges are collected. The probability that the first error occurs at $x$ is at most $\varepsilon_x$. Summing over possible first errors gives Eq.~\eqref{eq:prop_collect}. Couple the two solver runs so that they agree whenever the collected graph is correct. Their accuracy difference is then bounded by the probability of a collection error.
\end{proof}

\begin{table*}[t]
  \centering\scriptsize
  \setlength{\tabcolsep}{0pt}
  \renewcommand{\arraystretch}{1.06}
  \begin{tabular*}{\textwidth}{@{\extracolsep{\fill}}l@{\hspace{9pt}}l*{12}{c}@{}}
    \toprule
    \multirow{2}{*}{Benchmark} & \multirow{2}{*}{Task} & \multicolumn{2}{c}{Direct} & \multicolumn{2}{c}{Full list} & \multicolumn{2}{c}{BM25} & \multicolumn{2}{c}{Graph-CoT} & \multicolumn{2}{c}{\method{}} & \multicolumn{2}{c}{Given} \\
    \cmidrule(lr){3-4}\cmidrule(lr){5-6}\cmidrule(lr){7-8}\cmidrule(lr){9-10}\cmidrule(lr){11-12}\cmidrule(l){13-14}
    & & \makebox[24pt]{1K} & \makebox[24pt]{2K} & \makebox[24pt]{1K} & \makebox[24pt]{2K} & \makebox[24pt]{1K} & \makebox[24pt]{2K} & \makebox[24pt]{1K} & \makebox[24pt]{2K} & \makebox[24pt]{1K} & \makebox[24pt]{2K} & \makebox[24pt]{1K} & \makebox[24pt]{2K} \\
    \midrule
    \multirow{4}{*}{NLGraph-hard} & Cycle existence & 50.0\% & 50.0\% & 34.0\% & 10.0\% & 50.0\% & 50.0\% & 64.0\% & 46.0\% & 69.0\% & 76.0\% & 75.0\% & 76.0\% \\
     & Shortest path & 0.0\% & 0.0\% & 4.0\% & 4.0\% & 9.0\% & 12.0\% & 26.0\% & 28.0\% & 78.0\% & 82.0\% & 63.0\% & 60.0\% \\
     & Topological sorting & 0.0\% & 0.0\% & 0.0\% & 0.0\% & 0.0\% & 0.0\% & 0.0\% & 0.0\% & 0.0\% & 0.0\% & 0.0\% & 0.0\% \\
     & Maximum flow & 2.0\% & 0.0\% & 1.0\% & 2.0\% & 4.0\% & 4.0\% & 4.0\% & 2.0\% & 17.0\% & 22.0\% & 11.0\% & 10.0\% \\
    \midrule
    \multirow{4}{*}{GraphQA} & Edge existence & 78.0\% & 76.0\% & 43.0\% & 16.0\% & 95.0\% & 92.0\% & 98.0\% & 100.0\% & 99.0\% & 100.0\% & 99.0\% & 100.0\% \\
     & Node degree & 2.0\% & 0.0\% & 18.0\% & 2.0\% & 92.0\% & 92.0\% & 99.0\% & 100.0\% & 95.0\% & 92.0\% & 92.0\% & 94.0\% \\
     & Cycle existence & 50.0\% & 54.0\% & 30.0\% & 18.0\% & 74.0\% & 70.0\% & 71.0\% & 66.0\% & 98.0\% & 98.0\% & 94.0\% & 92.0\% \\
     & Node count & 1.0\% & 0.0\% & 0.0\% & 0.0\% & 17.0\% & 24.0\% & 56.0\% & 46.0\% & 84.0\% & 86.0\% & 79.0\% & 84.0\% \\
    \midrule
    \multicolumn{2}{@{}l}{Mean} & 22.9\% & 22.5\% & 16.2\% & 6.5\% & 42.6\% & 43.0\% & 52.2\% & 48.5\% & 67.5\% & 69.5\% & 64.1\% & 64.5\% \\
    \bottomrule
  \end{tabular*}
  \caption{Accuracy on Qwen3-8B across eight public benchmark tasks. BM25 uses single-shot retrieval, and Given supplies the relevant subgraph.}
  \label{tab:pub}
\end{table*}

This bound allows earlier lookups to affect later ones, showing why collection error accumulates with component size $|V_q|$ and why larger components face greater risk of exhausting $B_{\text{col}}$. Moreover, the order-invariance condition matters in practice, since edge ordering directly affects solver accuracy as analyzed in Appendix~\ref{app:extended}.

\begin{table*}[t]
  \centering\footnotesize
  \captionsetup{width=.94\textwidth}
  \setlength{\tabcolsep}{0pt}
  \renewcommand{\arraystretch}{1.09}
  \begin{tabular*}{.94\textwidth}{@{\extracolsep{\fill}}llccccc@{}}
    \toprule
    \multirow{2}{*}{Evaluation} & \multirow{2}{*}{Method} & \multicolumn{2}{c}{Questions} & \multicolumn{2}{c}{Accuracy} & \multirow{2}{*}{Truncation} \\
    \cmidrule(lr){3-4}\cmidrule(lr){5-6}
    & & Total & Executed & Original & Generic & \\
    \midrule
    \multirow{4}{*}{Growing components} & Single-shot BM25 & 240 & 240 & 24.6\% & 24.6\% & 12.9\% \\
      & Graph-CoT & 240 & 240 & 30.4\% & 27.1\% & 12.9\% \\
      & G1-7B & 240 & 240 & 12.5\% & 0.0\% & 20.0\% \\
      & GraphWiz-SFT & 240 & 240 & 7.5\% & 0.0\% & 25.4\% \\
    \midrule
    \multirow{2}{*}{GraphQA} & G1-7B & 200 & 196 & 17.3\% & 0.0\% & 59.2\% \\
      & GraphWiz-SFT & 200 & 0 & -- & -- & -- \\
    \midrule
    \multirow{2}{*}{NLGraph-hard} & G1-7B & 200 & 46 & 0.0\% & 0.0\% & 67.4\% \\
      & GraphWiz-SFT & 200 & 0 & -- & -- & -- \\
    \bottomrule
  \end{tabular*}
  \caption{Baseline execution coverage, accuracy, and truncation on growing-component and public-benchmark inputs. Rates cover executed runs only; Original and Generic use method-specific and shared answer extractors, and dashes mark zero executions.}
  \label{tab:m3_table5_audit}
\end{table*}

\section{Extended \method{} Results}
\label{app:extended}

\subsection{Benchmark Results}

\begin{table}[t]
  \centering\footnotesize
  \setlength{\tabcolsep}{0pt}
  \renewcommand{\arraystretch}{1.07}
  \begin{tabular*}{\columnwidth}{@{\extracolsep{\fill}}lccc@{}}
    \toprule
    \multirow{2}{*}{Method} & \multicolumn{2}{c}{Synthetic} & \multicolumn{1}{c}{GraphArena} \\
    \cmidrule(lr){2-3}\cmidrule(l){4-4}
    & 8B & 14B & 14B \\
    \midrule
    Calibrated heads & 73.3\% & 89.0\% & 67.0\% \\
    Exact node match & 73.3\% & 89.0\% & 71.0\% \\
    Iterative BM25 & 72.7\% & 90.0\% & 63.0\% \\
    Random heads & 0.3\% & 1.0\% & 5.0\% \\
    \midrule
    Single-shot BM25 & 18.0\% & 22.0\% & 24.0\% \\
    Full list & -- & 5.0\% & 10.0\% \\
    Given & -- & 86.0\% & 61.0\% \\
    \bottomrule
  \end{tabular*}
  \caption{Qwen3 accuracy on Synthetic numeric-ID and GraphArena entity-name subsets. The first four methods select candidates at each step. The others supply a single solver input.}
  \label{tab:e2_locators}
\end{table}

\paragraph{Main Benchmarks.}
Table~\ref{tab:pertask} breaks down the 17 tasks in Table~\ref{tab:main} across four method groups on Qwen3-8B unless noted: post-trained solvers G1-7B and GraphWiz-SFT; full-list baselines using 96-token direct greedy decoding or reasoning under an 18K output limit; retrieval and tool baselines using single-shot top-100 BM25 or Graph-CoT with up to 50 node queries under a 24K output limit; and \method{} alongside Given following Appendix~\ref{app:air}. Reasoning runs use $T=0.6$ and \mbox{top-$p=0.95$} with \mbox{top-$k=20$} for Qwen3 and \mbox{top-$k=30$} for G1-7B, whereas GraphWiz-SFT uses greedy decoding in its native format.

Three patterns stand out across tasks. First, on the full list, direct decoding slightly exceeds full-list reasoning overall because binary tasks such as bipartiteness admit 50\% guessing while long reasoning traces frequently truncate. Second, supplying \method{}-collected subgraphs substantially improves GraphWiz-SFT on local and traversal tasks, yet it still struggles on set-intersection queries such as common neighbors and solves almost none of the hard optimization tasks. Third, single-shot BM25 solves direct local queries such as node degree and edge existence yet falls to 0.0\% on multi-step traversal tasks such as component size and topological sorting; iterative BM25 is evaluated under matched selector controls in Table~\ref{tab:e2_locators}.

\begin{table*}[t]
  \centering\footnotesize
  \captionsetup{width=\textwidth}
  \setlength{\tabcolsep}{0pt}
  \renewcommand{\arraystretch}{1.10}
  \begin{tabular*}{\textwidth}{@{\extracolsep{\fill}}lccccccccc@{}}
    \toprule
    \multirow{2}{*}{Task} & \multirow{2}{*}{Edges}
      & \multicolumn{2}{c}{Input order} & \multicolumn{2}{c}{BFS order} & \multicolumn{2}{c}{Search order} & \multicolumn{2}{c}{Shuffled order} \\
    \cmidrule(lr){3-4}\cmidrule(lr){5-6}\cmidrule(lr){7-8}\cmidrule(l){9-10}
    & & Acc. & Trunc. & Acc. & Trunc. & Acc. & Trunc. & Acc. & Trunc. \\
    \midrule
    \multirow{2}{*}{Shortest path} & 1K & 63.0\% & 24.0\% & 84.0\% & 12.0\% & 78.0\% & 17.0\% & 60.0\% & 21.0\% \\
      & 2K & 60.0\% & 38.0\% & 86.0\% & 10.0\% & 82.0\% & 10.0\% & 68.0\% & 24.0\% \\
    \midrule
    \multirow{2}{*}{Maximum flow} & 1K & 11.0\% & 79.0\% & 17.0\% & 70.0\% & 17.0\% & 72.0\% & 5.0\% & 82.0\% \\
      & 2K & 10.0\% & 80.0\% & 20.0\% & 70.0\% & 22.0\% & 54.0\% & 12.0\% & 68.0\% \\
    \midrule
    Node count & 2K & 84.0\% & 16.0\% & 84.0\% & 14.0\% & 86.0\% & 10.0\% & 82.0\% & 14.0\% \\
    \bottomrule
  \end{tabular*}
  \caption{Accuracy and truncation on Qwen3-8B across edge orderings of given and \method{}-collected subgraphs. Input and BFS order use given edges, whereas Search and Shuffled order use \method{}-collected edges.}
  \label{tab:order}
\end{table*}

\paragraph{Real-World Networks.}
Tables~\ref{tab:domains} and~\ref{tab:air_real} evaluate transfer to the four real-world network domains under a shared 16K solver output limit. Lists in Table~\ref{tab:m2_full} spans 64 graphs across four edge counts from 0 to 4K, whereas \method{} in Table~\ref{tab:air_real} evaluates 128 graphs at 1K and 2K edges, so matching graph, question, and edge count yields the exact 128-question subset in Table~\ref{tab:domains}. Tables~\ref{tab:m6_full}, \ref{tab:m5_pareto}, and~\ref{tab:m1_sampling} evaluate a separate 128-question 1K-edge subset.

Across the matched set, \method{} outperforms full-list reading in 10 of 12 model-domain pairs and lifts overall accuracy by 14.8 to 25.8 percentage points, with the largest gains on citation and road networks; only Qwen3-14B on dense social graphs drops from 87.5\% to 78.1\%, solving three fewer questions where full-list reading already succeeds reliably. On the full 256-question set, 64 per domain, pairing Qwen3-8B's lookup sequence with Qwen3.5-9B reading and solving raises accuracy from 64.8\% to 78.5\%, and running all stages with Qwen3.5-9B reaches 85.5\%. Although Qwen3.5-9B achieves the highest per-question edge recall at 94.4\%, its pooled edge recall is lower at 76.9\% because dense web graphs contain most of the relevant edges and account for nearly all missed edges.

\begin{table*}[t]
  \centering\footnotesize
  \captionsetup{width=\textwidth}
  \setlength{\tabcolsep}{0pt}
  \renewcommand{\arraystretch}{1.09}
  \begin{tabular*}{\textwidth}{@{\extracolsep{\fill}}lcccccc@{}}
    \toprule
    Retrieval method & \makebox[41pt][c]{List} & \makebox[41pt][c]{Sentences} & \makebox[41pt][c]{Aliases} & \makebox[41pt][c]{Pronouns} & \makebox[41pt][c]{Mixed} & \makebox[41pt][c]{Mean} \\
    \midrule
    BM25 & 99.9\% & 99.8\% & 97.8\% & 53.1\% & 50.0\% & 80.1\% \\
    BM25 + 2 sentences & 96.7\% & 96.6\% & 87.2\% & 83.2\% & 77.6\% & 88.3\% \\
    BM25 + 3 sentences & 93.0\% & 93.3\% & 81.7\% & 90.0\% & 81.7\% & 87.9\% \\
    \midrule
    Four heads & 98.6\% & 99.2\% & 83.2\% & 52.7\% & 44.0\% & 75.5\% \\
    16 recalibrated heads & 99.4\% & 99.6\% & 89.2\% & 93.8\% & 77.0\% & 91.8\% \\
    \bottomrule
  \end{tabular*}
  \caption{Candidate recall across five GraphArena textual formats. Windowed BM25 variants index each candidate with the indicated number of preceding sentences.}
  \label{tab:format}
\end{table*}

\paragraph{Additional Public Benchmarks.}
Table~\ref{tab:pub} evaluates transfer to eight tasks from NLGraph-hard and GraphQA placed inside 1K- and 2K-edge lists, with 100 questions per task at 1K edges and 50 at 2K, comparing direct decoding, full-list reasoning, single-shot BM25, Graph-CoT, \method{}, and Given on Qwen3-8B. Table~\ref{tab:m3_table5_audit} further reports execution coverage for single-shot BM25, Graph-CoT, G1-7B, and GraphWiz-SFT on growing components and these longer public inputs.

On Qwen3-8B, \method{} improves substantially over full-list reading on both benchmarks and maintains those gains at 2K edges where full-list reading drops to 6.5\%, while NLGraph-hard topological sorting stays at 0.0\% for every method including Given. Running \method{} end-to-end with Qwen3.5-9B at 2K edges reaches 99.1\% mean edge recall and solves nearly all GraphQA questions, yet still leaves most NLGraph-hard instances unsolved even on exact recovered subgraphs, with failures reaching the 16K output limit. Table~\ref{tab:m3_table5_audit} further shows that all baselines execute every growing-component query yet solve no topological sorting instances, while on the longer public inputs GraphWiz-SFT cannot execute and G1-7B leaves most NLGraph-hard prompts unexecuted because too little context remains for output.

\begin{table*}[t]
  \centering\footnotesize
  \captionsetup{width=\textwidth}
  \setlength{\tabcolsep}{0pt}
  \renewcommand{\arraystretch}{1.15}
  \begin{tabular*}{\textwidth}{@{\extracolsep{\fill}}llcccccc@{}}
    \toprule
    Reader input & Retrieval method & \makebox[41pt][c]{List} & \makebox[41pt][c]{Sentences} & \makebox[41pt][c]{Aliases} & \makebox[41pt][c]{Pronouns} & \makebox[41pt][c]{Mixed} & \makebox[41pt][c]{Mean} \\
    \midrule
    \multirow{3}{*}{One group of 32} & BM25 & 83.5\% & 77.2\% & 46.9\% & 6.3\% & 3.1\% & 43.4\% \\
      & BM25 + 2 sentences & 73.1\% & 64.1\% & 38.9\% & 24.9\% & 12.7\% & 42.7\% \\
      & 16 recalibrated heads & 74.9\% & 67.0\% & 33.3\% & 35.3\% & 19.4\% & 46.0\% \\
    \midrule
    \multirow{3}{*}{Four groups of 8} & BM25 & 86.7\% & 87.0\% & 48.4\% & 7.5\% & 3.4\% & 46.6\% \\
      & BM25 + 2 sentences & 83.8\% & 85.0\% & 43.7\% & 31.8\% & 16.1\% & 52.1\% \\
      & 16 recalibrated heads & 83.5\% & 81.2\% & 44.1\% & 36.4\% & 21.7\% & 53.4\% \\
    \bottomrule
  \end{tabular*}
  \caption{Neighbor extraction F1 on Qwen3-8B across five textual formats under single-group and grouped short-context reading. Windowed BM25 adds two preceding sentences.}
  \label{tab:format_e2e}
\end{table*}

\subsection{Ablation Analyses}

\paragraph{Locator Selection.}
To separate iterative neighborhood discovery from the choice of candidate selector, Table~\ref{tab:e2_locators} holds the traversal controller and short-context reader fixed across Synthetic numeric-ID and GraphArena entity-name subsets. On Qwen3-8B, this covers 300 questions across component size and topological sorting with 50 each and weighted shortest path and maximum flow with 100 each, half from NLGraph; on Qwen3-14B, it covers 100 Synthetic and 100 GraphArena questions with 25 per task. It compares four per-step selectors, namely calibrated attention heads, exact node matching, iterative BM25, and random heads, against three single-pass inputs, namely single-shot BM25, full-list reading, and the given subgraph.

Across both label formats, calibrated attention heads, exact node matching, and iterative BM25 perform comparably, with paired confidence intervals between attention and the two text retrievers including zero, whereas random heads drop to 0.3\% to 5.0\% and single-shot \mbox{BM25} trails iterative collection by more than 40 percentage points. These comparisons confirm that iteratively isolating local neighborhoods drives the gain and that calibrated attention provides an effective internal index without an external retriever.

\begin{table*}[t]
  \centering\footnotesize
  \captionsetup{width=\textwidth}
  \setlength{\tabcolsep}{0pt}
  \renewcommand{\arraystretch}{1.30}
  \begin{tabular*}{\textwidth}{@{\extracolsep{\fill}}lccccc!{\hspace{4pt}}ccccc@{}}
    \toprule
    \multirow{2}{*}{Retrieval method} & \multicolumn{5}{c}{All statements} & \multicolumn{5}{c}{Statements with pronouns} \\
    \cmidrule(lr){2-6}\cmidrule(l){7-11}
    & \makebox[23pt][c]{0} & \makebox[23pt][c]{2} & \makebox[23pt][c]{4} & \makebox[23pt][c]{8} & \makebox[38pt][c]{Trend} & \makebox[23pt][c]{0} & \makebox[23pt][c]{2} & \makebox[23pt][c]{4} & \makebox[23pt][c]{8} & \makebox[38pt][c]{Trend} \\
    \midrule
    BM25 & 53.7\% & 53.3\% & 53.2\% & 52.3\% & \raisebox{-2.6pt}{\includegraphics[width=38pt]{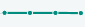}} & 4.9\% & 4.4\% & 4.3\% & 3.1\% & \raisebox{-2.6pt}{\includegraphics[width=38pt]{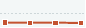}} \\
    BM25 + 4 sentences & 91.9\% & 80.7\% & 48.3\% & 47.6\% & \raisebox{-2.6pt}{\includegraphics[width=38pt]{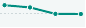}} & 88.0\% & 68.9\% & 3.0\% & 2.3\% & \raisebox{-2.6pt}{\includegraphics[width=38pt]{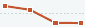}} \\
    BM25 + 8 sentences & 81.2\% & 80.2\% & 77.9\% & 32.0\% & \raisebox{-2.6pt}{\includegraphics[width=38pt]{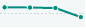}} & 80.3\% & 78.8\% & 74.1\% & 1.1\% & \raisebox{-2.6pt}{\includegraphics[width=38pt]{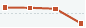}} \\
    \midrule
    Pronoun resolution before BM25 & 92.5\% & 84.0\% & 80.8\% & 75.2\% & \raisebox{-2.6pt}{\includegraphics[width=38pt]{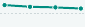}} & 85.5\% & 68.3\% & 60.0\% & 48.8\% & \raisebox{-2.6pt}{\includegraphics[width=38pt]{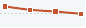}} \\
    16 recalibrated heads & 93.8\% & 92.5\% & 91.3\% & 87.0\% & \raisebox{-2.6pt}{\includegraphics[width=38pt]{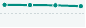}} & 87.2\% & 84.5\% & 83.0\% & 77.3\% & \raisebox{-2.6pt}{\includegraphics[width=38pt]{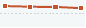}} \\
    \bottomrule
  \end{tabular*}
  \caption{Candidate recall by sentence distance between an entity name and its pronoun. Trend curves share a 0\% to 100\% scale, with a dashed line at 50\%.}
  \label{tab:dist}
\end{table*}

\paragraph{Edge Ordering.}
Because \method{} occasionally outperforms input-order Given in Table~\ref{tab:pub}, Table~\ref{tab:order} isolates edge ordering under a 16K output limit on shortest path and maximum flow from NLGraph-hard and node count from GraphQA. It compares four orderings: exact given edges in input order versus BFS order, and \method{}-collected edges in search order versus shuffled order. We also run a matched-order control over 120 questions across four tasks in which the union of both edge sets is placed into a single shared order before giving each solver only its own edges.

\begin{table*}[t]
  \centering\footnotesize
  \captionsetup{width=.96\textwidth}
  \setlength{\tabcolsep}{0pt}
  \renewcommand{\arraystretch}{1.0}
  \begin{tabular*}{.96\textwidth}{@{\extracolsep{\fill}}llccccccc@{}}
    \toprule
    \multirow{2}{*}{Model} & \multirow{2}{*}{Method} & \multicolumn{2}{c}{Accuracy} & \multicolumn{2}{c}{Tokens} & \multirow{2}{*}{Tool calls} & \multirow{2}{*}{Truncation} & \multirow{2}{*}{Time} \\
    \cmidrule(lr){3-4}\cmidrule(lr){5-6}
    & & Standard & Relaxed & Input & Output & & & \\
    \midrule
    \tablegroup{9}{l}{\textbf{Serial runs on the same RTX 4090}} \\
    Qwen3-8B & Full list & 50.8\% & 50.8\% & 2{,}980 & 7{,}155 & 0.00 & 10.2\% & 136.3\,s \\
    Qwen3-8B & BM25 & 40.6\% & 41.4\% & 612 & 4{,}776 & 0.00 & 5.5\% & 89.3\,s \\
    Qwen3-8B & Graph-CoT & 21.9\% & 21.9\% & 60{,}669 & 6{,}348 & 7.39 & 19.5\% & 126.4\,s \\
    Qwen3-8B & Python & 3.1\% & 78.9\% & 122 & 2{,}774 & 1.00 & 0.0\% & 52.1\,s \\
    \midrule
    \tablegroup{9}{l}{\textbf{Serial \method{} runs on RTX 4090 (HF BF16)}} \\
    Qwen3-8B & \method{} & 65.6\% & 72.7\% & 25{,}140 & 8{,}805 & 0.00 & 3.1\% & 184.3\,s \\
    Qwen3.5-9B & \method{} & 79.7\% & 84.4\% & 18{,}752 & 10{,}288 & 0.00 & 11.7\% & 530.7\,s \\
    \midrule
    \tablegroup{9}{l}{\textbf{Separate runs without comparable timings}} \\
    Qwen3-8B & Full list & 46.9\% & 47.7\% & 2{,}980 & 7{,}016 & 0.00 & 8.6\% & -- \\
    Qwen3-8B & \method{} & 64.8\% & 71.1\% & 23{,}511 & 8{,}399 & 0.00 & 1.6\% & -- \\
    Qwen3.5-9B & \method{} & 85.2\% & 88.3\% & 19{,}390 & 9{,}308 & 0.00 & 3.9\% & -- \\
    \bottomrule
  \end{tabular*}
  \caption{Accuracy and per-question inference cost on real-world networks. Relaxed credits correct answers outside the required format, and Truncation for \method{} reports solver truncation.}
  \label{tab:m5_pareto}
\end{table*}

Placing edges near the source first accounts for the advantage: on 2K-edge shortest path, switching Given from input order to BFS order lowers truncation from 38.0\% to 10.0\% and raises accuracy from 60.0\% to 86.0\%, whereas shuffling collected edges degrades accuracy and increases truncation. Maximum flow remains mostly truncated even in BFS order due to multi-path state tracking, while node counting is insensitive to edge order. In the matched-order control, Given and \method{} perform nearly identically, 76 versus 74 correct out of 120, with most disagreeing pairs occurring on identical prompts and seeds, confirming that once edge order is matched, residual differences lie within generation variance.

\begin{table*}[b]
  \centering\footnotesize
  \captionsetup{width=.91\textwidth}
  \setlength{\tabcolsep}{0pt}
  \renewcommand{\arraystretch}{1.0}
  \begin{tabular*}{.91\textwidth}{@{\extracolsep{\fill}}llccc@{}}
    \toprule
    \multirow{2}{*}{Stage} & \multirow{2}{*}{Operation} & \multicolumn{2}{c}{GPU time} & \multirow{2}{*}{Share} \\
    \cmidrule(lr){3-4}
    & & One query & Four queries & \\
    \midrule
    Prefill & Cache graph tokens & 32.3\,s & 32.3\,s & 0.2\% \\
    Locate & Rank edges with four heads & 26.0\,s & 104.1\,s & 0.4\% \\
    Read & Read four groups of eight & 498.5\,s & 1{,}999.2\,s & 7.6\% \\
    Verify & Check the combined replies & 786.3\,s & 3{,}149.9\,s & 11.9\% \\
    Collect & Continue the traversal & 1{,}902.0\,s & 7{,}619.4\,s & 28.8\% \\
    Solve & Answer in a fresh context & 3{,}931.1\,s & 12{,}964.5\,s & 51.1\% \\
    \midrule
    Total &  & 7{,}176.2\,s & 25{,}869.5\,s & 100.0\% \\
    \bottomrule
  \end{tabular*}
  \caption{Stage-wise GPU time of \method{} on Qwen3-8B under single-query and four-query workloads. Shares pool both workloads excluding warmup, and totals use unrounded timings.}
  \label{tab:eff}
\end{table*}

\paragraph{Unstructured Text.}
When graph relations are expressed in prose instead of explicit edge pairs, aliases and pronouns can spread a relation across multiple sentences. Tables~\ref{tab:format} through~\ref{tab:dist} evaluate five GraphArena input formats, namely edge lists, explicit sentences, aliases, pronouns, and mixed aliases and pronouns, measuring top-32 candidate recall over 240 queries per format in Table~\ref{tab:format} and neighbor extraction F1 over 120 queries per format in Table~\ref{tab:format_e2e}. They compare lexical BM25 with varying context windows and explicit pronoun resolution against four-head and 16-head calibrated attention under single-group versus four-group short-context reading.

On explicit names, both BM25 and attention retrieve nearly every relevant statement and grouped reading consistently improves neighbor F1 in Table~\ref{tab:format_e2e}. Under pronouns, expanding context windows helps BM25 only at short range: once eight sentences separate a name from its pronoun in Table~\ref{tab:dist}, all fixed BM25 windows fall below 3.2\% recall on pronoun statements, whereas 16 recalibrated heads maintain 77.3\% recall and outperform explicit pronoun resolution. However, end-to-end neighbor extraction remains difficult because short reading groups split coreferent sentences: the pronoun and its antecedent land in the same group on only 30.8\% of coreference queries, leaving end-to-end accuracy on Qwen3.5-9B low for both attention and BM25.

\subsection{Efficiency Analysis}
\label{app:cost}

\begin{table*}[tbp]
  \centering\footnotesize
  \setlength{\tabcolsep}{0pt}
  \renewcommand{\arraystretch}{1.02}
  \begin{tabular*}{\textwidth}{@{\extracolsep{\fill}}lccccccc@{}}
    \toprule
    \multirow{2}{*}{Task} & \multirow{2}{*}{Nodes} & \multicolumn{1}{c}{Edge recall} & \multicolumn{5}{c}{Answer accuracy} \\
    \cmidrule(lr){3-3}\cmidrule(l){4-8}
    & & \makebox[40pt]{\method{}} & \makebox[33pt]{Full list} & \makebox[33pt]{\method{}} & \makebox[33pt]{Given} & Given, BFS & Given, 14B \\
    \midrule
    \multirow{4}{*}{Shortest path} & 16 & 100.0\% & 13.3\% & 100.0\% & 93.3\% & 100.0\% & 93.3\% \\
     & 32 & 99.9\% & 20.0\% & 100.0\% & 86.7\% & 100.0\% & 86.7\% \\
     & 64 & 93.6\% & 6.7\% & 100.0\% & 66.7\% & 86.7\% & 73.3\% \\
     & 128 & 46.1\% & 20.0\% & 40.0\% & 26.7\% & 86.7\% & 13.3\% \\
    \midrule
    \multirow{4}{*}{Directed reachability} & 16 & 96.6\% & 13.3\% & 86.7\% & 100.0\% & 93.3\% & 100.0\% \\
     & 32 & 96.2\% & 6.7\% & 86.7\% & 80.0\% & 86.7\% & 93.3\% \\
     & 64 & 90.9\% & 20.0\% & 66.7\% & 60.0\% & 86.7\% & 66.7\% \\
     & 128 & 46.8\% & 26.7\% & 46.7\% & 20.0\% & 66.7\% & 13.3\% \\
    \midrule
    \multirow{4}{*}{Component size} & 16 & 100.0\% & 0.0\% & 93.3\% & 93.3\% & 100.0\% & 100.0\% \\
     & 32 & 99.9\% & 0.0\% & 40.0\% & 53.3\% & 60.0\% & 73.3\% \\
     & 64 & 88.7\% & 0.0\% & 0.0\% & 0.0\% & 6.7\% & 0.0\% \\
     & 128 & 46.4\% & 0.0\% & 0.0\% & 0.0\% & 0.0\% & 0.0\% \\
    \midrule
    \multirow{4}{*}{Topological sorting} & 16 & 99.8\% & 0.0\% & 26.7\% & 20.0\% & 80.0\% & 80.0\% \\
     & 32 & 99.6\% & 0.0\% & 0.0\% & 0.0\% & 0.0\% & 0.0\% \\
     & 64 & 91.3\% & 0.0\% & 0.0\% & 0.0\% & 0.0\% & 0.0\% \\
     & 128 & 47.8\% & 0.0\% & 0.0\% & 0.0\% & 0.0\% & 0.0\% \\
    \midrule
    Mean & & 84.0\% & 7.9\% & 49.2\% & 43.8\% & 59.6\% & 49.6\% \\
    \bottomrule
  \end{tabular*}
  \caption{Edge recall and answer accuracy as the relevant component grows. Given supplies the exact relevant edges in input or BFS order; all columns use Qwen3-8B except the \mbox{last on Qwen3-14B.}}
  \label{tab:ladder}
\end{table*}

\begin{table*}[tbp]
  \centering\footnotesize
  \setlength{\tabcolsep}{0pt}
  \renewcommand{\arraystretch}{1.02}
  \begin{tabularx}{\textwidth}{@{}p{54pt}*{4}{*{2}{>{\centering\arraybackslash}X}@{\hspace{4pt}}}>{\centering\arraybackslash}p{25pt}@{}}
    \toprule
    \multirow{2}{*}{Count} & \multicolumn{2}{c@{\hspace{4pt}}}{Shortest path} & \multicolumn{2}{c@{\hspace{4pt}}}{Reachability} & \multicolumn{2}{c@{\hspace{4pt}}}{Component size} & \multicolumn{2}{c@{\hspace{4pt}}}{Topological sort} & \multirow{2}{*}{Total} \\
    \cmidrule(l{2pt}r{6pt}){2-3}\cmidrule(l{2pt}r{6pt}){4-5}\cmidrule(l{2pt}r{6pt}){6-7}\cmidrule(l{2pt}r{6pt}){8-9}
    & 16 & 32 & 16 & 32 & 16 & 32 & 16 & 32 & \\
    \midrule
    \tablegroup{10}{l}{\textbf{Edges across all runs}} \\
    Relevant & 480 & 960 & 445 & 934 & 480 & 960 & 423 & 902 & 5{,}584 \\
    Recovered & 480 & 959 & 429 & 901 & 480 & 959 & 422 & 898 & 5{,}528 \\
    Added & 0 & 0 & 0 & 1 & 14 & 36 & 0 & 3 & 54 \\
    \midrule
    \tablegroup{10}{l}{\textbf{Solver outcomes on exact inputs}} \\
    Exact inputs & 15 & 14 & 14 & 10 & 14 & 11 & 14 & 13 & 105 \\
    \midrule
    Correct & 15 & 14 & 13 & 10 & 14 & 5 & 4 & 0 & 75 \\
    Truncated & 0 & 0 & 0 & 0 & 0 & 3 & 4 & 13 & 20 \\
    Wrong & 0 & 0 & 1 & 0 & 0 & 3 & 2 & 0 & 6 \\
    Invalid & 0 & 0 & 0 & 0 & 0 & 0 & 4 & 0 & 4 \\
    \bottomrule
  \end{tabularx}
  \captionsetup{width=\linewidth}
  \caption{Collected edge counts and solver outcomes at 16 and 32 nodes. The bottom four rows restrict outcomes to runs where the solver received all and only the relevant edges.}
  \label{tab:exact_inputs}
\end{table*}

Tables~\ref{tab:m5_pareto} and~\ref{tab:eff} measure practical inference cost from two complementary angles. Table~\ref{tab:m5_pareto} compares accuracy, token usage, tool calls, truncation, and per-question latency across full-list reading, single-shot BM25, Graph-CoT, Python code generation, and \method{} on 128 graphs of roughly 1K edges, while Table~\ref{tab:eff} profiles GPU time across all six stages of \method{} on Qwen3-8B over 20 synthetic graphs of roughly 1K edges on an RTX 5090 under one versus four queries per graph.

Across baselines in Table~\ref{tab:m5_pareto}, Graph-CoT consumes over 60K input tokens per question across 7.39 tool calls yet reaches only 21.9\% accuracy, and Python code generation frequently omits required answer tags despite executing successfully. By contrast, \method{} requires zero external tool calls, substantially reduces solver truncation, and reaches 64.8\% standard accuracy on Qwen3-8B and 85.2\% on Qwen3.5-9B. In dedicated single-RTX-4090 serial runs under native HuggingFace BF16, \method{} averages 184.3\,s per question on Qwen3-8B with 92.1\% mean edge recall and 530.7\,s on Qwen3.5-9B with 95.0\% mean edge recall and 404.4\,s spent in Solve, reflecting practical wall-clock cost instead of an algorithmic speedup over vLLM baselines. Across these \method{} runs, the collector reaches its budget on 22 Qwen3-8B and 3 Qwen3.5-9B questions in the serial HF BF16 setting, and on 5 questions in the separate Qwen3.5-9B evaluation.

In the stage breakdown in Table~\ref{tab:eff}, these synthetic graphs produce longer collection and solve traces than the 128 real-world graphs in Table~\ref{tab:m5_pareto}. Prefilling and four-head edge scoring together account for only 0.6\% of total GPU time, whereas reading, verification, and traversal collection take 48.3\% and fresh-context solving takes 51.1\%. Reusing the cached graph across four queries reduces mean per-query prefill time from 1.62\,s to 0.40\,s, while total mean GPU time drops from 358.8\,s to 323.4\,s mainly because Solve generations are shorter on the multi-query workload.

\subsection{Remaining Limits}

To measure where \method{} breaks down as the relevant subgraph expands, Table~\ref{tab:ladder} extends Figure~\ref{fig:search} across four tasks and source-component sizes from 16 to 128 nodes, using 1K unrelated edges and 15 questions per task and size. Under a shared 16K solver output limit, it compares full-list reading, \method{}, and Given in input order, BFS order, and on Qwen3-14B. To rule out collection errors directly, Table~\ref{tab:exact_inputs} restricts the 16- and 32-node runs to exact solver inputs verified by hash to contain all and only the relevant edges.

\method{} sustains 88.7\% to 100.0\% edge recall through 64 nodes before the collection budget reduces recall below 48\% at 128 nodes. Even so, solver accuracy diverges by task: shortest path stays at 100.0\% through 64 nodes, whereas component size drops to 40.0\% at 32 nodes and 0.0\% by 64 nodes, and topological sorting reaches 0.0\% by 32 nodes even when Given supplies the exact edges. The exact-input audit in Table~\ref{tab:exact_inputs} confirms this separation: at 32 nodes on exact inputs alone, Qwen3-8B still solves all 14 shortest-path instances, whose targets lie within three hops, yet solves only 5 of 11 component-size instances and 0 of 13 topological sorting instances, every one of which reaches the 16K output limit. Even near-perfect edge collection therefore cannot overcome the state-maintenance bottleneck once global multi-step tracking is required.

To test whether component-size errors stem from graph traversal or from deduplicating repeated endpoints, Table~\ref{tab:l3_dedup} compares three matched prompts on Qwen3-8B over the 15 32-node edge lists from Table~\ref{tab:ladder}, 11 of which have exact recovered subgraphs, under a 16K output limit and uniform \texttt{<answer>} formatting: asking for component size from the edge list, asking for the number of distinct endpoints in the same edge list, and counting the deduplicated node list directly.

Counting the deduplicated node list reaches 100.0\% accuracy in under 3K tokens with no truncation, confirming that counting 32 items is not the bottleneck. Removing traversal and asking only for distinct endpoints remains difficult, with every failure reaching the output limit while rechecking previously seen nodes; it yields no reliable gain over component size under an exact paired test at $p = 0.727$, while trailing deduplicated counting at $p = 0.0039$. Even without explicit graph traversal, tracking a growing set of distinct nodes across repeated edges remains a core state-maintenance failure.

\begin{table}[htbp]
  \centering\footnotesize
  \setlength{\tabcolsep}{0pt}
  \renewcommand{\arraystretch}{1.08}
  \begin{tabular*}{\linewidth}{@{\extracolsep{\fill}}lcccc@{}}
    \toprule
    \multirow{2}{*}{Prompt} & \multicolumn{2}{c}{Accuracy} & \multirow{2}{*}{Truncated} & \multirow{2}{*}{Tokens} \\
    \cmidrule(lr){2-3}
    & All & Exact & & \\
    \midrule
    Component size     &  26.7\% &  27.3\% & 33.3\% & 15{,}248 \\
    Distinct endpoints &  40.0\% &  54.5\% & 60.0\% & 14{,}978 \\
    Deduplicated nodes & 100.0\% & 100.0\% &  0.0\% &  2{,}954 \\
    \bottomrule
  \end{tabular*}
  \caption{Node-counting control on Qwen3-8B across matched prompts. Exact restricts accuracy to instances with exact recovered subgraphs; Truncated and Tokens report rates and mean output length across all runs.}
  \label{tab:l3_dedup}
\end{table}

\section{Control Analyses}
\label{app:v7_controls}

\subsection{Decoding Controls}

\begin{table*}[tbp]
  \centering\footnotesize
  \captionsetup{width=.90\textwidth,skip=4pt}
  
  \setlength{\tabcolsep}{0pt}
  \renewcommand{\arraystretch}{1.12}
  \begin{tabular*}{.90\textwidth}{@{\extracolsep{\fill}}lccccccc@{}}
    \toprule
    \multirow{2}{*}{Model} & \multicolumn{2}{c}{Accuracy} & \multicolumn{2}{c}{Truncation} & \multicolumn{3}{c}{Across three seeds} \\
    \cmidrule(lr){2-3}\cmidrule(lr){4-5}\cmidrule(l){6-8}
    & Greedy & Sampled & Greedy & Sampled & SD & Vote & Any \\
    \midrule
    \tablegroup{8}{l}{\textbf{Clean graphs (54 questions)}} \\
    Qwen3-8B & 29.6\% & 35.2\% & 55.6\% & 29.6\% & 3.2\,pp & 37.0\% & 46.3\% \\
    Qwen3-14B & 46.3\% & 38.9\% & 27.8\% & 17.3\% & 3.2\,pp & 42.6\% & 55.6\% \\
    Qwen3-32B & 44.4\% & 44.4\% & 29.6\% & 8.0\% & 4.9\,pp & 53.7\% & 61.1\% \\
    Qwen3.5-9B & 44.4\% & 59.3\% & 53.7\% & 34.0\% & 1.9\,pp & 72.2\% & 77.8\% \\
    Qwen3.5-27B & 83.3\% & 87.7\% & 16.7\% & 10.5\% & 2.8\,pp & 92.6\% & 92.6\% \\
    \midrule
    \tablegroup{8}{l}{\textbf{Real networks (128 questions)}} \\
    Qwen3-8B & 46.1\% & 49.2\% & 24.2\% & 8.6\% & 1.6\,pp & 57.8\% & 62.5\% \\
    Qwen3-14B & 52.3\% & 55.2\% & 9.4\% & 5.5\% & 2.0\,pp & 58.6\% & 65.6\% \\
    Qwen3.5-9B & 36.7\% & 69.0\% & 62.5\% & 25.5\% & 4.0\,pp & 82.8\% & 84.4\% \\
    Qwen3.5-27B & 65.6\% & 84.6\% & 32.8\% & 12.8\% & 1.6\,pp & 96.9\% & 97.7\% \\
    \midrule
    \tablegroup{8}{l}{\textbf{Unrelated edges (60 questions at three lengths)}} \\
    Qwen3-8B & 48.3\% & 54.8\% & 33.9\% & 22.0\% & 1.2\,pp & 63.3\% & 68.9\% \\
    Qwen3-14B & 58.9\% & 59.3\% & 16.7\% & 15.2\% & 0.8\,pp & 65.0\% & 70.0\% \\
    Qwen3.5-9B & 52.8\% & 55.0\% & 47.2\% & 44.8\% & 0.6\,pp & 69.4\% & 69.4\% \\
    Qwen3.5-27B & 79.4\% & 86.9\% & 19.4\% & 11.3\% & 2.5\,pp & 95.0\% & 96.7\% \\
    \midrule
    \tablegroup{8}{l}{\textbf{Search history (36 graphs with two prompts each)}} \\
    Qwen3.5-9B & 43.1\% & 38.0\% & 51.4\% & 54.6\% & 3.5\,pp & 50.0\% & 54.2\% \\
    \midrule
    \tablegroup{8}{l}{\textbf{Intermediate state (48 graphs with three prompts each)}} \\
    Qwen3.5-27B & 82.6\% & 82.6\% & 9.7\% & 8.3\% & 4.3\,pp & 87.5\% & 92.4\% \\
    \bottomrule
  \end{tabular*}
  \caption{Accuracy and truncation under greedy decoding and three sampled runs per question. SD is the sample standard deviation in percentage points across seeds; Vote scores the most frequent valid answer, and Any credits a question solved at least once.}
  \label{tab:m1_sampling}
\end{table*}

To verify that our main findings are not artifacts of greedy decoding, Table~\ref{tab:m1_sampling} compares each greedy baseline against three sampled runs using seeds 101, 202, and 303 with $T=0.6$, \mbox{top-$p=0.95$}, and \mbox{top-$k=20$} across five test sets. These comprise 54 clean-graph questions at 24, 48, and 64 nodes, 128 real-world network questions with 1K edges, 60 unrelated-edge questions at 0, 500, and 2K edges, and two intermediate-state sets, namely Keep and Reset from Table~\ref{tab:s1_gold_full} on Qwen3.5-9B and Direct, Gold, and Pruned from Table~\ref{tab:e1_full} on Qwen3.5-27B. Under majority voting, ties go to the earliest seed and questions with no valid response count as incorrect. To further check cross-seed stability, we extend the 54 clean-graph questions to five seeds on Qwen3-14B and Qwen3.5-27B by adding seeds 404 and 505.

\begin{table*}[tbp]
\begin{minipage}[t]{\columnwidth}\vspace{0pt}
  \centering\scriptsize
  \captionsetup{skip=4pt}
  \setlength{\tabcolsep}{1.5pt}
  \renewcommand{\arraystretch}{1.14}
  \begin{tabularx}{\columnwidth}{@{}>{\raggedright\arraybackslash}p{32pt}>{\raggedright\arraybackslash}p{32pt}*{4}{>{\centering\arraybackslash}X}@{}}
    \toprule
    \multicolumn{2}{@{}l}{Model} & \multicolumn{2}{c}{Greedy (96)} & \multicolumn{2}{c}{Sampled (288)} \\
    \midrule
    \multicolumn{2}{@{}l}{Qwen3-8B} & \multicolumn{2}{c}{68.8\%} & \multicolumn{2}{c}{72.9\%} \\
    \multicolumn{2}{@{}l}{Qwen3-14B} & \multicolumn{2}{c}{78.1\%} & \multicolumn{2}{c}{80.2\%} \\
    \multicolumn{2}{@{}l}{Qwen3.5-9B} & \multicolumn{2}{c}{79.2\%} & \multicolumn{2}{c}{97.6\%} \\
    \multicolumn{2}{@{}l}{Qwen3.5-27B} & \multicolumn{2}{c}{96.9\%} & \multicolumn{2}{c}{99.3\%} \\
    \midrule
    \tablegroup{6}{l}{\textbf{Qwen3.5-9B accuracy}} \\
    \multirow{2}{*}{Depth} & \multirow{2}{*}{Width} & \multicolumn{2}{c}{Shortest path} & \multicolumn{2}{c}{Longest path} \\
    \cmidrule(lr){3-4}\cmidrule(l){5-6}
    & & Greedy & Sampled & Greedy & Sampled \\
    \midrule
    Shallow & Narrow & 91.7\% & 100.0\% & 91.7\% & 100.0\% \\
    Shallow & Wide & 100.0\% & 100.0\% & 83.3\% & 97.2\% \\
    \midrule
    Deep & Narrow & 75.0\% & 100.0\% & 41.7\% & 91.7\% \\
    Deep & Wide & 91.7\% & 97.2\% & 58.3\% & 94.4\% \\
    \bottomrule
  \end{tabularx}
  \caption{Path-query accuracy under greedy and sampled decoding, with a breakdown on Qwen3.5-9B by search depth and frontier width. Sampled averages three runs per question.}
  \label{tab:m3_t1}
\end{minipage}\hfill%
\begin{minipage}[t]{\columnwidth}\vspace{0pt}
  \centering\scriptsize
  \captionsetup{skip=4pt}
  \setlength{\tabcolsep}{1.5pt}
  \renewcommand{\arraystretch}{1.14}
  \begin{tabularx}{\columnwidth}{@{}>{\raggedright\arraybackslash}p{32pt}>{\centering\arraybackslash}p{32pt}*{4}{>{\centering\arraybackslash}X}@{}}
    \toprule
    \multicolumn{2}{@{}l}{Model} & \multicolumn{2}{c}{Greedy (64)} & \multicolumn{2}{c}{Sampled (192)} \\
    \midrule
    \multicolumn{2}{@{}l}{Qwen3-8B} & \multicolumn{2}{c}{53.1\%} & \multicolumn{2}{c}{64.6\%} \\
    \multicolumn{2}{@{}l}{Qwen3-14B} & \multicolumn{2}{c}{71.9\%} & \multicolumn{2}{c}{62.0\%} \\
    \multicolumn{2}{@{}l}{Qwen3.5-9B} & \multicolumn{2}{c}{10.9\%} & \multicolumn{2}{c}{41.1\%} \\
    \multicolumn{2}{@{}l}{Qwen3.5-27B} & \multicolumn{2}{c}{31.2\%} & \multicolumn{2}{c}{47.9\%} \\
    \midrule
    \tablegroup{6}{l}{\textbf{Qwen3.5-9B accuracy}} \\
    \multirow{2}{*}{Nodes} & \multirow{2}{*}{Edges} & \multicolumn{2}{c}{Cyclic} & \multicolumn{2}{c}{Acyclic} \\
    \cmidrule(lr){3-4}\cmidrule(l){5-6}
    & & Greedy & Sampled & Greedy & Sampled \\
    \midrule
    24 & 0 & 62.5\% & 100.0\% & 0.0\% & 62.5\% \\
    24 & 1K & 12.5\% & 25.0\% & 0.0\% & 0.0\% \\
    \midrule
    48 & 0 & 12.5\% & 83.3\% & 0.0\% & 29.2\% \\
    48 & 1K & 0.0\% & 29.2\% & 0.0\% & 0.0\% \\
    \bottomrule
  \end{tabularx}
  \caption{Cycle-detection accuracy under greedy and sampled decoding, with a breakdown on Qwen3.5-9B by graph size and unrelated edges. Sampled averages three runs per question.}
  \label{tab:m3_t2}
\end{minipage}
\end{table*}

Sampling without a presence penalty reduces truncation substantially on the Qwen3.5 models and yields the largest accuracy gains on real-world networks, where Qwen3.5-9B truncation drops by 37.0 percentage points and Qwen3.5-27B rises by 19.0 percentage points to 84.6\%, overtaking Qwen3.5-9B at 69.0\%. Across the 48 intermediate-state graphs from Table~\ref{tab:e1_full}, uniform $T=0.6$ sampling reaches 94.4\% on Direct and 93.8\% on Gold, closing the gap seen under Qwen3.5's official presence penalty, yet Pruned still drops to 59.7\% from repeated partial-graph rechecking. Reducing truncation also shifts relative rankings for Qwen3.5-9B, which overtakes Qwen3-8B and Qwen3-14B by rising from 36.7\% to 69.0\% on real-world networks and from 44.4\% to 59.3\% on clean graphs. Even so, sampling does not remove the underlying scaling bottleneck: on clean graphs, Qwen3-32B truncates far less often under sampling yet keeps the same 44.4\% mean accuracy, and cross-seed standard deviations remain small. The five-seed extension confirms this stability, with Qwen3-14B averaging 42.2\% at a standard deviation of 5.1 percentage points and Qwen3.5-27B averaging 87.8\% at 2.1 percentage points. Figure~\ref{fig:paired} summarizes paired decoding intervals for selected models.

\subsection{Structural Controls}

Tables~\ref{tab:m3_t1} and~\ref{tab:m3_t2} report the four models evaluated under both decoding strategies; under greedy decoding alone, Qwen3-32B scores 72.9\% on the path questions and 59.4\% on the cycle questions.

\paragraph{Traversal Topology.}
To test how search depth and frontier width affect multi-step reasoning at a fixed graph size, we construct 48 clean 32-node graphs across four combinations of shallow versus deep and narrow versus wide traversals. The source reaches 5 to 13 nodes in shallow narrow graphs and all 32 nodes in deep wide graphs. On each graph we ask for both the shortest path and the longest path between the same node pair, yielding 96 questions in Table~\ref{tab:m3_t1}. Under greedy decoding, deep narrow graphs are especially difficult for Qwen3.5-9B on longest path at 41.7\%, whereas sampling raises Qwen3.5-9B above 91\% in every condition and Qwen3.5-27B to 99.3\%. Depth-driven greedy drops at 32 nodes therefore reflect decoding sensitivity, even though larger clean graphs still degrade under sampling in Table~\ref{tab:m1_sampling}.

\paragraph{Cycle Detection.}
To test global verification when degree-distribution shortcuts are ruled out, Table~\ref{tab:m3_t2} evaluates eight cyclic and eight acyclic graphs at each combination of 24 or 48 nodes and 0 or 1K unrelated edges, yielding 64 questions. Every cyclic and acyclic pair shares identical in-degree and out-degree sequences, and adding 1K unrelated edges lowers the output limit from 32K to 16K. Verifying acyclic graphs, which requires exhaustive checking, proves consistently harder than detecting a cycle: sampling helps Qwen3.5-9B substantially on clean graphs, raising 24-node cyclic accuracy to 100.0\% and acyclic accuracy to 62.5\%. Yet once 1K unrelated edges are added, neither greedy nor sampled decoding produces a single correct answer on acyclic graphs.

\section{Representative Prompts}
\label{app:prompts}
\definecolor{klteal}{HTML}{006D65}
\definecolor{klrust}{HTML}{A63F20}
\definecolor{klgrey}{HTML}{4A606B}
\definecolor{klpaper}{HTML}{EFF4F5}
\definecolor{klgreen}{HTML}{EEF7F5}
\definecolor{klrose}{HTML}{FCF4F0}
\newcommand{\klomit}{\textnormal{\color{klgrey}\emph{[\ldots]}}}
\newcommand{\klmark}[1]{\textcolor{klteal}{\textbf{#1}}}
\newcommand{\klwarn}[1]{\textcolor{klrust}{\textbf{#1}}}
\newcommand{\klpair}[2]{%
  \par\noindent\begin{minipage}[t]{.484\linewidth}\vspace{0pt}#1\end{minipage}%
  \hfill\begin{minipage}[t]{.484\linewidth}\vspace{0pt}#2\end{minipage}\par}
\definecolor{klrule}{HTML}{C6D3D6}
\definecolor{klink}{HTML}{243E48}
\newcommand{\klmono}{\raggedright\ttfamily\fontsize{10}{12.7}\selectfont}
\newcommand{\klsmall}{\raggedright\ttfamily\fontsize{8.5}{10.6}\selectfont}
\newcommand{\kltext}[1]{{\color{klgrey}\normalfont\small #1}}
\newcommand{\klhair}{\par\nointerlineskip{\color{klrule}\hrule height .45pt}\nointerlineskip}
\newcommand{\klframe}[1]{%
  \par\noindent\begingroup\setlength{\fboxsep}{0pt}\setlength{\fboxrule}{.55pt}%
  \fcolorbox{klrule}{white}{\begin{minipage}{\dimexpr\linewidth-2\fboxrule\relax}%
   \setlength{\parskip}{0pt}#1\end{minipage}}\endgroup\par}
\newcommand{\klband}[3][white]{%
  \par\nointerlineskip\noindent\begingroup\setlength{\fboxsep}{0pt}%
  \colorbox{#1}{\hspace{8pt}\begin{minipage}{\dimexpr\linewidth-16pt\relax}%
    \vspace*{#2}\raggedright #3\par\vspace*{#2}%
  \end{minipage}\hspace{8pt}}\endgroup\par\nointerlineskip}
\newcommand{\klhead}[2]{\klband[klpaper]{6pt}{{\color{klink}\bfseries #1}\hfill\kltext{#2}}}
\newcommand{\klkey}[3][t]{\noindent\begin{minipage}[#1]{.175\linewidth}
  \raggedright\small\bfseries\color{klink}#2\end{minipage}\hfill
  \begin{minipage}[#1]{.805\linewidth}#3\end{minipage}\par}
\newcommand{\klanswer}[4]{%
  \begingroup\setlength{\fboxsep}{0pt}%
  \colorbox{#1}{\begin{minipage}[c][36pt][c]{\linewidth}\centering
  {\color{#2}\normalsize\bfseries #3}\par\vspace{2pt}
  {\small\color{#2}#4}\end{minipage}}\endgroup}
\newcommand{\klright}[1]{\klanswer{klgreen}{klteal}{#1}{Submitted}}
\newcommand{\kllimit}{\klanswer{klrose}{klrust}{No answer}{Output limit}}
\newcommand{\klrow}[4]{%
  \klhair\klband{11pt}{%
  \begin{minipage}[c]{.177\linewidth}\raggedright{\small\bfseries #2}\par\vspace{3pt}\kltext{#1}\end{minipage}\hfill
  \begin{minipage}[c]{.6\linewidth}\klmono#3\end{minipage}\hfill
  \begin{minipage}[c]{.186\linewidth}#4\end{minipage}}}
\newcommand{\klcols}{\klband{3.5pt}{%
\makebox[.177\linewidth][l]{\kltext{Input}}\hfill
\makebox[.60\linewidth][l]{\kltext{Model output}}\hfill
\makebox[.186\linewidth][c]{\kltext{Final answer}}}}
\newcommand{\klroadnode}[2]{%
  \put(#1,4.7){\makebox(0,0){\small\textbf{#2}}}%
  \put(#1,1.1){\makebox(0,0){\color{klteal}\Large$\bullet$}}}
\newcommand{\klweight}[2]{\put(#1,2.9){\makebox(0,0){\small\color{klteal}#2}}}
\newcommand{\klroute}{%
  \begingroup\setlength{\unitlength}{.01\linewidth}
  \begin{picture}(100,6.3)
    {\linethickness{1pt}\color{klgrey!55}\put(6.5,1.1){\line(1,0){88}}}
    {\linethickness{2.1pt}\color{klteal}\put(22,1.1){\line(1,0){14.5}}}
    \klroadnode{6.5}{Mahmoud}\klroadnode{22}{United}\klroadnode{36.5}{mec}%
    \klroadnode{51}{empty}\klroadnode{65.5}{sid}\klroadnode{80}{slogans}\klroadnode{94.5}{ballots}%
    \klweight{14.25}{24}\klweight{29.25}{\textbf{39}}\klweight{43.75}{20}%
    \klweight{58.25}{4}\klweight{72.75}{47}\klweight{87.25}{30}%
  \end{picture}\endgroup}
The model sees only text. We reflow the prompts in the spanning panels below and mark omissions with \klomit. Read the first edge list across rows. Figure~\ref{fig:promptgraph} shows how to answer two questions about the same input.

\subsection{Synthetic Graph Prompts}
The top panel of the synthetic prompt example shows the full shortest-path prompt alongside the underlying graph. The component containing \texttt{1752} includes \texttt{1752} and the three nodes on the path, giving \klmark{four nodes} in all. The four additional task templates below it use other inputs, with reachability evaluated on a directed version of \mbox{the same graph.}

\begin{figure*}[tbp]
\klframe{\klhead{I.1\quad Synthetic Graph Prompts}{Shortest path and five task templates}
\klband{6pt}{%
\begin{minipage}[t]{.52\linewidth}\vspace{0pt}\klsmall
Graph: undirected\\
Weighted: false\\
Nodes: 5861, 7537, 2763, 8909, 1752, 6487, 9593, 8236, 4625, 9168, 5159, 2516\\
Edges:\\
\begin{tabular*}{.94\linewidth}{@{\extracolsep{\fill}}ccc@{}}
5861 6487 & 7537 2763 & 8236 9168 \\
4625 8236 & 2763 6487 & 8909 1752 \\
6487 9168 & 2516 1752 & 5159 6487 \\
\klmark{9593 8909} & 4625 7537 & 7537 6487 \\
\klmark{8909 2516} & 8236 2763
\end{tabular*}\\[3pt]
What is the shortest path length in edges from 2516 to 9593? Return an integer.\\[3pt]
Reason freely. End with exactly one final answer inside <answer> and </answer>. Inside the tags use only the requested JSON value: an integer, true/false, or a JSON list of node labels. Do not put explanations inside the answer tags.
\end{minipage}\hfill
\begin{minipage}[t]{.44\linewidth}\vspace{0pt}
\includegraphics[width=\linewidth]{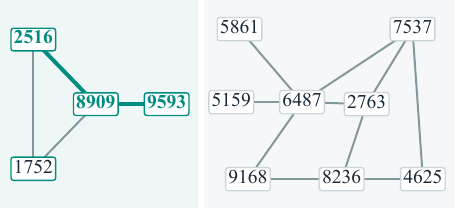}
\captionsetup{hypcap=false,skip=3pt}
\captionof{figure}{Each shaded region is one \mbox{component}. The highlighted path connects \texttt{2516} to \texttt{9593} through \texttt{8909}.}
\label{fig:promptgraph}
\smallskip
\raggedright\footnotesize
The shortest path takes \klmark{two hops}. It bypasses \texttt{1752}, even though this node is adjacent to both \texttt{2516} and \texttt{8909}.
\end{minipage}}
\klhair
\klband[klgreen]{5pt}{\klkey{Component size}{\klsmall How many nodes belong to the connected component containing 1752? Return an integer.}}
\klhair
\klband[klpaper]{3.5pt}{\klkey{Reachability}{\klsmall Is 1752 reachable from 9593 following edge direction? Return a JSON boolean: true or false.}}
\klhair
\klband[klpaper]{3.5pt}{\klkey{Component count}{\klsmall How many connected components does the entire graph have? Count isolated nodes as components. Return an integer.}}
\klhair
\klband[klpaper]{3.5pt}{\klkey{Longest path}{\klsmall What is the maximum total edge weight of a directed path from N2172 to N6386? Return an integer.}}
\klhair
\klband[klpaper]{3.5pt}{\klkey{Topological sorting}{\klsmall Give any valid complete topological ordering of all declared nodes. Put the complete JSON list inside the required answer tags.}}}
\end{figure*}

\begin{figure*}[tbp]
\klframe{\klhead{I.2\quad Directed Graph Prompts}{Citation network (left) and synthetic directed graph (right)}
\klband{5pt}{\klpair{\klsmall
Edges:\\
ACPI: methyl\\
\klomit\\
Bray: Fern NF Paula Restart\\
\klomit\\
\klmark{unp: Paula}\\
\klomit\\[3pt]
Question: List a topological order of all nodes in the weak component containing unp. Use a JSON array of quoted node names.}%
{\klsmall
Graph: directed\\
Weighted: false\\
Nodes: N49576, N60216, N96035, \klomit\\
Edges:\\
N49946 -> N56171\\
N54490 -> N58359\\
N49576 -> N10465\\
\klomit\\[3pt]
Does the directed graph contain any directed cycle? Return the JSON boolean true or false.}}
\klband[klgreen]{4.5pt}{\klpair{\small\texttt{unp} must precede \texttt{Paula}.}{\small The full graph has no directed cycle.}}}
\end{figure*}

\begin{figure*}[tbp]
\klframe{\klhead{I.3\quad State-Edit Prompts}{Component size, Qwen3-14B}
\klband{5pt}{\klsmall A computation has already reached the following intermediate state.\\
Continue from this state using the full graph above; you may check and correct it if necessary.\\[2pt]
Already processed nodes in order: N1645, \klmark{N4311}, N4474, N7688, N9527}
\klhair
\klband[klgreen]{4.5pt}{\klkey[c]{Original\\\normalfont\klmark{12 nodes}}{\klsmall Discovered (visited) nodes: N1476, N1645, \klmark{N4311}, N4474, N7356, N7688, N9527}}
\klband[klrose]{4.5pt}{\klkey[c]{Edited\\\normalfont\klwarn{11 nodes}}{\klsmall Discovered (visited) nodes: N1476, N1645, \phantom{N4311, }N4474, N7356, N7688, N9527}}
\klband{6pt}{\klsmall Queue of discovered but not yet expanded nodes, front first: N7356, N1476\\
Continue expanding the queue and count all distinct nodes discovered when traversal finishes.}}
\end{figure*}

\begin{figure*}[tbp]
\klframe{\klhead{I.4\quad Trace-Reset Prompts}{Component size, Keep and Reset}
\klband[klpaper]{6pt}{\klkey{Keep only}{\klsmall Observed reasoning before the handoff, verbatim:\\
The user wants to find the number of nodes in the connected component containing the node \textasciigrave N8040\textasciigrave{} in a given undirected graph.\\
\klomit}}
\klband{6pt}{\klkey{Keep and Reset}{\klsmall Verified intermediate state at the checkpoint:\\
\{"frontier": ["N9471", "N0146", \klomit],\\
\hspace*{0.525em}"processed": ["N8040", "N0000", \klomit],\\
\hspace*{0.525em}"visited": ["N0000", "N0128", \klomit]\}\\[3pt]
Continue from this state and answer the original question. How many nodes are in the connected component containing N8040? Return an integer. End with exactly one JSON value inside <answer> and </answer>.}}}
\end{figure*}
\begin{figure*}[tbp]
\klframe{\klhead{I.5\quad \method{} Collection Prompts}{Collector, Reader, and traversal transcript}
\klband[klpaper]{6pt}{\klkey{Collector}{\klsmall Collect the connected component of a node of a large graph: find every edge that touches the node or any node reachable from it, ignoring the direction of edges. You cannot see the graph. You must ask for what you want to read: write "Look X" and the line "Keep:" shows the edges of the graph that a reader found for X. Search breadth first. \klomit{} When the queue is empty, write "Answer: done". Never guess. Now collect the component of Mahmoud.}}
\klhair\klband[klpaper]{6pt}{\klkey{Reader}{\klsmall Task: Copy every edge that contains node United, exactly as written in the list. Do not copy any other edge. If no edge contains it, write none.}}
\klband{6pt}{\klpair{\klsmall Visit Mahmoud (\#1)\\
Look Mahmoud\\
\klmark{Keep: 24:United - Mahmoud}\\
Neighbors: United\\
New United (from Mahmoud) \#2\\
Queue: United}{\klsmall Visit United\\
Look United\\
\klmark{Keep: 39:mec - United, 24:United - Mahmoud}\\
Neighbors: Mahmoud, mec\\
New mec (from United) \#3\\
Queue: mec}}}
\end{figure*}

\subsection{Directed Graph Prompts}
Each citation points from the name before the colon to a name after it. Direction matters for ordering but not for membership in a weak component. We test for cycles in the entire graph, matching the structural controls in Appendix~\ref{app:v7_controls}.

\subsection{State-Edit Prompts}
We remove \texttt{N4311} from the discovered set alone. The graph still contains the edge \texttt{N1645 N4311}. The shaded rows in Panel~I.3 pair each version of the line with the model's answer in Section~\ref{sec:f3_state}. The model notices the discrepancy and still undercounts by one; in its reasoning, it asks ``\texttt{So N4311 is processed but not discovered?}''

\begin{figure*}[t]
\klframe{\klhead{J.1\quad Reverse-Listed Edge}{Road shortest path, Qwen3-8B}
\klband[klpaper]{6pt}{%
\begin{minipage}[c]{.39\linewidth}\klmono
United: Mahmoud@24\\
mec: \klmark{United@39} empty@20
\end{minipage}\hfill
\begin{minipage}[c]{.575\linewidth}\small\raggedright
Question: What is the minimum total length in meters from Mahmoud to ballots? Both inputs list each road once. We draw the shortest route below. Its second road appears under \texttt{mec}, though the route reaches \texttt{United} first.
\end{minipage}}
\klband[klpaper]{3.5pt}{\klroute}
\klcols
\klrow{J.1a}{Full list}{Wait, let me check if there's a node named "United" in any other line.\\
\klomit\\
But I've checked all lines and can't find any.}{\kllimit}
\klrow{J.1b}{Roads from \method{}}{Also, mec is connected to \klmark{United@39}, which means United is connected to mec with 39.\\
\klomit\\
<answer>164</answer>}{\klright{164 m}}}
\end{figure*}

\subsection{Trace-Reset Prompts}
In Panel~I.4, we hold the reference state fixed for the component of \texttt{N8040}. Keep includes the earlier reasoning, whereas Reset skips it and resumes directly from the shared state in Table~\ref{tab:s1_gold_full}.

\begin{figure*}[t]
\klframe{\klhead{J.2\quad Unsubmitted Correct Count}{Component size, Qwen3.5-27B}
\klband[klpaper]{6pt}{\small Question: How many nodes belong to the connected component containing \texttt{N7736}? In the state-pruning test from Table~\ref{tab:e1_full}, the question refers to the original graph and the last two runs share the same search state: of 10 discovered nodes, 6 have been processed and 4 are in the queue. Pruning removes the six edges between processed nodes.}
\klcols
\klrow{J.2a}{Full graph\\\normalfont No state}{11. N2811\\
12. N9974\\
Total count: 12.\\
<answer>12</answer>}{\klright{12 nodes}}
\klrow{J.2b}{Full graph\\\normalfont With state}{Thus, the connected component containing N7736 consists of exactly these 12 nodes.\\[2pt]
<answer>12</answer>}{\klright{12 nodes}}
\klrow{J.2c}{Pruned graph\\\normalfont With state}{The "found" ones are 10.\\
The "to be found" are 2 (N2811, N9974).\\
\klmark{Total 12.}\\
\klomit{} Wait, let's verify N1294 neighbors again.\\
\klomit{} Let's verify N2075 neighbors.}{\kllimit}}
\end{figure*}

\subsection{\method{} Collection Prompts}
In Panel~I.5, the collector chooses which node to visit. For \texttt{Look United}, the controller uses the query \mbox{\texttt{Neighbors of United:}} to rank edges. The reader checks the top 32 in four groups of eight and verifies the combined replies, and the controller inserts the highlighted \texttt{Keep} lines following Algorithm~\ref{alg:air}. The solver receives the collected roads in a fresh context, where the road found on the second lookup appears under \texttt{mec} as \texttt{United@39} in Case~\ref{case:road}.

\begin{figure*}[t]
\klframe{\klhead{J.3a\quad Miscounting Nodes Before Sorting}{Topological sorting, Qwen3-14B}
\klband{11pt}{\klpair{\klmono There are \klwarn{43} nodes from N5111 to N7673 and others.}%
{\small\raggedright The input declares \textbf{48 nodes}. The model undercounts by five early in its response and later reaches the output limit before completing the order.}}}
\smallskip
\klframe{\klhead{J.3b\quad Repeating a Label Outside the Component}{Topological sorting, GraphWiz-SFT}
\klband{11pt}{\klpair{\klmono The weak component containing 'unp' consists of the nodes: 'unp', \klwarn{'united', 'united'}, 'united', 'united', 'united', \klomit}%
{\small\raggedright In the citation network from Panel~I.2, \texttt{united} does not belong to the weak component of \texttt{unp}. The model repeats the label until it reaches the output limit.}}}
\smallskip
\klframe{\klhead{J.3c\quad Reporting Edges Absent from the Graph}{Incident edges, TRACER-RL}
\klband{11pt}{\klpair{\klmono
0-1750: 3685-1750\\
1-1750: \klwarn{1554-1750}\\
2-1750: \klwarn{1552-1750}\\
3-1750: 3685-1750}%
{\small\raggedright The only neighbor of \texttt{1750} is \texttt{3685}. Attention ranks this edge in the top~32. Reading from the full KV cache, the model lists that edge twice in the first four lines and adds two nonexistent edges.}}}
\end{figure*}

\begin{table*}[t]
  \centering\small
  \setlength{\tabcolsep}{0pt}
  \renewcommand{\arraystretch}{1.14}
  \begin{tabular*}{\textwidth}{@{\extracolsep{\fill}}llllccc@{}}
    \toprule
    \multirow{2}{*}{Case} & \multirow{2}{*}{Model} & \multirow{2}{*}{Task} & \multirow{2}{*}{Excerpt} & \multicolumn{2}{c}{Token offsets} & \multirow{2}{*}{Total} \\
    \cmidrule(lr){5-6}
    & & & & Start & End & \\
    \midrule
    \multirow{2}{*}{J.1a} & \multirow{2}{*}{Qwen3-8B} & \multirow{2}{*}{Road shortest path} & Search for United & 16{,}305 & 16{,}324 & \multirow{2}{*}{16{,}384} \\
     & & & Search result & 16{,}344 & 16{,}356 & \\
    \addlinespace[2pt]
    \multirow{2}{*}{J.1b} & \multirow{2}{*}{Qwen3-8B} & \multirow{2}{*}{Road shortest path} & Road under mec & 1{,}421 & 1{,}444 & \multirow{2}{*}{6{,}483} \\
     & & & Final answer & 6{,}473 & 6{,}482 & \\
    \midrule
    J.2a & Qwen3.5-27B & Component size & Count without state & 14{,}254 & 14{,}290 & 14{,}291 \\
    J.2b & Qwen3.5-27B & Component size & Count with state & 16{,}034 & 16{,}063 & 16{,}064 \\
    \addlinespace[2pt]
    \multirow{3}{*}{J.2c} & \multirow{3}{*}{Qwen3.5-27B} & \multirow{3}{*}{Component size} & Count after pruning & 15{,}861 & 15{,}900 & \multirow{3}{*}{16{,}384} \\
     & & & Recheck of N1294 & 16{,}121 & 16{,}134 & \\
     & & & Recheck of N2075 & 16{,}373 & 16{,}383 & \\
    \midrule
    J.3a & Qwen3-14B & Topological sorting & Node count & 267 & 288 & 32{,}768 \\
    J.3b & GraphWiz-SFT & Topological sorting & Repeated label & 2 & 39 & 16{,}384 \\
    J.3c & TRACER-RL & Incident edges & First four lines & 0 & 47 & 128 \\
    \bottomrule
  \end{tabular*}
  \caption{Token offsets of the case-study excerpts, counted from zero. End is the first token after an excerpt; Total is full response length including omitted text, counting only solver output for \method{}.}
  \label{tab:audited_spans}
\end{table*}

\section{Case Studies}
\label{app:cases}
For each input in Panels~J.1 through~J.3, we show what the model wrote and whether it submitted an answer before reaching the output limit. We mark omissions with \klomit{} and add units in the final column.

\subsection{Reverse-Listed Edge}
\label{case:road}
In Case~J.1a on the full edge list, the model misses \texttt{United@39}, the road $B$--$C$ in Figure~\ref{fig:air_overview}. In Case~J.1b with \method{}, it reads the road in reverse and follows all six roads on the shortest route, totaling 164 meters. The collected list omits one road elsewhere and includes two spurious ones, yet still yields the correct route.

\subsection{Unsubmitted Correct Count}
Panel~J.2 illustrates Direct, Gold, and Pruned from Table~\ref{tab:e1_full}. In Case~J.2c, the pruned run finds the same two nodes that complete the first list and writes the correct total. It then rechecks neighbors until it reaches the output limit, so the count never appears inside \texttt{<answer>} tags.

\begin{figure*}[tp]
  \centering
  \includegraphics[width=0.96\textwidth]{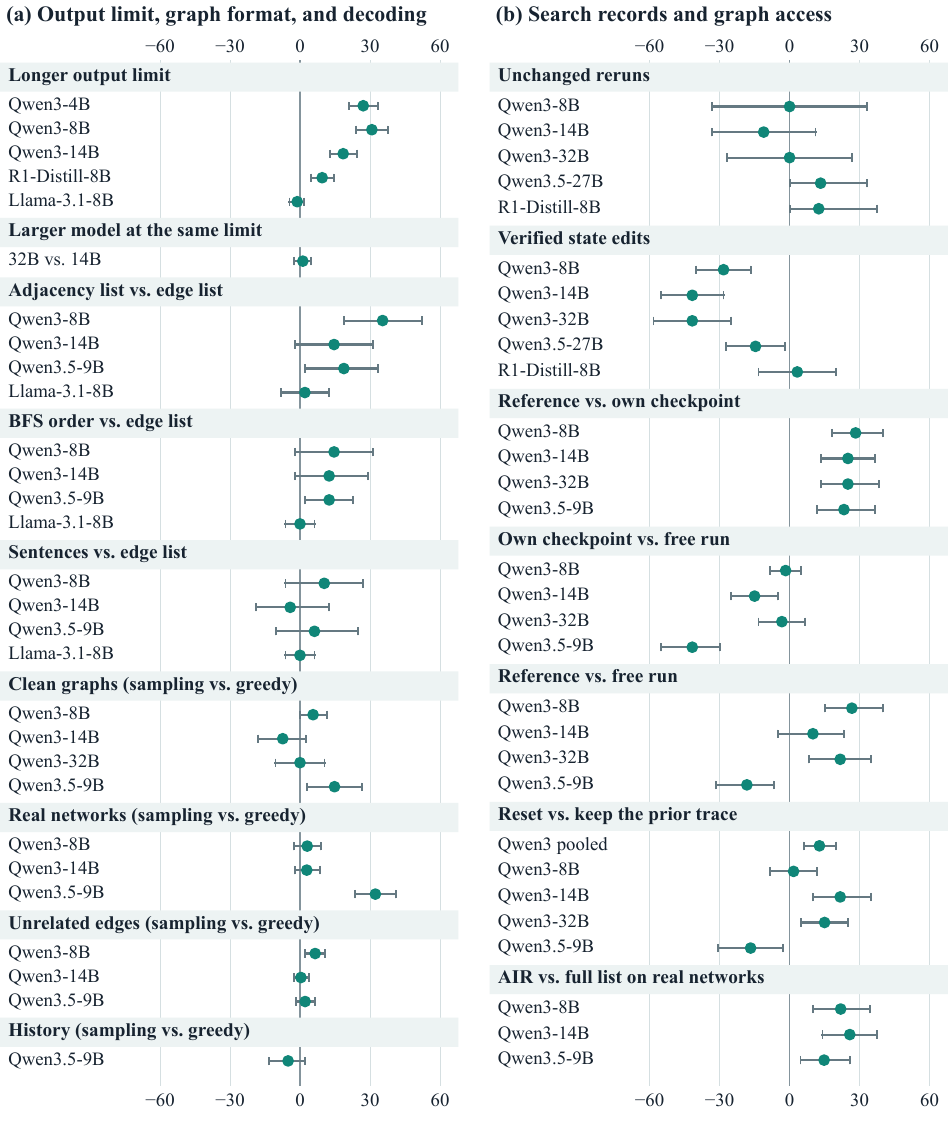}
  \caption{Paired accuracy differences in percentage points with 95\% bootstrap confidence intervals. Positive values favor the first condition named in each comparison.}
  \label{fig:paired}
\end{figure*}

\subsection{Counting and Repetition Errors}
Cases~J.3a and~J.3b require a topological order that includes each node exactly once, whereas Case~J.3c asks for every edge touching a single node. Each box shows the model's words on the left and checks them against the graph on the right.

\subsection{Excerpt Offsets}
Table~\ref{tab:audited_spans} lists each continuous excerpt separately. For example, the solver identifies the road in J.1b more than 5K tokens before it submits the \mbox{shortest path}.

\section{Paired Comparisons}
\label{app:paired}

Figure~\ref{fig:paired} compares two conditions on the same questions using paired 95\% bootstrap confidence intervals. In Panel~(a), the longer output limit compares 16K against 4K tokens, the size comparison evaluates Qwen3-32B against Qwen3-14B at 16K, and sampling averages three random seeds. In Panel~(b), Free run denotes Direct for the four models evaluated on 60 questions each in Table~\ref{tab:m5_self_reset}, while unchanged reruns and verified state edits compare the test run against the original reference record. For example, in Table~\ref{tab:m4_full}, Qwen3-8B answers more questions correctly with either adjacency lists or BFS order than with the original edge list, yet only the interval for adjacency lists lies entirely above zero.

\section{Code and Artifact Release}
\label{app:release}

Our public repository contains the synthetic graph generators, real-world sampling scripts, attention and KV-cache intervention code, \method{} implementation, and evaluation pipelines. The repository is available at \url{https://github.com/RongzhengWang/Attention-Indexed-Reading}.

\end{document}